\documentclass[a4paper,UKenglish,cleveref, autoref, thm-restate]{lipics-v2021}

\usepackage{graphicx} 
\usepackage{amsmath}
\usepackage{amsthm}
\usepackage{amssymb} 
\usepackage{verbatim} 
\usepackage{xcolor} 
\usepackage{xspace}
\usepackage{booktabs}
\usepackage{bm}
\usepackage{needspace}
\usepackage{hyperref}
\usepackage{misc}
\usepackage{tikz}
\usetikzlibrary{arrows.meta}
\usepackage{stmaryrd}
\newcommand{\softmax}{\mathrm{softmax}}
 
\usepackage{colonequals} 

\newcommand{\cM}{\mathcal{M}}

\newcommand{\R}{\mathbb R}

\newcommand{\GMSC}{\mathrm{GMSC}}

\newcommand{\UH}{\mathrm{UH}}

\newcommand{\cA}{\mathcal{A}} 
\newcommand{\N}{\mathbb N}

\title{Where Modal Logic Meets Machine Learning: \\[1mm]
Graph Neural Networks} 

\author{Antti Kuusisto}{University of Tampere, Finland}{antti.kuusisto@tuni.fi}{https://orcid.org/0000-0003-1356-8749}{Supported by the Research Council of Finland project number 369424.}

\author{Carsten Lutz}{Leipzig University and the ScaDS.AI Center Dresden/Leipzig, Germany}{clu@informatik.uni-leipzig.de}{https://orcid.org/0000-0002-8791-6702}{Supported by DFG project LU1417/4-1 and by the SECAI graduate school.}
 
\authorrunning{ } 

\Copyright{ } 



\category{} 

\relatedversion{} 

\nolinenumbers 

\EventEditors{Johan van Benthem and Balder ten Cate and Frank Wolter}
\EventNoEds{3}
\EventLongTitle{Contemporary Modal Logic}
\EventShortTitle{CML}
\EventAcronym{CML}
\EventYear{2027}
\EventDate{}
\EventLocation{}
\EventLogo{}
\SeriesVolume{}
\ArticleNo{1}

\begin{document}

\maketitle

\begin{abstract}
 Graph neural networks (GNNs) are a popular graph learning model whose expressive power is closely linked to that of modal logic. 
  In this survey, we provide an overview of the known connections between GNNs and modal logic. We cover  expressive power, static analysis, verification, explanation, graph transformers, as well as expressive extensions that take GNNs beyond the Weisfeiler-Leman barrier.
\end{abstract}

\section{Introduction}

Introduced by Gori et al.~\cite{Gori2005} and described in greater detail by Scarselli et al.~\cite{Scarselli2009}, graph neural networks (GNNs)
are a family of learning models for graph-structured data.
They are now
used in diverse application areas including chemistry \cite{chemistrysurvey}, bioinformatics \cite{biosurvey}, recommender systems \cite{recommendersurvey}, and
social-network analysis~\cite{socialnetworksurvey}, see \cite{Wu2021} for further applications. A central advantage of GNNs over earlier approaches such as kernel methods~\cite{graphkernelssurvey} is that message passing between vertices and their neighbors closely integrates the learning model with the graph structure.
This architecture is one of the main reasons for the success of GNNs, but it also limits their expressive power. A landmark result shows that message-passing GNNs are at most as expressive as the one-dimensional Weisfeiler--Leman graph isomorphism test (1-WL) and the closely related color refinement algorithm~\cite{DBLP:conf/aaai/0001RFHLRG19,DBLP:conf/iclr/XuHLJ19}. Consequently,  GNNs cannot express graph and vertex properties that those tests cannot detect. For instance, they cannot distinguish a graph containing a six-cycle from one containing two disjoint triangles.

These observations have sparked interest in determining the exact expressive power of GNNs and in finding principled ways to design more expressive graph learning architectures. Barceló et al.~\cite{DBLP:conf/iclr/BarceloKM0RS20} first realized that modal logic can play an important role in these endeavors. A key observation is that color refinement and graded bisimulation, a central tool in modal logic \cite{DBLP:journals/sLogica/Rijke00}, are equivalent notions. Moreover, the message-passing mechanism of GNNs closely resembles the way modal operators propagate information along graph edges~\cite{DBLP:books/cu/BlackburnRV01}. Since the
publication of \cite{DBLP:conf/iclr/BarceloKM0RS20},
modal logic has been used to characterize the expressive power of GNNs, to support the analysis of GNN static analysis problems,
to explain GNN models and predictions, and as a yardstick for developing more expressive GNN models.

The aim of the survey article is to give an overview of the known connections between
GNNs and modal logic. GNNs can be applied to directed or undirected
graphs, whose vertices and edges may carry features such as 
rational numbers or vectors thereof. We focus on the setting closest to modal logic,
namely directed graphs with Boolean vertex features, which are
precisely Kripke structures. GNNs are also used for various purposes, including vertex and graph
classification, link prediction, and regression.
We concentrate on vertex classification because it aligns most closely
with the concerns of modal logic. Given this focus, we have to leave out a lot of interesting work on GNNs that is not directly related to modal logic. To provide a few pointers, this includes results about GNN expressive power \cite{DBLP:conf/iclr/Loukas20,DBLP:conf/iclr/GeertsR22,DBLP:conf/colt/NeremCDW26,DBLP:conf/ijcai/RosenbluthTG23}, generalization guarantees \cite{DBLP:conf/icml/GargJJ20,DBLP:conf/iclr/LiaoUZ21,DBLP:conf/icml/0001GTG23,DBLP:conf/icml/VasileiouFGL025}, and computational aspects \cite{Ganianetal2025}.
There is also an earlier survey on GNNs and logic \cite{kostylev2025foundations}.

We start in Section~\ref{sect:WL} with the connection between GNNs and the Weisfeiler-Leman test, and how this relates to graded bisimulation and graded modal logic. In Section~\ref{sect:GNNandmodal}, we characterize the expressive power of GNN models in terms of modal logic. We organize the discussion by
aggregation function (max, sum, mean),  also
taking into account the activation function (such as ReLU and sigmoid) and the arithmetic system (reals, rationals, floating point numbers). We additionally pay attention to aggregation over predecessors and to global aggregation.
Our main focus is uniform
expressive power. We turn to the non-uniform setting, where a separate
GNN or logical formula may be used for each graph size, only when needed. We next discuss recurrent GNNs in Section~\ref{sect:recurrence} and then
turn to static analysis in Section~\ref{sect:staticanalysis}, covering
the connection between GNN emptiness and logical
(un)satisfiability, and certain verification problems. Section~\ref{sect:explanation} discusses how modal
logic formulas can explain GNN classifiers as well as individual GNN
predictions. It also covers monotonic GNNs and their expressive power.
 We then turn to extensions of the basic GNN model. In Section~\ref{sect:transform}, we briefly review results on transformers
over words before discussing graph transformers.  
In Section~\ref{sect:beyondWL}, we discuss three extensions of the GNN model that go beyond 1-WL: higher-order GNNs, hierarchical ego-GNNs, and deep homomorphism networks. The latter two are related to hybrid logic and certain homomorphism modal logics, respectively. Section~\ref{sect:further} briefly discusses further connections between GNNs and modal logic.

This article will appear as a chapter in the book \emph{Contemporary Modal Logic} \cite{ContemporaryModalLogicForthcoming}.

\section{Preliminaries}\label{preliminaries}

GNNs may be used on undirected or on directed (finite) graphs. In this article, we concentrate on directed \textbf{graphs} $G=(V^G,E^G)$. In machine learning, the vertices of a graph are often annotated with features, which can take various forms. To facilitate
comparison with modal logic, it is useful to fix a finite set of vertex labels $\Pi = \{P_1,\ldots, P_n\}$ and to run GNNs
on \textbf{$\Pi$-labeled graphs} $(V^G,E^G,\pi^G)$ where $\pi^G: V^G\to 2^\Pi$. These labels may be viewed as Boolean features or, from the perspective of modal logic, as propositional letters. Of course, a
$\Pi$-labeled graph is nothing else than a Kripke structure.

The \textbf{out-neighborhood} of a vertex $v \in V^G$ is  $\mathcal{N}^{\mn{out}}_G(v) = \{u\mid (v,u)\in E^G\}$ and its  \textbf{in-neighborhood} is $\mathcal{N}^{\mn{in}}_G(v) = \{u\mid (u,v)\in E^G\}$. An \textbf{embedding} of \textbf{dimension} $d$ of a graph $G$, with $d \in \mathbb{N}$, is a map $\lambda{:}\ V^G \rightarrow \mathbb{R}^d$. For brevity, we also speak of a \textbf{$d$-embedding}. Note that a $\Pi$-labeling $\pi^G$ of a graph $G$ can  be viewed
as the $n$-embedding $\lambda_\pi$ defined by setting $\lambda_\pi(v)=(x_1,\dots,x_n)$ with $x_i=1$ if
$P_i \in \pi^G(v)$ and $x_i=0$ otherwise.

We begin with a very general definition of GNNs: a 
\textbf{graph neural network (GNN)}
is a tuple
$
\mathcal{G}=\big (L,(\delta_\ell)_{0\leq  \ell \leq L}, (\mn{tr}_\ell)_{1\leq \ell \leq L} \big)
$
where \(L \geq 1\) is the number of \textbf{layers}, \(\delta_0\) is the
\textbf{input dimension} of \Gmc, \(\delta_\ell \in \mathbb{N}\), for
\(1 \leq \ell \leq L\), is the \textbf{output dimension} of layer \(\ell\), and 
each $\mn{tr}_i \colon \R^{\delta_{i-1}} \times \cM(\R^{\delta_{i-1}})\, \to\,  \R^{\delta_{i}}$ is a \textbf{transition function} where $\cM(\R^{\delta_{i-1}})$ denotes the set of finite multisets over $\mathbb{R}^{\delta_{i-1}}$. 

A GNN computes a sequence of embeddings of the $\Pi$-labeled input graph $G$. The $\Pi$-labeling $\pi^G$  determines the initial embedding $\lambda_0=\lambda_{\pi^G}$, and we require that $\delta_0=n$. The 
embedding $\lambda_\ell$ computed by the $\ell$-th layer is defined by
%
$$
\lambda_\ell(v) = \mn{tr}_{\ell}(\lambda_{\ell-1}(v),\{\!\{\lambda_{\ell-1}(u) \mid u\in\mathcal{N}^{\mn{out}}_G(v)\}\!\}).
$$
%
A GNN thus  transforms the initial embedding $\lambda_0$
of the input graph $G$ into the embedding~$\lambda_L$. Emphasizing this view, we write $\mathcal{G}(G,v)$ to denote $\lambda_L(v)$. In this article, however, we shall often use GNNs as vertex classifiers. For this purpose, we add a
\textbf{classification function} \(\mn{cls}: \mathbb{R}^{\delta_L} \to \{0,1\}\) as an additional component.
A \textbf{pointed graph} is a pair $(G,v)$ with $G$ a graph and $v \in V^G$. Pointed $\Pi$-labeled graphs are defined likewise.
The \textbf{vertex property defined by a GNN} $\mathcal{G}$
is then the set of pointed $\Pi$-labeled graphs $\{ (G,v) \mid \mn{cls}(\lambda_L(v))=1\}$. If a pointed graph $(G,v)$ is in this set, we also say that the GNN \textbf{accepts} it. Otherwise, it \textbf{rejects} the graph. We point out that this general definition of GNNs is very close in spirit to paradigms from distributed computing, which are known to have tight connections to modal logic~\cite{Anttis,Kuusisto13,DBLP:conf/iclr/Loukas20}.

There are some natural variations of 
GNNs that we shall discuss in this article. Instead of considering only the out-neighbors in the transition function, we can also consider the in-neighbors, separately. Transition functions then have the form $\mn{tr}_i \colon \R^{\delta_{i-1}} \times \cM(\R^{\delta_{i-1}} ) \times \cM(\R^{\delta_{i-1}})\, \to\,  \R^{\delta_{i}}$ and the semantics is defined in the expected way, in particular
$$
\lambda_\ell(v) = \mn{tr}_{\ell}(\lambda_{\ell-1}(v),\{\!\{\lambda_{\ell-1}(u) \mid u\in\mathcal{N}^{\mn{out}}_G(v)\}\!\},\{\!\{\lambda_{\ell-1}(u) \mid u\in\mathcal{N}^{\mn{in}}_G(v)\}\!\}).
$$
We refer to such a GNN as a \textbf{GNN$^{\mn{in}}$}. 
Another common extension of GNNs is with \textbf{global aggregation}  where the transition function additionally (and separately) considers the embeddings of all vertices in the graph, in this way reaching beyond the depth $L$ of the GNN and even to disconnected graph components. Transition functions again take the form $\mn{tr}_i \colon \R^{\delta_{i-1}} \times \cM(\R^{\delta_{i-1}} ) \times \cM(\R^{\delta_{i-1}})\, \to\,  \R^{\delta_{i}}$ 
and the semantics is now defined by
$$
\lambda_\ell(v) = \mn{tr}_{\ell}(\lambda_{\ell-1}(v),\{\!\{\lambda_{\ell-1}(u) \mid u\in\mathcal{N}^{\mn{out}}_G(v)\}\!\},\{\!\{\lambda_{\ell-1}(u) \mid u\in V^G\}\!\}).
$$
We refer to such a GNN as a \textbf{GNN$^{\mn{g}}$}. The combination
of these two extensions, GNN$^{\mn{in}{+}\mn{g}}$, is defined in the expected way. We note that there is a connection to graph
classification: when GNNs are used for this task, a final global aggregation-only layer is used to produce a single embedding for the entire graph.

The above definition of a GNN is very general and needs to be refined for the purposes of training and deployment. The transition functions $\mn{tr}_\ell$ are often decomposed into the form 
$\mn{tr}_\ell(x, Y) = \mn{com}_\ell(x, \mn{agg}_{\ell}(Y))$
where  \(\mn{agg}_\ell: \Mmc(\mathbb{R}^{\delta_{\ell-1}})\ \rightarrow \mathbb{R}^{\delta_{\ell-1}}\) is an 
\textbf{aggregation function}
and \(
  \mn{com}_{\ell}:
  \mathbb{R}^{\delta_{\ell-1}}
  \times
  \mathbb{R}^{\delta_{\ell-1}}
  \to
  \mathbb{R}^{\delta_{\ell}}
\)
a \textbf{combination function}. Typical aggregation functions include sum, mean, and max,  applied
component-wise. We define the sum, mean, and max of the empty multiset to be 0. GNNs of this form are called 
\textbf{Aggregate-Combine GNNs (AC-GNNs)}. To highlight the aggregation
function, then to be used in all layers, we may
speak of a sum-AC-GNN, a mean-AC-GNN, or a max-AC-GNN. Variants such as 
\textbf{sum-AC-GNN$^g$} are defined as expected, with both \mn{in} and \mn{g} increasing the arity of the combination function by one.
To keep things simple, we generally assume that the
same aggregation function is used for aggregation over the successors and predecessors, and in global aggregation.

While the aggregation function is typically fixed in advance, the combination
functions of a GNN are determined during a training phase, using standard
machine learning methods such as gradient descent and backpropagation.
They are often represented by a feedforward neural network (FNN), that is, 
a directed acyclic network arranged in layers where each unit computes  an affine combination of all values from the preceding layer and then applies a nonlinear activation function.
 Relevant choices for the activation function include the \textbf{truncated ReLU}
 defined by $\mn{tReLU}(x) = \min(\max(0,x),1)$,  the \textbf{ReLU} defined by $\mn{ReLU}(x) = \max(0,x)$
and the \textbf{sigmoid function}  $\sigma(x) = \frac{1}{1+e^{-x}}$. We also discuss the \textbf{Heaviside step function}, which returns 1 for all $x > 0$ and 0 for all $x \leq 0$, and \textbf{piecewise linear activation functions}, for which we generally assume finitely many pieces. We remark
that $\mn{tReLU}(x) = \mn{ReLU}(x) - \mn{ReLU(x-1)}$ for all $x \in \mathbb{R}$, implying that
everything that can be computed by an FNN with tReLU activation can also be computed by an FNN with ReLU activation. \textbf{Throughout this article, we generally assume AC-GNNs to use this architecture.} We remark that instead of representing combination functions by FNNs, one can equivalently represent them as FNNs without hidden layers, that is, as activations of affine functions
$$
\mn{com}_i(\bar x,\bar y)=
f(\bar xC_i + \bar y A_i + \bar b)
$$
where $f$ is an activation function, $C_i$ and $A_i$ are matrices, and $\bar b$ is a bias vector, of appropriate dimension.
This is at the expense of 
increasing the number of layers and the embedding dimension of the GNN, 
distributing each FNN computation across different GNN layers. When AC-GNNs are used as vertex classifiers, we generally assume that the
classification function is a \textbf{threshold function} of the form
$
  \mn{cls}(\bar x)=
  x_i \sim c,
$
where $i\in[\delta_L]$, $c\in\mathbb R$, and
 ${\sim}\in\{<,\leq,>,\geq\}$. 

In the definitions above, we follow the convention commonly adopted in theoretical research on GNNs of allowing embeddings and all relevant parameters to take real values.
From a practical perspective, this is  unrealistic since real numbers can, in general, not  be finitely represented. Researchers have thus also considered GNNs based on more
practical systems of arithmetic, in particular \textbf{floating point arithmetic}
\cite{DBLP:conf/nips/AhvonenHKL24} and, more generally, \textbf{quantized number systems} that apart from floating point arithmetic also encompass the more efficient fixed-point arithmetic/integer quantization \cite{DBLP:conf/ijcai/SalzerST25}. 
In this article, we also discuss 
floating point arithmetic. 
 Importantly, the precision of floating point systems is not fixed up-front, 
but every GNN is equipped with its own floating point system. We generally assume saturating overflow and rounding underflow, that is,
values whose magnitude exceeds the representable range are capped at the
largest representable value of the same sign, while sufficiently small
nonzero values are rounded to zero. Since floating point addition is not associative, we make the additional assumption that multisets are summed in increasing order.
For formal definitions, see e.g.\ \cite{DBLP:conf/nips/AhvonenHKL24}.
Other number systems of interest include the rational numbers $\mathbb{Q}$ \cite{DBLP:journals/tocl/BenediktLT26,DBLP:conf/aaai/RosenbluthG26}, the dyadic rationals \cite{DBLP:journals/theoretics/Grohe24}, and the algebraic reals. When using systems of arithmetic other than the reals, we take explicit note, writing for instance \textbf{sum-AC-GNN$^\gsf[\mathbb{Q}]$}
to indicate rational arithmetic and
\textbf{Mean-AC-GNN$^{\mn{in}}[\text{F}]$} to indicate floating point arithmetic.


  



\section{WL, Bisimulation, Modal Logic}
\label{sect:WL}

A fundamental observation  made independently in \cite{DBLP:conf/aaai/0001RFHLRG19} and \cite{DBLP:conf/iclr/XuHLJ19} is that the expressive
power of GNNs is bounded from above by the Weisfeiler-Leman (WL) algorithm, a widely known incomplete test for graph isomorphism. 

\subsection{GNNs and Weisfeiler-Leman}
\label{sect:GNNWL}

The original WL algorithm has later been extended to a hierarchy of increasingly powerful tests indexed by dimension, see \cite{DBLP:conf/lics/Grohe21} for an in-depth discussion in a GNN context. We introduce a minor variation of the one-dimensional variant (1-WL) known as \textbf{color refinement}.
Let $G$ be a $\Pi$-labeled graph. Color refinement determines and iteratively refines a  `color' for every vertex $v \in V^G$: 
$$
\begin{array}{rcl}
 \mn{col}_G^{0}(v) &=& \pi^G(v) \\[1mm]
  \mn{col}_G^{i+1}(v) &=& \big (\mn{col}_G^i(v),\{\!\{ \mn{col}_G^i(u) \mid u \in \Nmc^{\mn{out}}_G(v) \}\!\} \big )
   \text{ for all } i \geq 0.
\end{array}
$$
This is essentially the same as 1-WL, except that the latter considers successors as well as non-successors, separately, in correspondence with adding global aggregation to a GNN. 
Color refinement stabilizes after finite time, meaning that for all $v_1,v_2 \in V^G$, $\mn{col}_G^i(v_1)=\mn{col}_G^i(v_2)$ if and only if $\mn{col}_G^{i+1}(v_1)=\mn{col}_G^{i+1}(v_2)$. When used as a graph isomorphism test,  two graphs $G_1$ and $G_2$ are identified as non-isomorphic if there is a color that, after stabilization, is realized a different number of times in the coloring of $G_1$ than in the coloring of $G_2$. In this article, however, we are more interested in using color refinement on the level of vertices. Then, two pointed graphs $(G_1,v_1)$
and $(G_2,v_2)$ are identified as non-isomorphic if the color assigned to $v_1$ when color refinement is run on $G_1$ is different to the color assigned to $v_2$ when color refinement is run on $G_2$.  Note that, because color refinement disregards non-successors, this may be viewed as an incomplete  isomorphism test for rooted connected graph components. 
The following is the announced upper bound on the expressive power of GNNs, viewing them
as transformers of embedding rather than as vertex classifiers.
\begin{theorem}[\cite{DBLP:conf/aaai/0001RFHLRG19,DBLP:conf/iclr/XuHLJ19}]
\label{thm:colRefUpper}
   Let $\mathcal{G}$ be a GNN with $L$ layers. Then for all $\Pi$-labeled graphs
   $G_1, G_2$ and  $v_1 \in V^{G_1}, v_2 \in V^{G_2}$:  $\mn{col}^L_{G_1}(v_1)=\mn{col}^L_{G_2}(v_2)$
   implies  $\mathcal{G}(G_1,v_1)=\mathcal{G}(G_2,v_2)$.\footnote{This result was originally proved for undirected graphs, but the proof adapts seamlessly to  directed graphs as assumed in this article. The same is true for Theorem~\ref{thm:WLother}.}
\end{theorem}
This is a very general result as it applies to our most abstract GNN model, not only to AC-GNNs or  specific forms thereof. The result
adapts to GNN$^\mn{g}$ when color refinement is replaced with 1-WL.
Further, both versions can be adapted to additionally cover $\cdot^{\mn{in}}$ by
modifying color refinement and 1-WL  to additionally (and separately) record in-neighbors in colors.

There is also a converse to Theorem~\ref{thm:colRefUpper}. This was
first observed in \cite{DBLP:conf/aaai/0001RFHLRG19,DBLP:conf/iclr/XuHLJ19} where, however, it was only proved that the expressive power of color refinement can be matched using a family of GNNs, one for each
graph size, rather than a single GNN that works for graphs of any size. This setting is often referred to as \textbf{non-uniform expressive
power}, whereas the current article concentrates on uniform expressive power. It was proved in \cite{DBLP:conf/icml/BravoKR24} that
color refinement can even be matched uniformly by a single GNN. The construction uses an initial embedding different from the one introduced above. This is the only reason why the theorem below refers to $L+1$ layers rather than $L$ layers: we need one layer to transform our initial embeddings into the required form.
%
%
\begin{theorem}
\label{thm:WLother}
     For all $L \geq 1$, there exists an $L+1$-layer sum-AC-GNN  $\mathcal{G}_{L}$ such that for all $\Pi$-labeled graphs
   $G_1, G_2$, 
   $v_1 \in V^{G_1}$, and $v_2 \in V^{G_2}$:  
    $\mathcal{G}_{L}(G_1,v_1)=\mathcal{G}_{L}(G_2,v_2)$
    implies
   $\mn{col}^L_{G_1}(v_1)=\mn{col}^L_{G_2}(v_2)$. 
\end{theorem}
The GNN constructed in the proof of Theorem~\ref{thm:WLother} may use any  non-polynomial analytic activation function, such as sigmoid. It is proved in \cite{KhalifePolynomialActivationResult} that an analogous result cannot be attained with (t)ReLU activation. Theorem~\ref{thm:WLother}
and its proof in \cite{DBLP:conf/icml/BravoKR24}
leave open whether or not infinite precision real numbers are needed as weights in FNNs to construct a GNN that matches the expressive power of color refinement.
In \cite{KojelisLutz2026}, it is shown
that rational numbers suffice if Schanuel's conjecture from transcendental number theory is true, and a limited form of converse is also
established. 
%
%
Another  result in this direction that uses rather different proof techniques is
in \cite{DBLP:conf/aaai/RosenbluthG26}:
recurrent GNNs can (uniformly) match the distinguishing power of color refinement. More precisely, there
is a recurrent sum-AC-GNN $\mathcal{G}$ with ReLU activation and rational FNN weights such that
for all $\Pi$-labeled graphs
   $G_1, G_2$,
   $v_1 \in V^{G_1}$, and $v_2 \in V^{G_2}$, 
    $\mathcal{G}(G_1,v_1) = \mathcal{G}(G_2,v_2)$
    if and only if 
   $\mn{col}^i_{G_1}(v_1)=\mn{col}^i_{G_2}(v_2)$ for all $i \geq 0$.
With a recurrent GNN, we mean a GNN that iterates a single layer an input-dependent number of times, see Section~\ref{sect:recurrence} for details. The output at a vertex is read when
a distinguished halting indicator component becomes~\(1\).
This is under the assumption that the
 graph size is provided as part of the initial embedding at every
vertex.

Theorem~\ref{thm:colRefUpper} also provides a link to logic. A classical result states that two graphs $G_1,G_2$ can be distinguished by the $k$-dimensional Weisfeiler--Leman algorithm if and only if there is a sentence $\phi$ in the logic $C^{k+1}$ that is satisfied by $G_1$ but not by $G_2$ \cite{DBLP:journals/combinatorica/CaiFI92}. Here, $C^m$ denotes the $m$-variable fragment of FO with counting quantifiers. Note that this result is non-uniform, in the sense that the sentence $\phi$ may depend on $G_1$ and $G_2$. There is an analogous statement at the level of vertices: vertices $v_1,v_2$ in graphs $G_1,G_2$ can be distinguished by $k$-dimensional Weisfeiler--Leman if and only if they can be distinguished by a unary $C^{k+1}$-formula.
For color refinement, viewed as a variant of one-dimensional WL, the corresponding statement with $C^2$ fails. The reason is that $C^2$ can speak, for instance, about predecessors, non-successors, and even successors that are also predecessors, while color refinement, and likewise GNNs, cannot in general detect such information. To match color refinement and GNNs, we thus need a logic that is weaker than $C^2$. It is folklore, and easy to see, that two vertices can be distinguished by color refinement if and only if they can be distinguished by graded bisimulation. This identifies graded modal logic as a natural candidate.

\subsection{Graded Bisimulations and Modal Logic}

We introduce graded bisimulations in their presentation as a game.
The \textbf{graded bisimulation game} is played between two players,
I and II, over two $\Pi$-labeled graphs $G_1$ and $G_2$. Positions are pairs $(v_1,v_2)\in V^{G_1}\times V^{G_2}$ and a single
round played from this position allows I to challenge II in
the following exchange of moves:
\begin{enumerate}
  \item I chooses $i \in \{1,2\}$ and a non-empty set 
    $S_{\text{I}} \subseteq \Nmc^{\mn{out}}_{G_i}(v_i)$;
    II must respond with a set $S_{\text{II}} \subseteq \Nmc^{\mn{out}}_{G_{3-i}}(v_{3-i})$ of the same size;
  \item I chooses a vertex from $S_{\text{II}}$;
    II must respond with a vertex from   $S_{\text{I}}$.
    
\end{enumerate}
If $v_1 \in V^{G_1}$ and $v_2 \in V^{G_2}$ are the chosen vertices,
then the new  position in the game is $(v_1,v_2)$.

Either player loses in this round if stuck (no response possible), and 
Player II also loses as soon as a position  $(v_1,v_2)$ is reached such that $\pi^{G_1}(v_1) \neq \pi^{G_2}(v_2)$. He wins if the game continues indefinitely. We say that $(G_1,v_1)$ and $(G_2,v_2)$ are \textbf{graded bisimilar} if Player II has a winning strategy for the graded bisimulation game played on $G_1,G_2$ from position $(v_1,v_2)$. We then write \mbox{\bm{$(G_1,v_1) \approx_\sharp (G_2,v_2)$}}.
There are two natural ways to parameterize graded bisimulations. We may limit the number of rounds to some finite $\ell \in \mathbb{N}$ called a \textbf{depth bound} and let Player II win if he survives $\ell$ rounds without losing. And we may impose a \textbf{counting bound} $c \in \mathbb{N}$ and require that the sets $S_{\text{I}}$
and $S_{\text{II}}$ chosen during the game must be of cardinality at most $c$. We write \mbox{$\bm{(G_1,v_1) \approx^\ell_{\sharp c} (G_2,v_2)}$}  if Player II has a winning strategy in the parameterized game; we may also adopt only one of the two parameters. Note that 
$\approx_{\sharp 1}$ corresponds
to \textbf{classical (non-graded) bisimulations}, and we thus also denote it $\bm{\approx}$, and likewise for
$\approx^\ell_{\sharp 1}$ and~$\bm{\approx^\ell}$. The following, which can be proved by a straightforward induction, states that color refinement and graded bisimulation are equivalent notions.
\begin{lemma}
\label{lem:CRvsgradedbisim}
    Let $G_1,G_2$ be $\Pi$-labeled graphs, $v_1 \in V^{G_1}$, and
    $v_2 \in V^{G_2}$. Then for all $\ell \geq 0$: $\mn{col}^\ell_{G_1}(v_1) = \mn{col}^\ell_{G_2}(v_2)$ if and only if $(G_1,v_1) \approx^\ell_{\sharp} (G_2,v_2)$.
\end{lemma}
By Theorem~\ref{thm:colRefUpper} and Lemma~\ref{lem:CRvsgradedbisim}, every GNN \Nmc with $L$ layers is \textbf{invariant} under $L$-depth-bounded graded bisimulation, meaning that if $(G_1,v_1) \approx^L_\sharp (G_2,v_2)$, then \Nmc accepts $(G_1,v_1)$ if and only if it accepts $(G_2,v_2)$.

We next recall the connection between graded bisimulation and modal logic. A formula of \textbf{graded modal logic (GML)} is defined according to the syntax rule
$$\varphi,\psi ::= p \mid \neg \varphi \mid \varphi \wedge \psi \mid \Diamond_{\geq n} \varphi,$$ where
$p$ ranges over $\Pi$ and $n \in \mathbb{N} \setminus \{0\}$. We may use $\varphi 
\vee \psi$ as an abbreviation for $\neg (\neg \varphi \wedge \neg \psi)$ and
$\Diamond_{\leq n} \varphi$ for
$\neg \Diamond_{\geq n+1} \varphi$.
The \emph{modal depth} of $\varphi$ is the nesting depth
of $\Diamond_{\geq n}$  operators in it.
A formula of \textbf{modal logic (ML)} is
restricted to diamonds of the form 
$\Diamond_{\geq 1} \varphi$, then simply written as $\Diamond \varphi$.
The semantics of (G)ML is defined as usual based on $\Pi$-labeled pointed graphs $(G,v)$, we only recall that
$$
  G,v \models \Diamond_{\geq n} \varphi
  \text{ if  } |\{u \in V^G
  \mid (v,u) \in E^G
  \text{ and } G,u \models \varphi \}| \geq n.
$$
It is well known and easy to prove by induction on the modal depth that GML formulas $\varphi$ are invariant under graded bisimulation, in this case meaning that if $(G_1,v_1) \approx_\sharp (G_2,v_2)$, then $G_1,v_1 \models \varphi$ if and only if $G_2,v_2 \models \varphi$. Similarly, ML formulas are invariant under (non-graded) bisimulation. In relation to first-order logic (FO), a much stronger statement can be made.
\begin{theorem}
\label{thm:vanbenthem}
   An FO formula $\varphi(x)$ is invariant under 
   $\approx_\sharp$
   if and only if it is equivalent to a GML formula.
   The same is true for $\approx$ and ML formulas.
\end{theorem}
These are variants on finite graphs of the classical van Benthem theorem \cite{vanBenthem1976}, proved by Rosen for ML \cite{DBLP:journals/jolli/Rosen97} and by Otto for GML \cite{Otto2019CML}. These and related results are discussed in much more detail in 
Martin Otto's chapter of this book. 

Theorem~\ref{thm:vanbenthem} is relevant for GNNs because
they are invariant under graded bisimulation. In fact,  this type of result is stronger than needed because GNNs are even invariant under depth-bounded graded bisimulation, and therefore this stronger assumption suffices as a precondition.
Under this stronger precondition, FO in Theorem~\ref{thm:vanbenthem} can be replaced with MSO. In fact,
the following is a straightforward consequence of Theorem~\ref{thm:vanbenthem} and the result from \cite{MSO_FO_finite_trees} that  on every class of graphs of bounded treedepth, MSO and FO have the same expressive power. Intuitively, one transitions from unrestricted pointed graphs to their depth-$\ell$ unraveling, applies the result to obtain an FO formula, and uses the fact that the unraveling is FO-interpretable in the original graph to transition back.
\begin{theorem}
\label{thm:treedepth}
   Let $\ell \in \mathbb{N}$.
   An MSO formula $\varphi(x)$ is invariant under 
   $\approx^\ell_\sharp$
   if and only if it is equivalent to a GML formula
   of modal depth at most $\ell$. 
   The same is true for $\approx^\ell$ and ML formulas.
\end{theorem}
By Theorem~\ref{thm:colRefUpper}, every
GNN \Gmc is invariant under graded bisimulation. If \Gmc has $L$ layers, then clearly it must also be invariant under $L$-depth-bounded graded bisimulations. This yields the following. The key observation is that, for fixed $\ell$, the depth-$\ell$ unraveling of a pointed graph is FO-interpretable in the original graph, is $\ell$-depth-bounded graded bisimilar to it, and has treedepth at most $\ell+1$.
\begin{corollary}
\label{cor:fromFOtoMSO}
  Any MSO-vertex property expressible by a GNN is expressible in FO.
\end{corollary}
In analogy with the $\cdot^{\mn{in}}$
and $\cdot^\gsf$ variations of GNNs, 
graded 
bisimulations
can be varied in a natural way to take into account in-neighbors or all vertices in the graph. For the former,
Player~I may alternatively choose as the set $S_\text{I}$  a subset of $\Nmc^{\mn{in}}_{G_i}(v_i)$, and Player~II must then answer with a set $S_{\text{II}} \subseteq \Nmc^{\mn{in}}_{G_{3-i}}(v_{3-i})$ of the same size. For the latter, 
Player~I may alternatively choose $S_\text{I}$  as a subset of $V^{G_i}$, and Player~II must answer with a subset of~$V^{G_{3-i}}$. We refer to these variations as $\bm{\approx^{\mn{in}}_\sharp}$
and  $\bm{\approx^{\gsf}_\sharp}$, and likewise for their versions parameterized by depth and counting bounds $\ell,c \in \mathbb{N}$.
Analogous variations of
non-graded bisimulation $\bm{\approx^{\mn{in}}}$
and  $\bm{\approx^{\gsf}}$
are defined as expected. In particular, the incoming and global game moves are then also non-graded.

There are also corresponding extensions of the logics GML and ML. With GML$^{\mn{in}}$, we mean the extension of GML with an
additional \textbf{backward counting modality} $\Diamond^{\mn{in}}_{\geq n} \varphi$
and the semantics 
$$
  G,v \models \Diamond^{\mn{in}}_{\geq n} \varphi
  \text{ if  } |\{u \in V^G
  \mid (u,v) \in E^G
  \text{ and } G,u \models \varphi \}| \geq n.
$$
GML$^\gsf$ is the extension of GML with the \textbf{global counting modality} $\Diamond_{\geq n}^\gsf \varphi$ with the semantics
$$
  G,v \models \Diamond^\gsf_{\geq n} \varphi
  \text{ if  } |\{u \in V^G
  \mid G,u \models \varphi \}| \geq n.
$$
The combination GML$^{\mn{in}{+}\gsf}$ is defined as expected, and so are non-graded logics such as 
ML$^{\mn{in}}$ and ML$^{\mn{g}}$. In the latter, also the incoming and global modalities are non-graded, that is, of the form $\Diamond^{\mn{in}} \varphi$ and
$\Diamond^{\mn{g}} \varphi$. The following is from  Martin Otto's chapter of this book. 
%
\begin{theorem}
\label{thm:vanbenthemtwo}
   An FO formula $\varphi(x)$ is invariant under 
   $\approx^{\mn{in}}_\sharp$
   if and only if it is equivalent to a GML$^{\mn{in}}$ formula.
   The same is true for $\approx^{\mn{in}}$ and ML$^{\mn{in}}$ formulas. 
\end{theorem}
For $\approx^{\gsf}_\sharp$, it is tempting to expect an analogue of
Theorem~\ref{thm:vanbenthemtwo} where    $\approx^{\mn{in}}_\sharp$
is replaced with    $\approx^{\gsf}_\sharp$ and GML$^{\mn{in}}$ with GML$^\gsf$. But such a result does  not hold, see Section~\ref{sec:globalagg} for further discussion.

\section{GNNs and Modal Logic: Expressive Power} 
\label{sect:GNNandmodal}

We survey the basic connections between GNNs and modal logic, focusing on expressive power. We identify the names of GNN formalisms and logics with the classes of vertex properties they can define,
for instance writing Max-AC-GNN
to mean $\{ \{ (G,v) \mid \Gmc \text{ accepts } (G,v) \} \mid
     \Gmc \text{ a Max-AC-GNN} \}$.
This section is organized according to the aggregation function. 

\subsection{Drosophila: Max Aggregation}
\label{sect:drosophila}

We start with  max aggregation. While not too popular in practice,  it is particularly well-behaved from a logical perspective and may be viewed as providing baseline results. The following was observed in~\cite{DBLP:conf/aaai/SchonherrL26} and~\cite{DBLP:conf/kr/HaukeW26}, the latter considering undirected graphs.
\begin{theorem}
\label{thm:maxGNN}
  ML = Max-AC-GNN with (t)ReLU activation. 
\end{theorem}
Here and in what follows, ``with (t)ReLU activation'' means 
that the statement applies to both ReLU and tReLU activation.
The ``$\supseteq$'' direction of this proof is in fact independent of the activation function used, and even independent of the form of
the combination and classification function, that is, of whether
these are represented by FNNs / thresholds, or are even computable. We sketch the proof of Theorem~\ref{thm:maxGNN}, as we consider it instructive.

The proof of the ``\(\supseteq\)'' direction relies on the observation that every max-AC-GNN \(\mathcal{G}\) with \(L\) layers is invariant under (non-graded) $L$-depth-bounded  bisimulation $\approx^L$. There are only finitely many  equivalence classes \(C\) for  $\approx^L$ (over the finite vocabulary $\Pi$), and each is definable by a characteristic ML formula~\(\chi_C\) \cite{DBLP:books/el/07/GorankoO07}. We may therefore obtain an ML formula equivalent to \(\mathcal{G}\) by  taking the disjunction of all \(\chi_C\) such that \(\mathcal{G}\) accepts all pointed graphs in~$C$. 
An alternative view is based on the observation that for every max-AC-GNN \(\mathcal{G}\)  and every layer $\ell$ of \Gmc, there are only finitely many embedding vectors $\lambda_\ell(v)$ that are ever encountered, across all graphs. Each such vector is associated with a union of $\approx^L$-equivalence classes and from here we can again construct a disjunction of characteristic formulas.

To translate an ML formula \(\varphi\) into an equivalent GNN in the ``\(\subseteq\)'' direction, one chooses both the dimension of the embedding vectors and the number of GNN layers to be the number $n$ of subformulas of \(\varphi\). The GNN then proceeds from less complex to more complex subformulas, computing their truth values in parallel at all vertices and storing a \(1\) or \(0\) in the corresponding component of the embedding vector. 
Let us make this more precise. The combination function is identical in each layer, of the simple form $\mn{com}(\bar x_1,\bar x_2) =\mn{ReLU}(\bar x_1 C+ \bar x_2 A + \bar b)$ where $C$ and $A$ are $n \times n$-matrices and $\bar b$ is a bias vector of dimension $n$.
An easy inspection of vector-matrix multiplication reveals that 
the $\ell$-th entry of  $\mn{com}(\bar x_1,\bar x_2)$ only depends
on the $\ell$-th column of $C$ and $A$ and the $\ell$-th entry
of $\bar b$. If the $\ell$-th subformula of $\varphi$ is a negation or conjunction, we  use only the $C$ matrix, that is, all entries in the $\ell$-th column of the $A$-matrix are zero. A concrete implementation is easily derived from the observations that $V(\neg \psi)=V(\psi) \cdot (-1)+1 =\mn{ReLU}(V(\psi) \cdot (-1) +1)$ where $V(\cdot)$ denotes
the truth value of a formula, and that $V(\psi_1 \wedge \psi_2)=\mn{ReLU}(V(\psi_1)+V(\psi_2)-1)$. For negation, for instance, we would set the $k$-th entry of the $\ell$-th column of $C$ to~-1 if $\psi$ is the $k$-th subformula of $\varphi$, all other entries to 0, and the $\ell$-th entry of $\bar b$ to 1. If the $\ell$-th subformula is of the form $\Diamond \psi$,
we use only the $A$ matrix. If $\psi$ is the $k$-th subformula, then because of max aggregation the $k$-th entry of $\bar x_2$ contains a 
1 if some successor satisfies $\psi$, and $0$ otherwise. This only needs
to be passed through to the $\ell$-th entry of  $\mn{com}(\bar x_1,\bar x_2)$.

Theorem~\ref{thm:maxGNN} turns out to be very robust, in the following sense.
\begin{theorem}
\label{thm:maxGNNagain}
  Let
  $\xbf \in \{ \mn{in}, \gsf, \mn{in}{+}\gsf \}$.
  Then ML$^\xbf$ = Max-AC-GNN$^\xbf$ = Max-AC-GNN$^\xbf$[F], both with (t)ReLU activation.
\end{theorem}
%
The result ML$^\gsf$ = Max-AC-GNN$^\gsf$, where global aggregation also uses max, is proved in \cite{DBLP:conf/kr/HaukeW26} on undirected graphs, but the proof
adapts to the directed case. That proof, as well as the one given above, also extends in a straightforward way to the extension with $\cdot^{\mn{in}}$. The transition from reals to floats only affects
the ``$\subseteq$'' direction and it suffices to observe that
all parameters and all values encountered during computations
are from the range $\{-1,0,1,2\}$. Theorem~\ref{thm:maxGNNagain} is also robust regarding the activation function. Examples for continuous non-polynomial functions include sigmoid, hyperbolic tangent, and others.
\begin{restatable}{theorem}{thmmaxactivation}
\label{thm:maxactivation}
ML $=$ Max-AC-GNN with any activation function that is continuous and non-polynomial. 
\end{restatable}
The proof of Theorem~\ref{thm:maxactivation}, which is in  Appendix~\ref{app:maxactivation}, uses a universal approximation theorem for FNNs. It exploits that max aggregation does not interfere with approximation guarantees, unlike sum and mean aggregation.

All results in this section also hold for minimum aggregation, the proofs adapt in a straightforward way. In the logic-to-GNN direction, the representation of truth values is inverted and an additional constant-one embedding component is needed to deal with vertices without successors. 

\subsection{Sum Aggregation}

Sum aggregation is  a much more popular choice in practice. Independently of logic, it is known to be rather powerful regarding its expressive power  \cite{DBLP:conf/ijcai/RosenbluthTG23}. 

\subsubsection{Basic Results}
\label{sect:basicresults}

To get a first idea about the logical expressive power of sum-AC-GNNs, consider again the proof of Theorem~\ref{thm:maxGNN}. In the ``\(\subseteq\)'' direction, we now have the ability to sum the truth values of some formula at all successors, and thus count the number of successors at which the formula is true. Sum-AC-GNNs can therefore accommodate GML rather than only ML. The proof of the ``\(\supseteq\)'' direction, however, now has to use graded bisimulations.
But this means that there are infinitely many equivalence classes, even with a depth bound $L$, and thus we cannot use the same proof. One way to remove this problem is to restrict attention to graphs of some bounded out-degree~$d$. Then, graded bisimulations can be replaced
by their $L$-depth-bounded and $d$-counting-bounded version, which brings us back to finitely many equivalence classes. Point~1 of the following theorem is from \cite{DBLP:conf/iclr/BarceloKM0RS20} and Point~2 is folklore.
\begin{theorem}
\label{thm:sumboundeddegree}
~\\[-4mm]
\begin{enumerate}

    \item GML $\subseteq$ sum-AC-GNN with (t)ReLU activation;

    \item GML $\supseteq$ GNN on graphs of bounded out-degree.

\end{enumerate}
\end{theorem}
The inclusion in Point~1 of the theorem is strict on graphs of unbounded out-degree.
A separating property is \emph{there are more successors satisfying \(P_1\)
than successors satisfying \(P_2\)} \cite{DBLP:journals/tocl/BenediktLT26}. Note that this property is neither expressible in FO nor in MSO, we shall return to this later. On graphs of bounded degree, it can be expressed in GML by a disjunction over all possible numbers of successors that satisfy $P_1$ and $P_2$, respectively. It is intentional that Point~2 speaks neither about the aggregation function nor about AC-GNNs as every GNN, even under our most general definition, is invariant under graded bisimulation. 

Apart from graphs of bounded out-degree, there are some other settings in which sum-AC-GNNs
and GML turn out to have the same expressive power. One is GNNs with floating point arithmetic. The reason is that  GNN[F]s with $L$ layers are invariant under $L$-depth-bounded and $c$-counting-bounded graded bisimulation for some suitable $c$ that can be derived from the concrete floating point system used. In fact, because a fixed floating-point system has only finitely many values, 
starting from any value $w_1$ and then 
repeatedly adding the same value $w_2$ eventually  stabilizes because of rounding or overflow, and \(c\) may be chosen as the largest number of repetitions needed for this to happen, over all $w_1$ and~$w_2$.
The following is Theorem~15 in \cite{DBLP:conf/aaai/AhvonenFHKL26}.
\begin{theorem}
  \label{thm:sumfloat}
    GML $=$ sum-AC-GNN$[\text{F}]$ with (t)ReLU activation.
\end{theorem}
Another setting in which sum-AC-GNNs
and GML  have the same expressive power is studied in
\cite{DBLP:conf/aaai/GrauFW26}.  An aggregation function is called
\textbf{\(\bm{k}\)-bounded} if its value is unchanged when every multiplicity larger
than \(k\) in the input multiset is reduced to \(k\). One example is capped sum aggregation, which first
caps all multiplicities in the input multiset at some integer \(k\) and then takes the component-wise sum.
An \(L\)-layer
GNN with \(k\)-bounded aggregation is invariant under \(L\)-depth-bounded and
\(k\)-counting-bounded graded bisimulation. 
As a consequence, GML $=$ cap-sum-AC-GNN with (t)ReLU activation.

Recall that the mentioned property  witnessing the strictness of the inclusion in Point~1 of Theorem~\ref{thm:sumboundeddegree} is not expressible in FO. This is necessarily so. In fact, when we restrict
our attention to
FO-definable properties, then
invariance under graded bisimulation implies
invariance under graded bisimulation with some suitable counting bound $c$ \cite{Otto2019CML}. This has been used in \cite{DBLP:conf/iclr/BarceloKM0RS20} to show the following with MSO replaced by FO. By Corollary~\ref{cor:fromFOtoMSO}, this  implies the same 
result for MSO.
\begin{theorem}
\label{SumGNNcapFO}
  GML = MSO $\cap$ sum-AC-GNN with (t)ReLU activation = MSO $\cap$ GNN.
\end{theorem}
%
%
%
We now discuss the case where incoming edges are also considered, observing the following.
\begin{theorem}
Theorems~\ref{thm:sumboundeddegree},~\ref{thm:sumfloat}, and~\ref{SumGNNcapFO} also hold when GML is replaced by GML$^{\mn{in}}$, all GNN models are replaced by the
corresponding $\cdot^{\mn{in}}$-variants, and bounded out-degree is replaced with bounded out- and in-degree.
\end{theorem}
In fact, it is straightforward to adapt the proofs of Theorems~\ref{thm:sumboundeddegree}
and~\ref{thm:sumfloat} to the case with incoming edges. To adapt the proof of Theorem~\ref{SumGNNcapFO}, the central ingredient is to replace 
Theorem~\ref{thm:vanbenthem} with 
Theorem~\ref{thm:vanbenthemtwo}.
Moreover, one needs to show that
Theorem~\ref{thm:treedepth} and Corollary~\ref{cor:fromFOtoMSO} also extend to incoming edges, which is not too difficult.

Regarding activation functions other than (t)ReLU, it
is proved in
\cite{DBLP:conf/iclr/KhalifeT25}  that the GML-expressible property \emph{all neighbors have degree at least~2} is not expressible by any sum-AC-GNN that uses a bounded superpolynomial Pfaffian activation function such as \mn{sigmoid} or \mn{tanh}. This, however, depends
on a stricter definition of expressing a vertex property~$Q$: the output embedding $\lambda_L$ of the GNN must
be one-dimensional and there
must be an $\epsilon \in [0,\frac{1}{2})$ such that for
all graphs $G$ and $v \in V^G$, $\lambda_L(G,v) \geq 1 - \epsilon$ if $(G,v)$ satisfies $Q$ and $\lambda_L(G,v) \leq  \epsilon$ if $(G,v)$ does not satisfy $Q$. Thus, intuitively, acceptance and non-acceptance must be separated by a gap. The constructions behind all results given above, including Theorems~\ref{thm:maxGNN} and \ref{thm:sumboundeddegree},
in fact achieve such a gap. It is an open problem whether, when the gap is not required, sum-AC-GNNs based on e.g.\
\mn{sigmoid} activation functions can express all of GML.
Another related result is from \cite{DBLP:conf/aaai/SchonherrL26}: in the non-uniform setting and for every continuous non-polynomial activation function such as \mn{sigmoid} and \mn{tanh}, every GML
formula can be expressed as a sum-AC-GNN. The proof can easily be modified to replace non-uniformity with bounded out-degree.

\subsubsection{Unconditional Characterizations}
\label{sect:uncond}

We consider unconditional logical characterizations of sum-AC-GNNs in the style of Theorem~\ref{thm:maxGNN}.  With \textbf{Presburger-ML}, we mean the variation of GML in which graded modalities are
generalized to Presburger formulas
over successor counts.
These take the form $$
\sum_{j=1}^{m}a_j\#\varphi_j > b,
$$
where \(a_j,b\in\mathbb R\).
The truth value of such a formula 
at a vertex $v$ of a graph $G$
is defined in the obvious 
way, with 
$
 \#\varphi$ interpreted
 as
 $
 \bigl|\{u\in N_G^{\mathrm{out}}(v)\mid G,u\models\varphi\}\bigr|.
$
%
The comparison operators $\leq, <, =, \geq$ are definable using \(>\) and the Boolean operators. 
For instance, the Presburger-ML formula
$
\#P_1-\#P_2 > 0
$
expresses that \emph{there are more successors satisfying \(P_1\)
than successors satisfying \(P_2\)}. We also consider a version where all constants must be rational, denoted  Presburger-ML$[\mathbb{Q}]$. We may then write Presburger-ML$[\mathbb{R}]$ for the real-based version.
A function $f:\mathbb{R} \rightarrow \mathbb{R}$ is \textbf{eventually constant} if
there are $b_1,b_2$ with $b_1 < b_2$ such that $f(x_1)=f(x_2)$ for all $x_1,x_2 \leq b_1$ and also for all $x_1,x_2 \geq b_2$. Truncated ReLU and Heaviside are eventually constant. The following was proved in~\cite{DBLP:journals/tocl/BenediktLT26}.
%
\begin{theorem}
\label{thm:presburger}
    Presburger-ML$[\mathbb{Q}]$ = sum-AC-GNN$[\mathbb{Q}]$ with eventually constant activation functions.
%
%
\end{theorem}
The proof of  the ``$\subseteq$'' direction uses truncated ReLU. A central ingredient of the proof of ``$\supseteq$'' is to show that
for each layer of the GNN, the number of embedding vectors  ever  produced is finite, across all graphs. While each vector may be obtained from an infinite set of subgraphs, these sets are sufficiently `regular' so that they can be described in Presburger-ML[$\mathbb{Q}$]. A result closely related to Theorem~\ref{thm:presburger} was shown in~\cite{DBLP:conf/ijcai/NunnSST24}:  Presburger-ML = sum-AC-GNN$[\mathbb{Z}]$ with truncated ReLU activation. In fact, the logic $K^\#$ used in that article can be seen to have the same expressive power as Presburger-ML[$\mathbb{Q}$].
A version of this result with global aggregation can also be found in~\cite{DBLP:journals/tocl/BenediktLT26}.

The restriction
to eventually constant activation functions 
cannot be dropped. 
With ReLU activation, for instance, the expressive power increases beyond Presburger-ML, with properties such as \emph{the number of length~2 paths to a vertex that satisfies $P_1$ equals the number of such paths to a vertex that satisfies $P_2$} becoming expressible~\cite{DBLP:journals/tocl/BenediktLT26}. 

\smallskip

We next consider sum-AC-GNNs with ReLU activation. 
A natural generalization of 
Presburger-ML that can express
the  property just mentioned is to replace 
the counting expressions $\# \varphi$ by expressions $\#^i \varphi$,
with $i \in \mathbb{N}$, counting
the number of outgoing paths of length $i$ to a vertex that satisfies $\varphi$. Note that every path contributes separately, even when different paths reach the same vertex. We refer to this as \textbf{Presburger path-ML}. The case 
where $i \in \{1,2\}$ was 
discussed as two-hop Presburger-ML  in \cite{DBLP:journals/tocl/BenediktLT26}. We also introduce a more compositional presentation of Presburger path-ML that we call \textbf{modal sum logic (MSL)}.
The formulas $\varphi$ and numerical terms $t$ of MSL are generated by the grammar
$$
  \varphi ::= P \mid \neg\varphi \mid \varphi\land\varphi
                   \mid t > 0 \qquad
  t ::= c \mid ct \mid t+t \mid \chi(\varphi)\mid\Sigma t,
$$
where $P$ ranges over $\Pi$ and $c$ over $\mathbb{R}$. Every numerical term $t$ assigns a real value
$t(G,v)$ to each vertex $v$ of a graph $G$. The non-obvious part of the semantics is 
$$
  \chi(\varphi)(G,v)=
  \begin{cases}
    1 & \text{if } G,v\models\varphi\\
    0 & \text{otherwise},
  \end{cases}
  \quad \text{ and } \quad
  (\Sigma t)(G,v)
  =
  \sum_{u\in N_G^{\mathrm{out}}(v)} t(G,u).
$$
As in Presburger-ML,  the comparisons $\leq, <, \geq$ can be defined.
For example,
$
  (\Sigma\Sigma\chi(P_1)-\Sigma\Sigma\chi(P_2)\geq0)
  \wedge
   (\Sigma\Sigma\chi(P_2)-\Sigma\Sigma\chi(P_1)\geq0)
$
expresses the above property regarding  length~2 paths to  vertices satisfying $P_1$ and $P_2$. Like Presburger-ML, also MSL  may be restricted to rational constants. 
\begin{proposition}
\label{thm:threeequal}
  Presburger path-ML$[\mathbb{X}]$ = MSL$[\mathbb{X}]$ for  $\mathbb{X} \in \{ \mathbb{Q}, \mathbb{R} \}$. 
\end{proposition}
A proof is in Appendix~\ref{app:path-msl-mplang}. It also shows that both logics have the same expressive power as the language  \textbf{$\mathsf{bool}$-MPLang} of~\cite{DBLP:journals/pacmmod/BarceloGLPB26,barcelo2026booleanpowerrelu}, introduced in detail in the same appendix. While the main purpose of the MPLang languages is to transform graph embeddings rather than to classify vertices, they can also be turned into classification languages. In fact, MSL may be viewed as a `more modal' presentation of $\mathsf{bool}$-MPLang.
How do these logics relate to sum-AC-GNNs with ReLU activation? The answer is somewhat  subtle.
\begin{theorem}
\label{thm:MSLR}
\leavevmode
\begin{enumerate}

  \item  MSL$[\mathbb{Q}]$  $\subseteq$ sum-AC-GNN with ReLU activation;
  
  \item  MSL$[\mathbb{R}]$ $\not\subseteq$  sum-AC-GNN with ReLU activation;

  \item MSL$[\mathbb{R}]$ $\not\supseteq$  sum-AC-GNN with ReLU activation.
\end{enumerate}
\end{theorem}
Point~1 is a consequence of the results in \cite{DBLP:journals/pacmmod/BarceloGLPB26}, there proved for $\mathsf{bool}$-MPLang, and likewise for 
Point~3 and the results in \cite{barcelo2026booleanpowerrelu}. The separating property is somewhat technical and not reported here. Both articles consider undirected graphs, but the relevant constructions also apply to directed graphs. The separating property for Point~2 is
\emph{for at least two successors,
the number of successors  satisfying $P_1$ is no smaller than $\sqrt{2}$ times the number of successors that do not satisfy $P_1$}, a proof is in Appendix~\ref{sect:pointtwo}.

Theorem~\ref{thm:MSLR} shows that a logic that has the same expressive power as sum-AC-GNNs with ReLU activation has to restrict and extend MSL$[\mathbb{R}]$ at the same time.
A suitable extension is 
\textbf{Modal Sum-Max Logic (MSML)} that adds to MSL  terms $\max(t,t')$ interpreted as expected, locally at a vertex.  With \textbf{MSML$^-$}, we denote the restriction of MSML that disallows the Boolean operators and in addition restricts the operator $\chi(\varphi)$ to atomic formulas $\varphi=P \in \Pi$. More precisely, the defining grammar is
$$
t ::= c\mid \chi(P) \mid c\,t\mid t+t
       \mid\Sigma t\mid\max(t,t)
       \qquad
\varphi ::=
t > c.
$$
It turns out
that MSML$^-$ has the same expressive power as the \textbf{ReLU-MPLang} version of MPLang  \cite{DBLP:conf/foiks/GeertsSB22}. In fact, it is easy to adapt  the translation between MSL and 
\mn{bool}-MPLang provided in Appendix~\ref{app:path-msl-mplang}. The main additional
observation needed is that $\max$, as used by MSML$^-$, and ReLU, as used by ReLU-MPLang, are interdefinable as per ReLU$(x) = \max(0,x)$ and $\max(x,y)=y+\text{ReLU}(x-y)$.
Details are in  Appendix~\ref{app:path-msl-mplang}. Now the following is a consequence of the fact that, by Proposition~3.1 and Remark~3.2 of~\cite
{DBLP:journals/pacmmod/BarceloGLPB26}, ReLU-MPLang has the same expressive power as sum-AC-GNNs with ReLU activation as vertex classifiers. While \cite
{DBLP:journals/pacmmod/BarceloGLPB26} uses undirected graphs, includes identity layers in GNNs, and only admits classification thresholds of the form $x_i > 0$, it is not hard to see that the proofs also apply in our setting, yielding the following.
%
%
%
\begin{theorem}
\label{thm:msml}
 MSML$^-$  $=$ sum-AC-GNN with ReLU activation and threshold classification of the form $x_i > c$.
\end{theorem}
 It is not hard to vary the involved arguments to prove that Theorem~\ref{thm:msml} extends to GNNs with threshold classifications based on any of
 the comparisons $<, \leq, \geq, >$, as mainly considered in this survey,
 if MSML$^-$ is extended with negation. Likewise, extending MSML$^-$ with all Boolean operators corresponds to admitting as the GNN classification function Boolean combinations of thresholds, on different components of the embedding vector.

This can be pushed a bit further. 
The following is well-known for feedforward neural networks~\cite{DBLP:conf/iclr/AroraBMM18}, but also applies to GNNs.
\begin{lemma}
\label{lem:piecetorelu}
  For every sum-AC-GNN with continuous piecewise linear activation, there is an equivalent sum-AC-GNN with ReLU activation.
\end{lemma}
The essential observation underlying Lemma~\ref{lem:piecetorelu} is that if \Gmc is a sum-AC-GNN with continuous
piecewise linear activation $\sigma$ and breakpoints $r_1<\cdots<r_m$, then
$$
  \sigma(x)=a x+b+
       \sum_{j=1}^{m}d_j\,\mn{ReLU}(x-r_j),
$$
where $ax+b$ is its leftmost affine piece and $d_j$
is the change of slope at $r_j$.
One can now rewrite the original GNN into one with ReLU activation by introducing additional GNN layers. This yields the following.
\begin{theorem}
\label{cor:piecewiselinear}
 MSML$^-$ $=$ sum-AC-GNNs with continuous piecewise linear activation and threshold classification of the form $x_i > c$.   
\end{theorem}
The ``continuous'' qualifier in Theorem~\ref{cor:piecewiselinear} cannot be dropped. Indeed, 
the separating property
underlying Point~2 of
Theorem~\ref{thm:MSLR} is expressible
by a sum-AC-GNN with Heaviside activation, but not by a sum-AC-GNN with ReLU activation, thus not in MSML$^-$.
When  GNNs are only allowed to use rational weights, however, then the ``continuous'' can be dropped.
%



\smallskip

We next discuss modal logics that strictly generalize the expressive power of sum-AC-GNNs with ReLU activation. One  is 
 \textbf{depth-bounded $\omega$-GML}. The formulas of $\omega$-GML  are infinite disjunctions of GML formulas and depth-boundedness means that the disjuncts are of uniformly bounded modal depth. This is, however, not too informative as  $\omega$-GML formulas of modal depth $\ell$ can express precisely the vertex properties that are invariant under graded bisimulation up to depth~$\ell$. This of course also means that the result is not specific to sum-AC-GNNs. The following was probably first pointed out in~\cite{DBLP:conf/nips/AhvonenHKL24}.
\begin{theorem}
 Depth-bounded $\omega$-GML $\supseteq$ GNN.
\end{theorem}
Related results are in \cite{DBLP:conf/kr/HaukeW26}, where, 
in the presence of global aggregation, also an infinitary version of $C^2$ is considered.

A more informative upper bound can be provided by a suitable 
extension of Presburger path-ML. With \textbf{Presburger path-test-ML (PT-ML)}, we mean the logic obtained from Presburger path-ML
 by replacing counting expressions
$\#^i \varphi$ with expressions $\# \langle \varphi_0,\dots,\varphi_i \rangle$. The latter count the number of outgoing paths $v_0,\dots,v_i$ such that $G,v_j \models \varphi_j$ for $0 \leq j \leq i$. For $i=0$, the count is $1$ if $G,v\models\varphi_0$ and $0$
otherwise. The corresponding extension \textbf{guarded MSL (GMSL)} of MSL  replaces 
terms of the form $\chi(\phi)$
with terms of the form $\chi(\phi) \cdot t$. That is,
a test $\chi(\phi)$ may now act as a guard for other terms.
Clearly, the original terms $\chi(\phi)$ can be expressed as $\chi(\phi) \cdot 1$. 
%
\begin{restatable}{theorem}{thmPTML}
\label{thm:PTML}
   Presburger PT-ML = GMSL $\supseteq$ Sum-AC-GNN with continuous piecewise linear activation. 
\end{restatable}
The equality is made precise in Appendix~\ref{app:path-msl-mplang}. For the containment, by Theorem~\ref{cor:piecewiselinear} it suffices to observe that $\max(x,y)$ can be expressed in GMSL as $\
 y+\chi(x-y\ge0)\cdot(x-y).
$

Another upper bound is  modal logic extended with expressive  counting features as known from descriptive complexity,  introduced  in  \cite{DBLP:books/daglib/0095988}.  MFO+C is a two-sorted logic that is modal in the
object sort and full FO with addition, multiplication, and bounded quantification in the numerical sort. The
two sorts are linked by certain counting terms over successors.
Details are in Appendix~\ref{app:defmlplusc}.
Recall that a \textbf{dyadic rational} takes
the form $\frac{z}{2^s}$ with $z \in \mathbb Z$ and $s \in \mathbb N$.
An activation function is \emph{dyadic rational piecewise-linear} if it is  piecewise-linear  and all slopes, intercepts, and breakpoints are dyadic rationals. 
The following is from \cite{DBLP:journals/theoretics/Grohe24}.
\begin{theorem}
\label{thm:DHNstoHMLplucS}
   Every sum-AC-GNN that uses dyadic rational coefficients, an activation function
   that is Lipschitz continuous and  dyadic rational piecewise-linear, and a rational
classification threshold is equivalent to an MFO+C formula. 
\end{theorem}
It is also observed in \cite{DBLP:journals/theoretics/Grohe24}
that, as a consequence of the results in \cite{DBLP:conf/ijcai/RosenbluthTG23},
MFO+C is strictly more expressive
than sum-AC-GNNs. A separating property is \emph{vertices of even degree}. We show in Appendix~\ref{app:defmlplusc} that
Presburger PT-ML$[\mathbb{Q}]$ can be translated into MFO+C. As a consequence, the `dyadic' can be dropped from Theorem~\ref{thm:DHNstoHMLplucS}.

\subsection{Mean Aggregation}
\label{sec:meanagg}

We now consider mean-AC-GNNs, which are important in practice because, in contrast to sum and max,  mean aggregation enables the sampling of large sets of successors
with guarantees. It was already observed in \cite{DBLP:conf/iclr/XuHLJ19} that mean-AC-GNNs cannot
count in an absolute way, as in \emph{there are at least three successors}, but they can count in a relative way, as in \emph{at least half of the successors satisfy $P_1$}. 
%
The former is because mean aggregation is invariant under uniform duplication of  successor
vertices. This scales all multiplicities in the multiset being aggregated  by the same factor, leaving
the computed mean unchanged.

\newcommand{\markDiamond}{%
  \mathbin{%
    \ooalign{%
      $\Diamond$\cr \hidewidth$\cdot$\hidewidth }%
  }%
} 
With this in mind, it is natural to relate mean-AC-GNNs to a version of modal logic that has ratio modalities 
$\markDiamond_{{\sim} r} \varphi$ with ${\sim} \in \{ \geq, > \}$ and  $r \in [0,1]$, expressing that the fraction of successors that satisfy $\varphi$ is~${\sim}r$ \cite{DBLP:conf/aaai/SchonherrL26}. If a vertex $v$ has no successors, then $G,v \models \markDiamond_{\geq r} \varphi$
and $G,v \not\models \markDiamond_{> r} \varphi$
for all $\varphi$. This \textbf{ratio modal logic (RML)} clearly generalizes ML. The following is proved in 
\cite{DBLP:conf/aaai/SchonherrL26}; the results in Points~2 and~3 are actually stated there for bounded graph size, but the proof also applies to bounded out-degree.
\begin{theorem}
\label{thm:RMLmain}
~\\[-4mm]
\begin{enumerate}

    \item RML $\subseteq$ mean-AC-GNN  with Heaviside activation;

    \item RML $\supseteq$ mean-AC-GNN on graphs of bounded out-degree;

   \item RML $=$ mean-AC-GNN  with (t)ReLU activation on graphs of bounded out-degree. 
   
\end{enumerate}
\end{theorem}
As for Theorem~\ref{thm:sumboundeddegree}, the inclusion in Point~1 is strict with
separating property \emph{there are more successors satisfying \(P_1\)
than successors satisfying \(P_2\)}. In contrast to Theorem~\ref{thm:sumboundeddegree}, Heaviside cannot be replaced with (t)ReLU in Point~1, the intuitive reason being as follows. When logical truth is represented as 1 in the components of embedding vectors, applying mean aggregation may result in a value that is arbitrarily small, yet positive. Heaviside is used to normalize this back to 1, and there is no way to achieve this with (t)ReLU.
In fact, there is a concrete counterexample: the RML formula
$\markDiamond_{> 0.5} \markDiamond_{> 0.5} P$ cannot be expressed by a mean-AC-GNN with a continuous activation function, such as (t)ReLU \cite{DBLP:conf/aaai/SchonherrL26}.

Since the modality $\markDiamond_{{\sim} r} \varphi$ is in general not expressible in
FO, the following result from \cite{DBLP:conf/aaai/SchonherrL26} might not come as a complete surprise.
\begin{theorem}
\label{thm:FOmean}
  ML = MSO $\cap$ mean-AC-GNN with Heaviside activation.  
\end{theorem}
A tension emerges from the fact that Heaviside activation is discontinuous while, in machine learning, one 
usually wants to work with continuous functions, and even with differentiable ones since
standard algorithms such as gradient descent and backpropagation rely on the existence
of informative gradients. What, then, is the expressive power of mean-AC-GNNs 
when activation
functions must be continuous? 
The formulas of \textbf{alternation-free  modal logic (AFML)} 
are formed using either of the grammar rules
$$
\begin{array}{rcl}
\psi &::=&  P\mid\lnot P\mid \Box\bot\mid\psi\land\psi\mid \psi\lor\psi\mid \Diamond \psi
\\[1mm]
\vartheta  &::=&  P\mid\lnot P\mid \Diamond\top\mid \vartheta\land\vartheta\mid \vartheta\lor\vartheta\mid \Box \vartheta.
\end{array}
$$
%
The following was proved in \cite{DBLP:conf/aaai/SchonherrL26}.
\begin{theorem}
\label{thm:moritz}
AFML = MSO $\cap$ mean-AC-GNN  with (t)ReLU or sigmoid activation.
\end{theorem}
The proof
relies on both strict and  non-strict comparisons being available to define the classification function. In fact, with only  ``$<$'' or ``$>$'' we get a 
version of Theorem~\ref{thm:moritz} where AFML is replaced with formulas formed according to the upper syntax rule, and likewise for ``$\leq$'' or ``$\geq$'' and the lower syntax rule. It is interesting to note that, in contrast to the mean case, for max-AC-GNNs and sum-AC-GNNs, 
the expressive power relative to FO does not change when  activation functions must be continuous, as Theorems~\ref{thm:maxGNN} and~\ref{SumGNNcapFO} use (t)ReLU.

\smallskip

We now turn towards extensions of mean-AC-GNNs with incoming and global aggregation. The proofs in \cite{DBLP:conf/aaai/SchonherrL26} can be adapted  to yield the following.
\begin{theorem}
\label{thm:meanin}
Theorems~\ref{thm:RMLmain},~\ref{thm:FOmean}, and~\ref{thm:moritz} also hold when RML is replaced by RML$^{\mn{in}}$, ML with ML$^{\mn{in}}$, AFML with AFML$^{\mn{in}}$, all GNN models are replaced by the
corresponding $\cdot^{\mn{in}}$-variants, and bounded out-degree is replaced with bounded out- and in-degree.
\end{theorem}
Regarding the concrete changes necessary to the proofs of \cite{DBLP:conf/aaai/SchonherrL26}, we
only remark that the original proof of Theorem~\ref{thm:moritz}
involves the application of the GML part of 
Theorem~\ref{thm:treedepth}, which needs to be replaced by the GML$^{\mn{in}}$ part of 
Theorem~\ref{thm:vanbenthemtwo}.

Regarding global aggregation, it is proved in Appendix B.3
of \cite{DBLP:journals/corr/abs-2508-01067} that, relative to  FO-definable properties, sum-AC-GNNs with global mean aggregation have exactly the same expressive power as GML with a non-counting global modality. Using results from that article and techniques from \cite{DBLP:conf/aaai/SchonherrL26}, it is not hard to prove the following, details are in Appendix~\ref{app:meanglobal}.
\begin{restatable}{theorem}{thmmeanglobal}
\label{thm:meanglobal}
  ML$^{\gsf}$ = FO $\cap$ mean-AC-GNN$^{\gsf}$ with Heaviside activation.
\end{restatable}
%
%
An interesting aspect of the expressive power of mean-AC-GNNs that is related (but not restricted) to global aggregation is treated in \cite{DBLP:conf/kr/SBL26}, see also the related \cite{DBLP:conf/iclr/SalzerKKZL26}. Let \textbf{AC-GNN}$^{\bm{\mathsf G}}$ denote the \textbf{global-only}
version of AC-GNN$^\gsf$, that is, global aggregation is available, but the GNN has no access to the successors (or predecessors) of a vertex. Along the lines of the proof of Proposition~11 in~\cite{DBLP:journals/corr/abs-2604-22870}, one can show that PL$^{\csf\gsf}$ = FO $\cap$ sum-AC-GNN$^\Gsf$ with ReLU activation,
where PL$^{\csf\gsf}$ denotes the modal logic that has the counting global modality as its only modality. It was shown in 
\cite{DBLP:conf/kr/SBL26} that mean aggregation is not as well-behaved: a mean-AC-GNN$^\Gsf$ with ReLU activation can express non-linear vertex properties such as 
$\# P_1^3 \leq \# P_2^2 \# P_3$ where each $\# P_i$ stands for the number of vertices in the graph that satisfy $P_i$. Note that this property is either satisfied for all vertices in a graph or for none of them.
It is also shown in \cite{DBLP:conf/kr/SBL26} that the local version of this property, where now $\# P_i$ stands for the number of successors of the current vertex that satisfy $P_i$, can be expressed by a  mean-AC-GNN$^{\mn{in},\gsf}$ with ReLU activation under the additional assumptions that every vertex has the same
number of predecessors in the graph, and likewise for successors, and under the provision that we want to express the property only at a single vertex that is uniquely marked by an additional label. Whether these assumptions can be dropped remains open. We  remark that \cite{DBLP:conf/kr/SBL26} 
also relates mean-AC-GNNs to  \textbf{Peano modal logic}, which uses polynomial inequalities on local and global counts, analogous to the linear counting inequalities of Presburger-ML.

\smallskip
Also for  mean-AC-GNNs
it is relevant to have
 an unconditional logical characterization. For Heaviside
 activation, such a characterization indeed exists.
 Let \textbf{homogeneous Presburger-ML} be the variant of Presburger-ML in which the Presburger operators are restricted to the form
$
\sum_{j=1}^{m}a_j\#\varphi_j \geq 0,
$
that is, only the comparison $\geq 0$ is permitted. Without global aggregation and aggregation over predecessors, we have the following.
\begin{restatable}{theorem}{thmmeanheaviabs}
  \label{thm:meanheaviabs}
  Homogeneous Presburger-ML = mean-AC-GNNs with Heaviside activation.
\end{restatable}
A proof is in Appendix~\ref{app:meanheaviabs}.
As for strictly more expressive logics, MFO+C provides  an upper bound also
for  mean-AC-GNNs that satisfy the conditions given in  Theorem~\ref{thm:DHNstoHMLplucS}.
This follows from Theorem~5.1
and Remark~5.6 of \cite{DBLP:journals/theoretics/Grohe24},  despite the fact that, in contrast to the case of sum aggregation, Grohe's constructions for mean aggregation only approximately recover
   GNN embeddings in MFO+C.  

\subsection{Global Aggregation}
\label{sec:globalagg}

We next consider AC-GNNs with global aggregation, also called ACR-GNNs \cite{DBLP:conf/iclr/BarceloKM0RS20}.\footnote{This is because global aggregation is sometimes referred to as global readout. Another tradition, though, reserves  the term global readout for a penultimate global aggregation that is applied when GNNs are used
for classifying entire graphs.} 
The cases of max and mean aggregation have already been discussed in Section~\ref{sect:GNNandmodal}. Here, we consider unrestricted aggregation and sum aggregation, where unrestricted aggregation means that any aggregation function is admitted. The relevance of unrestricted aggregation derives from the fact that Point~2 of 
Theorem~\ref{thm:sumboundeddegree} and Theorem~\ref{SumGNNcapFO} refer to unrestricted GNNs.
 In the seminal article \cite{DBLP:conf/iclr/BarceloKM0RS20}, the question was posed whether, on unrestricted graphs, 
 the FO-properties expressible by 
 GNN$^\gsf$s and sum-AC-GNN$^\gsf$s are exactly those expressible in $C^2$, which would yield a  
 counterpart of Theorem~\ref{SumGNNcapFO}
 for global aggregation. On directed graphs, it is more natural to consider
 GML$^\gsf$ in place of $C^2$, see the final paragraph of Section~\ref{sect:GNNWL}. 
 
 The answer to both questions  turns out  to be negative. While it is straightforward to translate every  GML$^\gsf$ formula into a  
sum-AC-GNN$^\gsf$ that defines the same vertex property, slightly varying the proof of Theorem~\ref{thm:sumboundeddegree}, the converse direction fails.
The separating property is \emph{the graph is a linear order}, or just \emph{linear order} for short. We view this graph-level property as a vertex property, that is, all vertices in a graph satisfy the property if the graph is a linear order and none does otherwise. While linear order is obviously expressible in FO, it was shown in \cite{DBLP:conf/aaai/HaukeW26} that it is not expressible in $C^2$, and thus also not in GML$^\gsf$. To disprove the requested counterpart of Theorem~\ref{SumGNNcapFO},
it thus remains to show that 
there is a sum-AC-GNN$^\gsf$ that can express linear order. Note that since such GNNs are invariant under $\approx^\gsf_\sharp$, this also disproves a natural counterpart for $\approx^\gsf_\sharp$ and 
GML$^\gsf$ of the van Benthem-style results in Theorems~\ref{thm:vanbenthem}
and~\ref{thm:vanbenthemtwo}.
To express linear order as a 
sum-AC-GNN$^\gsf$, it is helpful to first rephrase this property 
accordingly. The following was observed in \cite{DBLP:conf/aaai/HaukeW26}.
\begin{lemma}
\label{lem:finordone}
    A graph $G$ is a strict linear
order if and only if $E^G$ is irreflexive, total, and each element 
has a different number of successors.
\end{lemma}
The GNN construction implementing the lemma uses three layers with different aggregation functions. The first two layers use only successor aggregation and the third layer only global aggregation. By restricting
the input graphs to not have self-loops, the authors avoid having to deal with irreflexivity. In the first
layer, the  aggregation function maps every multiset of $n$ successor embeddings
to $10^n$ so that a vertex with $n$ successors receives the
embedding $10^n$. In the second layer,  sum aggregation adds the embeddings
of all successors, and the combination function pairs this sum with the old
embedding, resulting in the
embedding
$$
  \Big(10^{|\Nmc_G^{\mn{out}}(v)|},
  \sum_{u\in \Nmc_G^{\mn{out}}(v)}10^{|\Nmc_G^{\mn{out}}(u)|}\Big).
$$
Finally, a global aggregation function inspects the multiset of all such pairs
and returns $1$ precisely if all first components are distinct and, whenever the
first component is $10^n$, the second is $1+10+\cdots+10^{n-1}$. The first
condition ensures that the numbers of successors are exactly
$0,\ldots,|V|-1$, while the second ensures that every vertex has as successors
exactly the vertices with a smaller number of successors.
This implies that for any two distinct vertices, the one with the larger number of successors has as a successor the one with the smaller number of successors, and therefore the edge relation is total and Lemma~\ref{lem:finordone} applies.
\begin{theorem}
   There is an AC-GNN$^{\mn{g}}$ that expresses linear order on 
   directed graphs without self-loops.\footnote{Apart from global aggregation, the GNN constructed in \cite{DBLP:conf/aaai/HaukeW26} actually uses aggregation over predecessors, but not over successors. It is, however, easy to see that the roles of predecessors and successors in the construction can be switched, because a binary relation is a linear order if and only if its converse is.}
\end{theorem}
In \cite{DBLP:conf/aaai/HaukeW26}, a related result is shown for undirected graphs, by suitably encoding directed ones. 

Clearly, the construction sketched above uses unusual aggregation functions. It is proved in \cite{DBLP:journals/corr/abs-2604-22870} that linear order can also be expressed using only sum aggregation, and that it is not necessary to assume that input graphs have no self-loops. This is based on the following characterization of linear order, where $\mn{hom}(G_1,G_2)$ denotes the set of all homomorphisms from graph $G_1$ to graph $G_2$ and $P_2$ is the path of length~2.
\begin{lemma}
\label{lem:finordtwo}
    A graph $G$ with $|V^G|=n$ is a strict linear
order if and only if $|E^G| = {n \choose 2}$ and $|\mn{hom}(P_2,G)|={n \choose 3}$.
\end{lemma}
The construction in \cite{DBLP:journals/corr/abs-2604-22870} uses six layers and
exploits the interaction between successor and global sum aggregation. It computes, in
parallel, the four quantities occurring in the lemma. Starting from the constant
embedding $1$, one successor sum yields the out-degree of every vertex and a subsequent
global sum therefore yields $|E^G|$. Two successive successor sums yield at every
vertex the number of directed paths of length~2 starting there, and a global sum
then yields $|\mn{hom}(P_2,G)|$. Global sums are also used to compute
${n\choose 2}$ and ${n\choose 3}$: a first global sum yields $n$, and summing this
constant value globally once more yields $n^2$, and once more yields $n^3$; the
required binomial coefficients are then obtained by affine combinations of
$n,n^2,n^3$. Finally, two further layers use ReLU to test the equalities
$|E^G|={n\choose 2}$ and
$|\mn{hom}(P_2,G)|={n\choose 3}$. 
\begin{theorem}
\label{thm:mauriceanddaumantas}
   There is a sum-AC-GNN$^{\mn{g}}$ with ReLU activation that expresses linear order. 
\end{theorem}
%

In view of Theorem~\ref{thm:sumboundeddegree}, it is also interesting to consider the case of graphs of bounded out-degree. Then,  the expressive power of sum-AC-GNN$^\gsf$s 
is more well-behaved~\cite{DBLP:journals/corr/abs-2604-22870}.
\begin{theorem}
\label{thm:globalsumboundeddegree}
GML$^\gsf$ = sum-AC-GNN$^\gsf$ $\cap$ FO with (t)ReLU activation on graphs of bounded out-degree.
\end{theorem}
An interesting aspect of this result is  that while the assumption of  graphs to have bounded out-degree effectively imposes a counting bound on successor aggregation, it does not impose such a bound on global aggregation. When the intersection with FO is dropped
from Theorem~\ref{thm:globalsumboundeddegree}, the
equality no longer holds. For instance \emph{at least half of the vertices in the graph satisfy $P_1$} is expressible
by a sum-AC-GNN$^\gsf$, but not in GML$^\gsf$.

\section{Recurrence}
\label{sect:recurrence}

In a recurrent GNN the number of message passing rounds is not predetermined by the model, but may depend on the input graph. This model appeared already in the pioneering GNN papers \cite{Gori2005} and~\cite{Scarselli2009}. Clearly, recurrence is needed to capture non-local graph properties such as reachability. However, even with a recurrent model such properties can be hard to learn in practice due to problems such as over-squashing \cite{DBLP:conf/iclr/0002Y21} and over-smoothing \cite{DBLP:conf/aaai/LiHW18}.
In particular, the contribution to embedding vectors of far away vertices diminishes extremely quickly. 
For this reason, GNNs with a fixed number of layers are currently the predominant model.

A \textbf{recurrent GNN (rec-GNN)} repeatedly applies a single GNN layer of the same input and output  dimension $\delta \geq |\Pi|$. Each vertex's initial embedding is padded with zeros to dimension~$\delta$. One challenge of recurrent GNNs is that one needs to choose a termination condition and, more generally, decide how acceptance should be defined. Some form of fixed-point semantics is a natural choice, but without additional mechanisms, the computed embeddings are clearly not guaranteed to ever reach a fixed point.
%
The early GNN models in \cite{Gori2005,Scarselli2009} require the update map of the embeddings to be a contraction. The Banach fixed-point theorem then guarantees that repeated updates converge to a unique fixed point. They also propose methods for enforcing the contraction condition during training. To our knowledge, however, the expressive power of these original models has not yet been studied from a logical perspective.

The first logical characterization of a recurrent GNN model is given in \cite{DBLP:conf/aaai/PfluegerCK24}, where acceptance is defined via a very general notion of fixed point: a recurrent GNN is equipped with a distinguished set $S\subseteq \mathbb{R}^\delta$ of embeddings and a vertex is accepted if from some message passing round on, its embedding is always in $S$. 
We refer to this as \textbf{general fixed-point acceptance}.
The expressive power of such GNNs is studied
relative to a logic $\mathrm{LocMMFP}$, introduced in the same article, that extends a certain local fragment of first-order logic with a unary fixed-point operator over semantically, but not necessarily syntactically monotone formulas. 
%
In addition, the authors admit aggregation over predecessors.
The  characterization is then in terms
of a logic \(\mathrm{MMFP}(\mathrm{GML}^{-})\) related
to the \textbf{two-way graded modal $\mu$-calculus}, the extension of the modal $\mu$-calculus with the forward and backward counting modalities  \cite{DBLP:journals/lmcs/BonattiLMV08}.
A main difference is that \(\mathrm{MMFP}(\mathrm{GML}^{-})\)
uses a semantic monotonicity condition, whereas $\mu$-calculi use a syntactic one. We do not know whether the two logics have the same expressive power. For the case without backward modalities and over potentially infinite but finitely branching models, it follows from results in \cite{DBLP:journals/lmcs/EnqvistV19}
that they do. 
%
%
 The following is the main result of \cite{DBLP:conf/aaai/PfluegerCK24}. Note that the aggregation, combination, and classification functions of GNNs  are  unrestricted, even admitting noncomputable functions.
\begin{theorem}
\(\mathrm{MMFP}(\mathrm{GML}^{-})\) = LocMMFP $\cap$ rec-GNN$^{\,\mn{in}}$
with  general fixed-point acceptance.
\end{theorem}
We remark that \cite{DBLP:conf/aaai/PfluegerCK24} also studies an additional acceptance condition where the number of message-passing rounds is determined by a function of the graph size.

A  different acceptance condition is adopted in \cite{DBLP:conf/nips/AhvonenHKL24}. Again a set $S\subseteq \mathbb{R}^\delta$ is distinguished, but here a vertex is accepted if it receives an embedding from $S$ in any message passing round. We refer to this as \textbf{reachability acceptance}. The characterizations from   \cite{DBLP:conf/nips/AhvonenHKL24} involve the
 \textbf{graded modal substitution calculus (GMSC)}, which extends the modal substitution calculus, introduced in \cite{Kuusisto13} to characterize finite message-passing automata, with counting modalities. Let $\mathcal{B} = \{X_1, \ldots, X_n\}$ be a set of Boolean variable symbols. 
%
%
A \textbf{$\bm{(\Pi, \mathcal{B})}$-program} of $\GMSC$ consists of two lists 
$$
X_1(0) \colonminus \varphi_1,\ \ldots,\ 
X_n(0) \colonminus \varphi_n
\qquad\qquad
X_1 \colonminus \psi_1,\ \ldots,\ 
X_n \colonminus \psi_n
$$
%
where $\varphi_1, \ldots, \varphi_n$ and $\psi_1, \ldots, \psi_n$ are GML formulas  over $\Pi$ and $\Pi \cup \mathcal{B}$, respectively. That is, the formulas $\psi_i$ can use the variables from \Bmc as additional propositional letters.
The expressions $X_i (0) \colonminus \varphi_i$ are called \textbf{base clauses} while the expressions $X_i \colonminus \psi_i$ are  \textbf{induction clauses}. The program is equipped with a set of \textbf{appointed predicates} $\cA \subseteq \mathcal{B}$.
%
%
%
%
The semantics of GMSC can be defined compactly by translating programs to GML formulas. For each variable $X_i$ and $n \in \N$, we define an \textbf{$n$th iteration formula} $X^{n}_{i}$,  as follows:
%
%
     $X^0_i=\varphi_i$ and
    $X^{n+1}_i$ is obtained by simultaneously replacing each variable $X_j$ appearing in $\psi_i$ by $X_j^n$.
%
%
For a GMSC-program $\pi$  with appointed predicates \Amc,
a $\Pi$-labeled graph $G$ and $v \in V^G$, one then defines $G, v \models \pi$ if $G, v \models X_k^\ell$ for some appointed predicate $X_k \in \cA$ and some $\ell \in \N$. 

We remark that GMSC is orthogonal in expressive power to the graded modal $\mu$-calculus. It is argued in \cite{DBLP:conf/nips/AhvonenHKL24} that GMSC can
express the \emph{center-point property: there exists an $n \in \N$ such that every  maximal directed path from \(v\) is finite and has length \(n\)}, whereas this property is not definable in the  graded modal $\mu$-calculus, and in fact not even in monadic second-order logic (MSO). Conversely, $\GMSC$ can express the
$\mu$-fragment of the graded modal $\mu$-calculus, but fails
to express the $\nu$-fragment, and in fact even simple
properties such as \emph{no vertex labeled $P$ is reachable} are not definable, see \cite{DBLP:conf/nips/AhvonenHKL24,Kuusisto13}. 

We first report the characterizations from \cite{DBLP:conf/nips/AhvonenHKL24} that are unconditional, that is, not relative to some logic such as FO or LocMMFP.  Recall that  
 $\omega$-GML was introduced in Section~\ref{sect:uncond}, there in a depth-bounded version.
\begin{theorem}
\label{thm:ourabsolute}
With reachability acceptance,
\begin{enumerate} 
\item $\omega$-GML = rec-GNN;

\item GMSC = rec-GNN$[F]$ = sum-AC-rec-GNN$[F]$ with (t)ReLU activation.

\end{enumerate}
\end{theorem}
The formalisms in Point~1 are, in general, strictly more expressive than those in Point~2. For instance, they
can define the \emph{vertices with an even number of successors}.
Another contribution of \cite{DBLP:conf/nips/AhvonenHKL24} consists in characterizations that are  relative
to MSO. Note that characterizations relative to FO make little sense in the recursive case as they exclude all non-local properties, leaving MSO as the natural candidate.
Relative to MSO, the difference between the formalisms in Points~1 and~2 
of Theorem~\ref{thm:ourabsolute} vanishes. 
\begin{theorem} 
With reachability acceptance and relative to MSO-definable vertex properties,
GMSC $=$ $\omega$-GML $=$ rec-GNN$[\mathbb{R}]$ $=$ rec-GNN$[F]$  $=$   sum-AC-rec-GNN$[F]$  $=$   sum-AC-rec-GNN$[\mathbb{R}]$, the latter two with (t)ReLU activation.
\end{theorem}
We remark that  \cite{DBLP:conf/nips/AhvonenHKL24} also discusses further acceptance conditions, among them the general fixed-point acceptance of  \cite{DBLP:conf/aaai/PfluegerCK24}, see also the appendix of the technical report \cite{DBLP:journals/corr/abs-2405-14606}.


Bollen et al.\ \cite{DBLP:conf/kr/BollenBVV25}  study recurrent GNNs equipped with a Boolean-valued halting function on vertex embeddings. Computation terminates at the first round in which this function returns true at every vertex, and then a  classification function is applied. We refer to this as \textbf{global halting acceptance}.
\begin{theorem}
\label{thm:bollen}
   Graded modal $\mu$-calculus $\subseteq$ sum-AC-rec-GNN with ReLU activation and global halting acceptance where halting and classification functions are simple thresholds.
\end{theorem}
With simple thresholds, we mean the same thresholds that
we commonly assume for GNN classification functions in this survey, as discussed in Section~\ref{preliminaries}.
Notably, the GNNs constructed in the proof of Theorem~\ref{thm:bollen} are guaranteed to halt on every input graph. In \cite{DBLP:journals/corr/abs-2604-25551}, it is proved that Theorem~\ref{thm:bollen} also applies to two other acceptance conditions, on undirected graphs. In the first condition, one simply admits only rec-GNNs that,  on every input graph, compute a sequence of embeddings that stabilizes after finitely many steps, without specifying a mechanism that achieves this. The second condition is similar, but requires the classification to stabilize in place of the embedding. It is also proved that rec-GNNs that use the first acceptance condition have exactly the same expressive power as rec-GNNs with global halting acceptance that are invariant under graded bisimulation. 


\section{Static Analysis: Emptiness and Verification}
\label{sect:staticanalysis}

With a \textbf{static analysis problem}, we mean a decision problem that receives as an input  a GNN and analyzes its behaviour.
From an application perspective, verification of safety properties
is perhaps the most important such problem. From a logic perspective and as a foundational case, emptiness and related problems such as containment and equivalence also suggest themselves. 
 In this section, we survey known results on GNN static analysis. We start with emptiness and return to verification in Section~\ref{sect:verification}.

 The \textbf{emptiness problem} for GNNs is to decide, given 
a GNN \Gmc, whether \Gmc accepts no pointed graph at all. One approach to emptiness and other static analysis problems is via logic.
If, in particular, we are working with a class of GNNs that can be effectively translated into equivalent formulas of some logic \Lmc, then emptiness of a GNN \Nmc can in principle be decided
by constructing the associated \Lmc-formula $\phi_\Nmc$ and deciding its  unsatisfiability in finite models.  As we had seen in previous sections, however, for many important GNN classes it is difficult to find a corresponding logic, 
so this route is not always available. Moreover, the translation of a GNN into a logical formula often incurs a significant blowup and thus decidability via logic might not yield tight complexity bounds.

If a GNN is used as an input to an algorithm, it needs to be finitely presented. We thus tacitly assume throughout this section that the weights in feedforward neural networks that represent combination functions are rational numbers. We also assume w.l.o.g.\ that FNNs that represent combination functions do not have hidden layers, cf.\ Section~\ref{preliminaries}.

\subsection{Drosophila: Max Aggregation}
\label{sect:maxempti}

We start with max aggregation as a particularly well-behaved case and show that it admits a straightforward algorithm for deciding emptiness in the style of the widely known K-worlds algorithm for satisfiability in modal logic. We start with two fundamental observations.
With $||\Gmc||$, we mean the
size of a suitable representation of the GNN~\Gmc, measured in bits. In particular, the numerator and denominator of each weight and bias are encoded in binary.
\begin{lemma}
\label{lem:bitlength}
Let \Gmc be a max-AC-GNN
with (t)ReLU activation. 
Then every component of every embedding vector computed by~$\Gmc$,
across all input graphs, is a rational number of binary length $O(||\Gmc||^2)$.
\end{lemma}

To see this, observe first that 
affine transformations with rational coefficients and applications
of (t)ReLU preserve rationality. For each layer \(i\), let \(d_i\) be the product of the denominators of all its weights and biases. Put
$
D_0=1$ and $D_i=\prod_{j=1}^{i}d_j.
$
An induction on $i$ shows that all values computed at layer $i$  belong to
$
\frac{1}{D_i}\mathbb Z.
$
We have $\log D_L 
=\sum_{i=1}^{L}\log d_i
\in O(||\Gmc||)$, and thus all relevant  denominators have linear bit length. For the numerators, we determine an upper bound $M_i$ on the
absolute values computed up to layer $i$, with $M_0=1$.
Since max aggregation does not increase absolute values
and every affine transformation involves at most
$||\Gmc||$ coefficients, each of absolute value at most
$2^{||\Gmc||}$, we may take
$
M_i = (||\Gmc||+1)2^{||\Gmc||}M_{i-1}.
$
Thus $\log M_L\in O(||\Gmc||^2)$.
Writing each computed value as $a/D_L$ gives
$|a|\leq M_LD_L$, and hence also the numerators have
polynomial binary length.
\begin{lemma}
\label{lem:degree}
    Let \Gmc be a max-AC-GNN with $L$ layers, with embedding
dimensions $\delta_0,\dots,\delta_L$.
Then \Gmc is empty or it 
accepts a pointed tree of depth at most $L$ and
out-degree at most
$
  B=\sum_{i=0}^{L-1}\delta_i.
$
\end{lemma}
Indeed, unraveling a pointed graph $(G,v)$ into a tree of depth $L$ and with root $v$ preserves the embeddings
computed at $v$. We can then reduce the
out-degree by retaining, for each layer $i$ and each component
of the max aggregate in that layer, one successor at which
the maximum is attained. This requires at most $B$ successors
per vertex. Note that every layer is relevant for every vertex since the embedding from the previous layer is fed directly into the combination function.

\smallskip

Lemmas~\ref{lem:bitlength} and~\ref{lem:degree} enable a non-deterministic polynomial space algorithm for the non-emptiness of max-AC-GNNs with (t)ReLU activation in the style of the K-worlds algorithm.
The algorithm guesses a sequence of vectors
$\bar x^0,\dots,\bar x^L$ of rational numbers,
each component of bit length 
$O(||\Gmc||^2)$,  representing the embeddings of the root of a pointed tree at all layers.
It then checks that the last
vector is accepted by the classification function and  invokes a recursive procedure
$\textsc{Check}(\bar x^0,\dots,\bar x^k)$, with $k=L$,
which verifies that the  vectors given as arguments can be realized
at a vertex up to layer $k$.
 $\textsc{Check}$  first verifies that $\bar x^0\in\{0,1\}^{\delta_0}$.
If $k=0$, it accepts. Otherwise, it guesses  $b \leq B$
sequences of  vectors
$
  \bar x^0_j,\dots,\bar x^{k-1}_j$, $1\leq j\leq b,
$
each component of bit length 
$O(||\Gmc||^2)$.
For  $1\leq i\leq k$, it verifies that
$
  \bar x^i =
  \mn{com}_i\bigl(
    \bar x^{i-1},
    \max_{1\leq j\leq b}\bar x^{i-1}_j
  \bigr).
$
It then recursively calls
$\textsc{Check}(\bar x^0_j,\dots,\bar x^{k-1}_j)$
for  $1\leq j\leq b$.

By the observations above, the algorithm accepts exactly when
$\Gmc$ is nonempty. It clearly needs only  polynomial space and, by Savitch's theorem, yields a \PSpace upper bound.
A corresponding lower bound is obtained from  Theorem~\ref{thm:maxGNN} and the fact that satisfiability in ML is \PSpace-complete \cite{DBLP:books/cu/BlackburnRV01}. In particular, the translation from ML to max-AC-GNNs in the proof of Theorem~\ref{thm:maxGNN} uses only rational weights and biases and is polynomial.
\begin{theorem}
\label{thm:maxpspace}
 Emptiness of max-AC-GNNs with (t)ReLU activation is \PSpace-complete.
\end{theorem}
We remark that there is no 
obvious way to obtain the upper bound in Theorem~\ref{thm:maxpspace} from (the proof of) Theorem~\ref{thm:maxGNN} because the translation from max-AC-GNNs to ML in the proof of the latter is not polynomial. We are not aware that the succinctness has been analyzed in the literature, but we conjecture that a translation with a single exponential blowup is possible based on Lemma~\ref{lem:bitlength}, and that such a blowup cannot be avoided even when the size of a formula is taken to mean the number of its subformulas. 

\subsection{Sum Aggregation}

The situation becomes more involved when  max aggregation
is replaced with sum aggregation. Nevertheless, a result of Benedikt et
al.~\cite{DBLP:journals/tocl/BenediktLT26} shows that the
\PSpace\ upper bound can be retained for truncated ReLU activation. 
The result  also encompasses incoming aggregation.  For the special case without incoming aggregation and with
integer parameters, the same  was shown in~\cite{DBLP:conf/ijcai/NunnSST24}.
We remark that it is easy to 
see that also 
Theorem~\ref{thm:maxpspace} can be extended to incoming aggregation.
In contrast, some of the results discussed later in this section cannot.
\begin{theorem}
\label{thm:benediktone}
Emptiness of sum-AC-GNN$^{\,\mn{in}}$s with tReLU  activation
is \PSpace-complete.
\end{theorem}
To prove this, one first observes that  for tReLU activation, Lemma~\ref{lem:bitlength} still applies, with essentially the same proof. In particular, sum aggregation and tReLU introduce no new denominators beyond those arising from the rational parameters. 
One can also prove a single exponential bound on the degree of witnessing trees, replacing  Lemma~\ref{lem:degree}. 
In fact, it is shown in \cite{DBLP:journals/tocl/BenediktLT26} that for tReLU activation,
the constraints that a 
particular sequence of embedding vectors $\bar x^0,\dots,\bar x^k$ at a vertex $v$ imposes on the successors of $v$ can be expressed by a system of linear inequalities whose variables represent the number of times a sequence of $k$ embeddings is realized at a successor or predecessor. A small solution theorem for integer linear constraints
then implies that, whenever the system has a solution, it also
has one in which only polynomially many variables are
nonzero and their values have polynomial bit length. These observations make it possible to adapt the algorithm for max aggregation presented in Section~\ref{sect:maxempti}, which gives the \PSpace upper bound.
The 
\PSpace lower bound is again by reduction from satisfiability in ML. 
It is also observed in \cite{DBLP:journals/tocl/BenediktLT26} that if the number of layers is bounded by a constant, then the \PSpace upper bound reduces to a \coNP-one, and in fact emptiness is 
\coNP-complete. The lower bound is proved by a reduction from 3SAT to nonemptiness, requires only two layers, and is essentially independent of the aggregation function. The same applies to Theorem~\ref{thm:maxpspace}, and also to Theorem~\ref{thm:benediktrelu} below.

\smallskip

The authors of \cite{DBLP:journals/tocl/BenediktLT26} also prove
decidability for the class of eventually constant activation functions.
\begin{theorem}
\label{thm:benedikttwo}
For sum-AC-GNN$^{\,\mn{in}}$s with 
activation functions that are 
eventually constant and computable, emptiness
is decidable.
\end{theorem}
This is proved by a (non-polynomial) reduction to satisfiability in the logic Presburger-ML,  discussed in Section~\ref{sect:uncond}, extended with backward modalities. The decidability of finite satisfiability in this logic was proved in \cite{DBLP:conf/fsttcs/BednarczykOPT21}, and it follows from
the results in \cite{DBLP:journals/tocl/BenediktLT26} that this problem is \PSpace-complete.
 To enable the reduction, 
one first shows that with  eventually constant activation,  on every layer of a sum-AC-GNN only finitely many embedding vectors can be computed, across all input graphs. This is called a \textbf{finite spectrum} in
\cite{DBLP:journals/tocl/BenediktLT26}, and one may think of it as a (weak) replacement of Lemma~\ref{lem:bitlength}. 

\smallskip

The picture changes significantly when we replace truncated ReLU
with  standard ReLU  or other piecewise linear, but unbounded activation functions. Due to the unboundedness, the
finite spectrum property fails: already a one-layer sum-AC-GNN can
compute the out-degree of a vertex, and thus produce arbitrarily
large values. Nevertheless, Benedikt et
al.~\cite{DBLP:journals/tocl/BenediktLT26} obtain another
decidability result.
Note that incoming aggregation is not supported.
\begin{theorem}
\label{thm:benediktrelu}
 For sum-AC-GNNs with a piecewise linear activation function with rational coefficients, emptiness is 
$\coNExpTime$-complete. 
\end{theorem}
The proof again exploits a connection with Presburger arithmetic,
but in a rather different way than Theorem~\ref{thm:benedikttwo}.
Instead of enumerating finitely many possible embedding vectors,
the authors describe all possible sequences of embeddings at a
vertex by formulas of \emph{existential Presburger arithmetic
with stars}. The star operator describes the closure of a set
of integer vectors under finite sums, and can thus be used to
capture sum aggregation over arbitrarily many successors.
The required formulas can be constructed in polynomial time from the
GNN
 and the nesting depth of stars is bounded by the number of GNN layers. 
Finite satisfiability of existential Presburger
arithmetic with stars is \NExpTime-complete, and \NPclass-complete if the nesting depth of stars is bounded by a constant \cite{DBLP:journals/tocl/BenediktLT26}.
This yields the upper bound in Theorem~\ref{thm:benediktrelu}.
The lower bound is established by a reduction 
from  finite satisfiability of existential Presburger
arithmetic with stars.

\smallskip

Extending the GNN model in Theorem~\ref{thm:benediktrelu} with either
incoming aggregation or global aggregation leads to
undecidability of emptiness. If both are present, then 
undecidability already arises
for truncated ReLU \cite{DBLP:journals/tocl/BenediktLT26}.
\begin{theorem}
\label{thm:benediktundec}
Emptiness is undecidable for the following classes of GNNs:
\begin{enumerate}
\item sum-AC-GNN$^{\,\mn{in}}$s with ReLU activation;
\item sum-AC-GNN${\,^\mn{g}}$s with ReLU activation;
\item sum-AC-GNN$^{\,\mn{in}{+}\mn{g}}$s
      with truncated ReLU activation.
\end{enumerate}
\end{theorem}
The proofs are by reductions from Hilbert's tenth problem.
The basic approach is to represent natural numbers by cardinalities
of suitable sets of vertices and to express addition
 through counting. Multiplication is expressed by enforcing that each of a certain number of vertices has
a prescribed number of neighbors, thereby representing a product
of two cardinalities. Incoming aggregation and global aggregation
provide different ways of checking the conditions needed for
such constructions. The recent \cite{benedikt2026decidingtwovariablelogicglobal} complements Point~3 by showing that decidability is regained with tReLU activation when every GNN layer aggregates either locally (over successors and possibly predecessors) or globally, but not both.

We finally mention that \cite{DBLP:journals/tocl/BenediktLT26}
also considers a universal form of emptiness, asking whether
there is a finite input graph on which every vertex is accepted.
This problem is undecidable in all three settings listed in
Theorem~\ref{thm:benediktundec}, while it remains decidable
for sum-AC-GNN$^\mn{in}$s with eventually constant
activation functions.



\subsection{Mean Aggregation}

We are not aware of any articles that study  emptiness or other static analysis problems for GNNs with mean aggregation. However, the following is a consequence of Theorem~\ref{thm:meanheaviabs} and the fact that finite satisfiability for Presburger-ML is \PSpace-complete \cite{DBLP:journals/japll/DemriL10}.
\begin{theorem}
    Emptiness of mean-AC-GNNs with Heaviside activation is decidable.
\end{theorem}

\subsection{Verification}
\label{sect:verification}

Verification of GNNs is important for ensuring that their
predictions satisfy desired safety and robustness guarantees,
see e.g.~\cite{DBLP:conf/kdd/ZugnerG19} and the survey
\cite{Günnemann2022}. In connection with modal logic, 
GNN verification has been studied in \cite{DBLP:conf/ijcai/SalzerST25,DBLP:conf/kr/ChernobrovkinSS26}. We discuss the verification problems considered in those articles and state the obtained results.

We follow \cite{DBLP:conf/ijcai/SalzerST25,DBLP:conf/kr/ChernobrovkinSS26} in defining  verification problems for GNNs that deviate from the
main model considered in this survey in the following 
way. Instead of a $\Pi$-labeled graph, the input is a pointed directed graph endowed with an  embedding  $\lambda^0: V^G \rightarrow \mathbb{Q}^m$. The embedding, which should
be thought of as a richer set of vertex features than the Boolean features provided by a $\Pi$-labeling,
is used directly as the initial embedding of the GNN. 

Let \Lmc be a language for defining vertex properties
over \textbf{embedded graphs}, that is, directed graphs
with an embedding  $\lambda: V^G \rightarrow \mathbb{R}^m$.
Further, let $\Gmf$ be a class of GNNs.
For an \Lmc-expression~$\varphi$, write
$\llbracket\varphi\rrbracket$ for the class of pointed embedded graphs
that satisfy $\varphi$ and
$\llbracket\Gmc\rrbracket$ for the
class accepted by a GNN $\Gmc \in \Gmf$. Three natural verification problems, studied in~\cite{DBLP:conf/kr/ChernobrovkinSS26}, are as follows.
\smallskip
\begin{description}
\item[\Lmc-Sufficiency for \Gmf.] Given a GNN $\Gmc\in \Gmf$ and an \Lmc-formula 
$\varphi$, decide whether
$\llbracket\varphi\rrbracket
 \subseteq\llbracket\Gmc\rrbracket$.

\item[\Lmc-Necessity  for \Gmf.] Given a GNN $\Gmc \in \Gmf$ and an \Lmc-formula 
$\varphi$, decide whether
$\llbracket\Gmc\rrbracket
 \subseteq\llbracket\varphi\rrbracket$.

\item[\Lmc-Consistency  for \Gmf.] Given a GNN $\Gmc \in \Gmf$ and an \Lmc-formula
$\varphi$, decide whether
\mbox{$\llbracket\Gmc\rrbracket\cap
 \llbracket\varphi\rrbracket\neq\emptyset$}.

\end{description}
\smallskip
We refer to the input $\varphi$ of the above problems as a \emph{specification}.
These problems are equally meaningful on $\Pi$-labeled graphs, and in this case
logics such as GML and Presburger-ML are natural choices for \Lmc. 

An additional verification problem is considered in 
\cite{DBLP:conf/ijcai/SalzerST25}. It relates to the view of a
GNN \Gmc as transforming an embedded graph $G=(V,E,\lambda^0)$
into an embedded graph \(
\mathcal G(G)=(V,E,\lambda^L).
\)
Note that this is the setting of the results in  Section~\ref{sect:GNNWL}. 
\smallskip
\begin{description}
\item[\Lmc-Verification for \Gmf.] Given a GNN $\Gmc\in \Gmf$ and \Lmc-expressions
$\varphi,\psi$ (the pre- and postcondition), decide whether  $(G,v) \in \llbracket \varphi \rrbracket$ implies $(\Gmc(G),v) \in \llbracket \psi \rrbracket$ for all pointed embedded graphs $G$ and $v \in V^G$.
\end{description}
\smallskip
The last problem generalizes the first three for many choices of \Lmc. Indeed, sufficiency is verification with the 
specification as precondition and the GNN's classification condition as postcondition. Necessity is obtained by taking the negations of both conditions, and consistency is the complement of verification with the given specification as precondition and the negation of the classification condition as postcondition.

\smallskip
We turn to the results of~\cite{DBLP:conf/ijcai/SalzerST25,DBLP:conf/kr/ChernobrovkinSS26}.
They concern \textbf{quantized GNNs}, which use
finite arithmetic, such as  floating-point and
fixed-point arithmetic as discussed in Section~\ref{preliminaries}.
In particular, the initial embeddings, the parameters of the GNN, and all intermediate embedding vectors take their values in the finite number system. Their specification languages are closely related
to the MPLang family  \cite{DBLP:journals/pacmmod/BarceloGLPB26} and may be viewed as variants of modal sum logic (MSL) from Section~\ref{sect:uncond}.
 For an activation function \mn{act}, we use  $\mathrm{MSL}_{\mn{act}}$ to denote the variant of MSL in which formulas and numerical terms are constructed by the grammar
 $$
  \varphi ::= \neg\varphi \mid \varphi\land\varphi
                   \mid t > c \qquad
  t ::= c \mid x_i \mid ct \mid t+t \mid\Sigma t \mid \mn{act}(t),
$$
where   $x_i$ denotes the $i$-th component of the
embedding vector at the current vertex. 
 The extension $\mathrm{MSL}^g_{\mn{act}}$ of $\mathrm{MSL}_{\mn{act}}$
additionally has global sum terms
\(\Sigma^g t\) that correspond to global aggregation in GNNs, interpreted
as $\sum_{u\in V^G}t(G,u)$.
If constants in numerical terms are restricted to be from some finite number system and all arithmetic is carried out in that system,
we speak of \textbf{quantized $\text{MSL}_{\mn{act}}$ and 
$\text{MSL}^g_{\mn{act}}$}.
 We state the following results from \cite{DBLP:conf/ijcai/SalzerST25} and \cite{DBLP:conf/kr/ChernobrovkinSS26} somewhat informally.
\begin{theorem}
\label{thm:quantized}~
%
%
\begin{enumerate}
\item
For quantized sum-AC-GNNs with  (t)ReLU activation and for specifications in quantized $\mathrm{MSL}_{\text{(t)ReLU}}$,
sufficiency, necessity, consistency, and verification
are \PSpace-complete.

\item
For quantized sum-AC-GNN$^{\,\gsf}$s with ReLU activation and for specifications in quantized $\mathrm{MSL}^g_{\text{ReLU}}$,
sufficiency and necessity are
$\mathrm{coNExpTime}$-complete and consistency is
$\mathrm{NExpTime}$-complete.
\end{enumerate}
All upper bounds in fact apply to all activation functions that can be computed in \PSpace.
\end{theorem}
In 
\cite{DBLP:conf/ijcai/SalzerST25,DBLP:conf/kr/ChernobrovkinSS26}, there is actually a fixed sequence $K_1,K_2,\dots$ of finite number systems of bit width $1,2,\dots$, and the bit width is given as an additional input in unary. While the lower bound in Point~1 of Theorem~\ref{thm:quantized} also holds for many fixed finite number systems, 
the lower bound in Point~2 relies on varying bit width.
The proof of the upper bound in Point~2 requires additional assumptions on the finite number system and, notably,  does not apply to floating point arithmetic as discussed in Section~\ref{preliminaries}.
All upper bounds are proved by translating into the specification logic and solving its finite satisfiability problem.
We also remark that, in the general form stated above, the verification problem is in fact  considered neither in \cite{DBLP:conf/ijcai/SalzerST25} nor in \cite{DBLP:conf/kr/ChernobrovkinSS26}. Nevertheless, the described results are consequences of the results in these articles.
It is interesting to 
contrast the decidability result in Point~2 of Theorem~\ref{thm:quantized} with the undecidability in the non-quantized setting, as stated by Point~2 of Theorem~\ref{thm:benediktundec}.

\section{Explanation and Monotonic GNNs}
\label{sect:explanation}

As in other areas of machine learning, explaining the predictions of a GNN is an
important topic, and several forms of explanation have been proposed. These include 
small subgraphs that account for a GNN inference, as in GNNExplainer
\cite{DBLP:conf/nips/YingBYZL19}, and counterfactual explanation, as in CF-GNNExplainer \cite{DBLP:conf/aistats/LucicHTRS22}.
%
%
Given the characterizations of GNNs in terms of logic highlighted in the previous sections, another natural approach is to use logical formulas as explanations. There are at least two natural variants.
At the level of an individual inference, suppose that a GNN $\mathcal G$
accepts a pointed graph $(G,v)$. A logical explanation may then be a formula
$\varphi$ that is satisfied at $(G,v)$ and provides a sufficient condition for
acceptance, in the sense that every pointed graph satisfying $\varphi$ is also
accepted by $\mathcal G$. At the level of the entire classifier, one may instead
ask for a formula $\varphi$ that is equivalent to $\mathcal G$ on all pointed
graphs. We refer to these  as \textbf{instance-level} and
\textbf{model-level logical explanations}, respectively.
A potential obstacle to model-level explanations is that, as we have seen, for many GNN variants no logic of the same expressive power is known. One could  resort to a strictly more expressive logic. One can also be more modest and only seek \textbf{sound explanations}, meaning a logical formula $\varphi$, or a set thereof, such that whenever $G,v \models \varphi$, then the GNN accepts $(G,v)$; cf.\ the sufficiency problem in Section~\ref{sect:verification}. Needless to say, one would then nevertheless want $\varphi$ to be as informative as possible. 

A considerable part of the literature on explaining GNNs with logic has concentrated on explanations that take the form of non-recursive Datalog programs, restricted to be tree-shaped \cite{DBLP:conf/iclr/CucalaGKM22,TenaCucala2023,DBLP:conf/kr/MorrisCG024,
DBLP:journals/corr/abs-2606-17882}. The main
reason for this choice appears to be that such programs are considered to be easily comprehensible by a user. Their expressive power is exactly identical to that of the existential fragment ML$^\exists$ of ML in which formulas are formed according to the rule $\varphi,\psi ::= P \mid \varphi \wedge \psi \mid \varphi \vee \psi \mid \Diamond \varphi$. In this survey, we shall present all results in terms of ML$^\exists$ rather than  Datalog. It follows from the results in the previous sections that  the expressive power of ML$^\exists$ is much lower than that of standard GNN variants. However, one may still hope that they are useful for sound explanations.

This is explored in \cite{DBLP:conf/kr/MorrisCG024},
where sound logical explanations for sum-AC-GNNs with
ReLU activation are studied. The GNNs considered have
multiple output components, called \emph{channels}, each
of which defines a vertex classifier by thresholding.
The authors identify a sufficient condition, called
\emph{unboundedness}, for an output channel to admit no
satisfiable sound $\mathrm{ML}^\exists$ explanation.
Remarkably, their experiments show that conventionally
trained GNNs often have only unbounded output channels
and thus admit no sound $\mathrm{ML}^\exists$  explanations whatsoever, even when
achieving almost perfect accuracy on data that has been generated so
that it is possible to achieve perfect accuracy  by an
$\mathrm{ML}^\exists$ classifier.
On the positive side, the authors also identify conditions
under which sound explanations can be extracted and
demonstrate that modifications to the training procedure
can increase their number, albeit at the expense of
prediction accuracy.

Another approach to guarantee the existence of model-level
logical explanations is to restrict the architecture of GNNs.\footnote{Much of the literature surveyed below is concerned with link prediction in knowledge graphs. However, the results also apply to vertex classification, and we focus on this task for uniformity.}
This has motivated the study of monotonic GNNs.
Intuitively, monotonicity means that a positive prediction
cannot become negative when edges or vertex labels are
added to the input graph, possibly together with new vertices. In other words, the predictions of monontonic GNNs should be preserved under injective homomorphisms. The injectivity requirement is needed for sum aggregation, which can distinguish the number of successors. For max aggregation, preservation holds even under arbitrary homomorphisms.
A natural way to ensure this behaviour is as
follows \cite{DBLP:conf/iclr/CucalaGKM22,TenaCucala2023,
DBLP:journals/ai/CucalaGMK26}.
A \textbf{monotonic GNN} is a GNN that uses max or sum aggregation,
nonnegative weights in the FNNs representing combination functions,
nondecreasing activation functions with nonnegative range,
such as (t)ReLU, and a nondecreasing threshold classifier. 
Note that all embeddings computed by such a GNN are
nonnegative, so adding neighbors cannot decrease the result
of sum and max aggregation.
Let $\mathrm{GML}^\exists$ denote the extension of
$\mathrm{ML}^\exists$ with graded modalities
$\Diamond_{\geq k}$.
The following summarizes results from
\cite{DBLP:conf/iclr/CucalaGKM22,TenaCucala2023,
DBLP:journals/corr/abs-2606-17882}.
\begin{theorem}
\label{thm:monotonicGNN}
~
\begin{enumerate}
\item
$\mathrm{ML}^\exists =$ monotonic max-AC-GNNs
with (t)ReLU activation.
\item
$\mathrm{GML}^\exists =$ monotonic sum-AC-GNNs
with (t)ReLU activation. 
\end{enumerate}
\end{theorem}
Thus, every monotonic GNN admits a  model-level
logical explanation that is not only sound, but also complete. There is a small caveat regarding Point~2 of Theorem~\ref{thm:monotonicGNN}: with ReLU activation, the ``$\subseteq$'' direction fails for the threshold
classifiers assumed in this survey
and instead requires a classifier that may test a conjunction of thresholds on
different components of the final embedding~\cite{DBLP:journals/corr/abs-2606-17882}. 

\smallskip

The correspondence with logic is constructive: given a
monotonic GNN, an equivalent logical explanation
can be effectively extracted
\cite{DBLP:conf/iclr/CucalaGKM22,TenaCucala2023,
DBLP:journals/ai/CucalaGMK26}.
The basic approach is to enumerate candidate
formulas and test whether they are sound explanations. 
For max aggregation, soundness can be checked by
evaluating the GNN on a small graph representing the
candidate formula, exploiting preservation under
homomorphisms \cite{DBLP:conf/iclr/CucalaGKM22}. The situation is considerably more complicated for sum
aggregation since arbitrarily many neighbors may contribute
to the computation. It is shown in \cite{TenaCucala2023}, however, that there
is a computable bound on the number of neighbors that
need to be considered.
For obtaining a complete model-level explanation, a sufficiently rich collection of sound explanations may be combined by disjunction. In fact, the theoretical constructions establish bounds on the size
and shape of the sound explanations to be considered. In practice, however, this is hardly feasible and working with sound but incomplete explanations is more realistic. Indeed, experiments show that restricting extraction
to short sound explanations can account for a large
proportion of predictions on benchmark datasets, in particular for max aggregation
\cite{DBLP:conf/iclr/CucalaGKM22,
DBLP:journals/ai/CucalaGMK26}.

An approach to instance-level explanation for monotonic max- and sum-AC-GNNs (and a combination of max and sum)  was developed in \cite{DBLP:journals/ai/CucalaGMK26}. The basic idea is to identify a small part of the input graph that suffices for acceptance, working backwards through the GNN computation, and to describe this part using a logical formula. For max aggregation, it suffices to retain successors that attain the relevant maxima in components of embedding vectors. For sum aggregation, sufficiently many contributing successors must be retained. The approach can be adapted to non-monotonic GNNs in the case of max aggregation~\cite{DBLP:conf/kr/CucalaG24}. 
It is shown experimentally in \cite{DBLP:conf/kr/CucalaG24} that instance-level
explanations for non-monotonic max-GNNs are practically more feasible than model-level explanations.

The authors of \cite{DBLP:conf/nips/MorrisH25}  study explanation for mean-AC-GNNs with nonnegative weights, both on the  model- and on the instance-level.
Such GNNs are not monotonic: for instance, the non-monotonic (and non-first-order) property \emph{there is at least one successor and at least half of the successors satisfy $P$} is still expressible.  For model-level explanations, they observe that GML$^\exists$-explanations are nearly trivialized: for every sound GML$^\exists$-explanation $\varphi$ of a mean-AC-GNN with non-negative weights, there is a finite set $S$ of GML$^\exists$-formulas of the simple form $\psi \wedge P_1 \wedge \cdots \wedge P_k$ with $\psi \in \{ \mn{true}, \Diamond \mn{true} \}$ such that $\varphi$ implies $\bigvee S$ and every formula in $S$ is a sound explanation. They also show that, on the instance level, explanations are always possible in terms of GML-formulas. More precisely, they use formulas built according to the rule
$\varphi,\psi ::= \mn{true} \mid P_i \mid \varphi \wedge \psi \mid
\Diamond (\psi_1,\dots,\psi_n) \wedge \Diamond_{\leq m} \mn{true}$
where $m \geq n$ and 
$G,v \models \Diamond (\psi_1,\dots,\psi_n)$ if there are distinct $(v,u_1),\dots,(v,u_n) \in E^G$ such that $G,u_i \models \psi_i$ for $1 \leq i \leq n$. The operator $\Diamond (\psi_1,\dots,\psi_n)$ is expressible in GML \cite{DBLP:conf/ki/BaaderKLT05}. 

We also mention here the results in \cite{DBLP:journals/corr/abs-2602-01856,DBLP:journals/corr/abs-2606-17882} which, while not directly concerned with explanation, are partly inspired by the work discussed above.  The authors show that for vertex properties definable by a (not necessarily monotonic) GNN, of the very general form introduced in Section~\ref{preliminaries}, preservation under embeddings, injective homomorphisms, and homomorphisms corresponds precisely to definability in GML$^{\exists,\neg}$, GML$^\exists$, and ML$^\exists$, respectively, where GML$^{\exists,\neg}$ extends GML$^\exists$ with negated propositional letters. This provides a semantic counterpart to Theorem~\ref{thm:monotonicGNN}.

An approach to obtaining explainable logical classifiers in the context of GNNs is pursued in \cite{pluska-et-al-kr24}. The authors consider graph classification rather than vertex classification, and work on undirected graphs. They use a GNN \Gmc trained on a set $E$ of example graphs to guide the learning of an interpretable logical classifier from $E$. The  classifier is not required to be equivalent to \Gmc, or even sound for \Gmc. They consider two GNN architectures,  GINs and GCNs~\cite{DBLP:conf/iclr/XuHLJ19,DBLP:conf/iclr/KipfW17}. The article introduces iterated decision trees~(IDTs), which represent formulas in a modal counting logic EMLC that has the same expressive power as~$C^2$, restricted to unary formulas.
For GCNs, EMLC is further extended with 
 relative counting modalities.  Every learned IDT can be translated into an equivalent formula of  extended EMLC. Experiments show that the resulting logical classifiers can achieve comparable or even higher prediction accuracy than the original GNN while remaining relatively succinct.

Another approach is pursued by Ragno et al.\ \cite{DBLP:conf/nips/RagnoPR25}. The authors introduce a GNN architecture designed so that a model-level logical explanation in the form of a GML formula can be read off from the weights learned during training. Their GNNs use sum aggregation and combination functions with nonnegative weights. A central idea is to apply a threshold at every layer, much like the classification function in the GNN model considered in this survey, so that each component of a vertex embedding can be interpreted as the truth value of a GML formula. To preserve differentiability during training, however, these thresholds are implemented only approximately.

\section{Transformers}
\label{sect:transform}


Since Vaswani et al.\ \cite{attentionall} have demonstrated the effectiveness of attention for capturing long-range dependencies in sequential data, transformers have emerged as one of the most influential architectures in modern artificial intelligence. 
Similarly to graph neural networks, their expressive power  has been analyzed via logical characterizations. In this section, we survey the related literature. We begin with 
transformers as recognizers of languages over strings and review their connections to first-order and temporal logic. Then, we move from strings to graphs
and consider graph transformers and their logical characterizations.


\subsection{The Transformer Architecture}

We define transformers in the way commonly used when studying logical characterizations.
With $S^+$, we denote the set of nonempty sequences 
of elements of the set $S$. We write $f: S^+ \rightarrow_{\mathit{sq}}
T^+$ to indicate that $f$ is a function from $S^+$ to $T^+$ that preserves the length of sequences. If $\bar x$ is an embedding vector, then $\bar x_i$ denotes its $i$th entry. Similarly, $M_{ij}$ denotes the element on the $i$th row and $j$th column of a matrix $M$.

Let $d$, $d_k$ and $d_v$ be positive integers. A \textbf{self-attention head} $H$ is a tuple  
$(\alpha,W_Q,W_K,W_V)$ where $\alpha : \mathbb{R}^+ 
\rightarrow_{\mathit{sq}} \mathbb{R}^+$ is an \textbf{attention function} and $W_Q$, $W_K$ and $W_V$ are the \textbf{query}, \textbf{key} and \textbf{value matrices} with  dimensions $d\times d_k$ for the former two and $d \times d_v$ for the third.
The attention head takes as input an $n\times d$-matrix $X$, for any $n$, and outputs the $n \times d_v$-matrix 
$$ 
\alpha\!\left(\frac{(XW_Q)(XW_K)^T}{\sqrt{d_k}}\right)(XW_V),
$$ 
where $\alpha$ is applied to each row separately. Several variants of the self-attention head exist, mainly relating to the choice of $\alpha$:
\begin{itemize} 
\item  \textbf{Soft attention} means  
$$
    \alpha(\bar x) := \softmax(\bar x) = \frac{e^{x_i - b_{\bar x}}}{\sum_{j = 1}^{\mid \bar x \mid} e^{x_j - b_{\bar x}}}
    \quad \text{ where }
    b_{\bar x} := \max\{ x_1, \dots, x_{|\bar x|} \}.
$$
%
%
%
\item \textbf{Unique-hard attention}, in the leftmost version, means
$$
\alpha(\bar x)_i := \mathrm{UH}(\bar x)_i =  
\begin{cases}
    1 &\text{if $i =  \min(\mathcal{I}_{\bar x})$}\\ 
    0 &\text{otherwise}
    \end{cases}
\quad \text{ where } \mathcal{I}_{\bar x} = \{\, i \mid \bar x_i = \max(\bar x) \,\}.
\
$$
 The rightmost version uses \emph{max} instead of \emph{min}. 

\item \textbf{Average-hard attention} means 
$$\alpha(\bar x)_i := \mathrm{AH}(\bar x)_i = 
\begin{cases}
\dfrac{1}{\mid{\mathcal{I}_{\bar x}}\mid}  & \text{ if } i \in \mathcal{I}_{\bar x} \vspace{1mm} \\   0 & \text{ otherwise}.
\end{cases}
$$
\item \textbf{Future masked soft attention} means
$$
\alpha(\bar x) := \softmax\!\left(
\mathrm{mask}\left(
\frac{(XW_Q)(XW_K)^T}{\sqrt{d_k}}
\right)\right)(XW_V),
$$
where softmax is applied row-wise and $\mathrm{mask}(S)_{ij} =
-\infty$ if $j \geq i$ and 
$\mathrm{mask}(S))_{ij} =S_{ij}$
otherwise.
If softmax is applied to a vector with all entries being $-\infty$, then the output is defined as the corresponding vector of zeros. 
The same convention applies to $\UH$. 
\end{itemize}

An \textbf{attention block} is an ordered collection of attention heads. An input to an attention block is an $n\times d$-matrix. This input is given to all the attention heads in the block (substituted for $X$ in the above formulas), and each of them outputs an $n\times d_v$-matrix. The output  is an $n\times d$-matrix $M$, defined as the 
product $U\cdot V$ where $U$ is the horizontal concatenation of the output matrices of the  $\ell$ attention heads, thus
of dimension $n\times(\ell d_v)$, 
and $V$ is a matrix of dimension $(\ell d_v) \times d$. 

A \textbf{decoder transformer} is built from the following components. 
    The input is a sequence of embedding vectors of dimension $d$. Computation can be started from a sequence of symbols (or ``tokens'') as well, but these are only used in the beginning to obtain embedding vectors.
    These are passed through an alternating sequence of attention blocks and feedforward neural networks, beginning with an attention block and ending with a feedforward neural network. FNNs map matrices to matrices as they are applied row-wise. Each attention block and  each FNN has a so-called \emph{residual connection} which means that its input and output are added together, producing the actual output.
    The final output is a matrix which is then multiplied by a fixed weight matrix. The last row of the resulting matrix is fed to softmax, which outputs a probability distribution over output tokens.
%
%
%
%
%

\subsection{Hard-Attention Transformers and LTL}

To enable comparison to logic, we assume the input to a transformer to be a \textbf{word graph}, i.e., a $\Pi$-labeled graph that takes the form of a directed path and in which every vertex is labeled by precisely one symbol from $\Pi$.

To compare transformers and logic, one has to decide how transformers should be used as acceptors. One approach is to  let $H\in\mathbb R^{n\times d}$ be the output of its last layer and fix a vector $\bar a\in\mathbb R^d$. We compute $z=H\bar a$ and accept the input word if and only if $z_n\geq0$.  The final softmax used to produce a probability distribution over output tokens is omitted.
This approach is adopted in \cite{YangChiangAngluin2024} by Yang, Chiang and Angluin who prove the following theorem. Here,  LTL refers to the version of \textbf{linear temporal logic} in which the temporal operators are  strict until and since, and formulas are evaluated at the last position of the input word.

\begin{theorem}[Yang--Chiang--Angluin \cite{YangChiangAngluin2024}]
Future-masked rightmost unique-hard attention transformers recognize exactly the
same languages as linear temporal logic LTL.
\end{theorem}

The above theorem implies that future-masked rightmost unique-hard attention transformers have exactly the expressive power of first-order logic, and therefore  recognize precisely the star-free languages. This follows essentially from the classical results from \cite{mcnaughton1971counter} and \cite{kamp1968tense}.

For further results on the expressive power of transformers
as formal-language recognizers, including connections to
logic, see
\cite{BarceloEtAl2024,Hahn2020,HaoAngluinFrank2022,
JeradEtAl2025}. A  survey is provided
in \cite{StroblMerrillChiangWeissAngluin2024}.

The preceding characterization concerns transformers with a fixed number of layers, evaluated once on the input word. Pérez, Marinković, and Barceló \cite{PerezMB19} study a different computation model in which an encoder first processes the input word and then a decoder is applied repeatedly. Each time, it receives the growing sequence of previously generated vectors and produces one additional vector. The number of decoding steps is unbounded, and the input is accepted if a generated vector reaches a designated accepting set. With average-hard attention and a certain kind of positional encoding, this model can simulate Turing machines. Note that recurrence enters through repeated decoding, while the decoder itself has a fixed finite number of layers.





\subsection{Graph Transformers}

We next consider graph transformers, that is, transformer architectures that run on $\Pi$-labeled graphs rather than on strings. In their
most basic form, graph transformers (GTs) completely ignore the edges
of the graph and only attend globally to vertices. Since this is a rather restricted model, it is usually  complemented with positional encodings.
This means that structural information is added to the input graph before running the GT, typically as additional features on vertices or on pairs of vertices \cite{BlackEtAl2024,FloraEtAl2026}. Among others, popular forms of positional encoding include Laplacian eigenvector coordinates and random-walk return probabilities for different walk lengths \cite{DwivediBresson2021,DwivediEtAl2022}. It is also possible to combine graph transformers with message passing in the style of GNNs, arriving at so-called GPS-networks~\cite{DBLP:conf/nips/RampasekGDLWB22,DBLP:conf/iclr/RosenbluthTRKG24}.\footnote{GPS stands for general, powerful, and scalable.} We are not aware that the expressive power of GTs or GPS-networks with positional encodings has been analyzed in terms of logic and therefore concentrate on the pure case without such encodings.

Recall that, throughout this survey,  GML$^\gsf$ denotes GML with global counting modalities. In this section,
we slightly deviate from this convention, referring to the same logic as GML$^{\gsf\csf}$ and writing GML$^{\gsf\nsf\csf}$ for GML
with non-counting global modalities. Likewise, PL$^{\gsf\csf}$ and
 PL$^{\gsf\nsf\csf}$ denote the modal logics whose only modalities
 are the counting global modality and the non-counting global modality,
 respectively. PL$^{\gsf\csf}$ is also known as counting propositional logic in \cite{john}, where it is considered on the level of graphs rather than vertices. 

A \textbf{graph transformer (GT)} of dimension \(d\) is a tuple \(T=(P,L_1,\ldots,L_k,C)\), where \(P\) is an FNN of type \(\mathbb{R}^{|\Pi|}\to\mathbb{R}^d\), each \(L_i\) is a \textbf{GT-layer} consisting of an attention block with unmasked soft attention or average hard attention followed by an FNN, with residual connections as described above, and \(C\) is a function \(\mathbb{R}^d\to\{0,1\}\) represented by an FNN whose final classification function is Heaviside.
Let $G$ be a
$\Pi$-labeled graph given as an input to~$T$. Starting from the initial embedding
$\lambda_\pi$ defined in the preliminaries, we obtain
a matrix $H^{(0)}$ by setting
$
H^{(0)}_v=P(\lambda_\pi(v))
$
for every vertex $v\in V^G$. We then successively apply
the GT-layers, defining
$
H^{(i)}=L_i(H^{(i-1)})$ for $1\leq i\leq k$.
Each matrix $H^{(i)}$ has dimension $|V^G|\times d$,
with one row per vertex. The GT assigns to each vertex
$v\in V^G$ the Boolean value
$
T(G,v)=C(H^{(k)}_v).
$
We say that $T$ \textbf{accepts} $(G,v)$ if $T(G,v)=1$,
and \textbf{rejects} it otherwise.

A \textbf{GPS-network} of dimension $d$ is defined like a GT,
except that each $L_i$ is now a \textbf{GPS-layer} that
combines an attention block with the aggregation and
combination functions of an AC-GNN. Unless stated otherwise, we assume that GPS-networks
use sum aggregation in their AC-GNN components. More precisely, let
$G$ be a $\Pi$-labeled graph and let $H$ be a
$|V^G|\times d$ matrix with rows $H_v$, for $v\in V^G$.
A GPS-layer processes $H$ in two parallel branches.
The first applies an attention block to $H$, while the
second computes, for each vertex $v$, the vector
$
\mn{com}\bigl(H_v,
\mn{agg}(\{\!\{H_u\mid
u\in\mathcal{N}^{\mn{out}}_G(v)\}\!\})\bigr).
$
The two branches produce matrices of the same dimension
as $H$, which are added and then passed through an FNN,
applied row-wise. Residual connections are used as
described above. The output is again a
$|V^G|\times d$ matrix.
The semantics of GPS-networks is defined as for GTs,
except that the GPS-layers additionally depend on the
edge relation of the input graph.

The following results from \cite{DBLP:conf/aaai/AhvonenFHKL26} characterize graph transformers and GPS-networks relative to first-order logic.
\begin{theorem}\label{eka1AAAI26abc}
With Heaviside activation,
\begin{enumerate}
\item PL$^{\gsf\nsf\csf}$ $=$ FO $\cap$ GT with soft-attention or average hard-attention;
\item GML$^{\gsf\nsf\csf}$ $=$ FO $\cap$ GPS-networks with soft-attention or average hard-attention.
\end{enumerate}
\end{theorem}
We remark that, technically, there is a strong connection to mean aggregation, which can be expressed by an attention block with soft-attention or average hard-attention. Conversely, such blocks are invariant under uniform duplication of the vertices in the input graph, cf.\ the discussion of uniform duplication in Section~\ref{sec:meanagg}.

Similarly to GNNs, also GTs and GPS-networks can be defined based on floating point numbers. The definitions remain unchanged, except that the numbers and all arithmetic operations  are now taken from the chosen floating-point system. As for GNNs, we indicate floating-point arithmetic with $[F]$. We remark that the following results use a floating-point
system that differs slightly from the one introduced in
Section~\ref{preliminaries}. In particular, it includes
the special values $+\infty$, $-\infty$, and NaN
(``not a number''). Moreover, arithmetic results are
rounded to the nearest representable value. If two
representable values are equally close, the one whose
binary representation has an even significand is chosen.
\Needspace{8\baselineskip}
\begin{theorem}\label{eka3AAAI26abc}
With ReLU activation,
\begin{enumerate}
\item PL$^{\gsf\csf}$ $=$ GT[F] with soft-attention or average hard-attention;
\item GML$^{\gsf\csf}$ $=$ GPS-networks[F] with soft-attention or average hard-attention.
\end{enumerate}
\end{theorem}
The transition from reals to floating point numbers thus
has a remarkable effect on expressive power, only partially visible in Theorems~\ref{eka1AAAI26abc}
and~\ref{eka3AAAI26abc} because the former is relative to FO. Over the
reals, GTs and GPS-networks can express relative
counting properties, such as \emph{at least half
of all vertices are labeled $P$}, but cannot express
absolute global counting. With floating point numbers,
the situation is reversed: absolute global counting
becomes possible, exploiting underflow effects, while
relative counting is lost. Consequently, the expressive
power of the two models is incomparable.




\section{Beyond One-Dimensional Weisfeiler--Leman}
\label{sect:beyondWL}

Theorem~\ref{thm:colRefUpper} reveals a fundamental limitation of GNNs: they only see the tree-like unfolding of a graph around a
vertex, but cannot detect cyclic subgraphs. As a simple
example, let $G_1$ and $G_2$ be directed cycles of different lengths, and let $v_i$ be any vertex of $G_i$, for $i \in \{1,2\}$. Assuming that all vertices
carry the same labels, color refinement assigns the same color to $v_1$ and
$v_2$ in every round, and consequently no GNN can distinguish
$(G_1,v_1)$ from $(G_2,v_2)$. Thus, GNNs cannot express, for instance, \emph{the vertex lies on a directed triangle}.

This striking limitation has motivated an extensive literature on more powerful GNN variants
that go beyond the expressive power of 1-WL.
Prominent approaches include higher-order GNNs, which lift message passing from
individual vertices to sets of vertices \cite{DBLP:conf/aaai/0001RFHLRG19}; subgraph GNNs, which apply
message passing to suitably chosen subgraphs \cite{ZhangLi21Nested,FrascaBBM22,ZhangFDHW23}, sometimes after individualizing one or
more vertices \cite{YouGSYL21,DBLP:conf/nips/SoetemanC25}, and architectures that enrich vertices with information about
the occurrence of fixed graph patterns, for example in the form of
homomorphism counts \cite{DBLP:conf/nips/BarceloGRR21,BouritsasFZB23,DBLP:conf/nips/MaeharaN24}; see also the survey \cite{MorrisEtAl23WLsurvey}. 
While all these approaches substantially modify the GNN architecture, another, remarkably simple approach to 
increasing the expressive power of GNNs is to retain their architecture but use randomness for determining the initial embedding \cite{DBLP:conf/ijcai/AbboudCGL21}. In fact, random  initialization breaks the 1-WL barrier very substantially:
on graphs of bounded size, GNNs with random initial vertex features are
universal and can thus, with arbitrarily high probability, distinguish any
two non-isomorphic graphs \cite{DBLP:conf/ijcai/AbboudCGL21}.
In this section, we discuss  approaches that have a close connection to logic, especially to modal logic.

\subsection{Higher-Order GNNs}

One of the earliest systematic approaches to overcoming the 1-WL barrier is due to Morris et al.~\cite{DBLP:conf/aaai/0001RFHLRG19}.
They introduce $k$-dimensional GNNs, or $k$-GNNs, inspired by the
$k$-dimensional Weisfeiler--Leman algorithm. The basic idea is to associate
embedding vectors no longer with individual vertices, but with configurations
of $k$ vertices. In the concrete model of
\cite{DBLP:conf/aaai/0001RFHLRG19}, these configurations are $k$-element
sets $S\subseteq V^G$, from now on called $k$-sets. The initial embedding of such a set records the
isomorphism type of the $\Pi$-labeled subgraph induced by~$S$.
Message passing is then lifted from vertices to $k$-sets. Two $k$-sets
$S,T$ are considered neighbors if they differ in exactly one vertex, that is,
if
$
    |S\cap T|=k-1.
$
One may or may not demand that the vertex that is removed and the vertex that replaces it
are adjacent in the input graph, which corresponds to admitting or not admitting global aggregation.

Higher-order GNNs  connect to the counting first-order logics~$C^k$ whose relation to Weisfeiler--Leman is discussed in Section~\ref{sect:GNNWL}. Note, however, that the $k$-GNNs of \cite{DBLP:conf/aaai/0001RFHLRG19} correspond to a set-based variant of
$k$-WL for reasons of scalability while the exact correspondence with $C^{k+1}$
refers to the standard tuple-based version of $k$-WL.
Increasing $k$ clearly yields access to increasingly rich graph structure. At the
extreme, the entire
graph can be represented at once and the initial type  determines the
graph up to isomorphism. 
The price paid for this  expressive power concerns the complexity of GNN evaluation. An
$n$-vertex graph has $\Theta(n^k)$ $k$-element subsets, and an
embedding has to be maintained for each of them. Moreover, each such set has
$k(n-k)$ neighbors obtained by replacing one of its vertices, resulting in up to $\Theta(n^{k+1})$ message interactions per layer.
Since graphs encountered in applications can
be large, however, even quadratic time and space consumption can be prohibitive. This has motivated several more economical approaches to surpassing the
1-WL barrier.

\subsection{Hierarchical Ego-GNNs and Hybrid Logic}

Hierarchical ego-GNNs (HE-GNNs), introduced by Soeteman and ten Cate
\cite{DBLP:conf/nips/SoetemanC25}, are inspired by the
individualization-refinement  paradigm used by graph
isomorphism solvers, where vertex individualization is alternated with a refinement procedure such as color
refinement~\cite{McKayPiperno14}. Here, individualizing a vertex means to assign it a fresh label to make it distinguishable from all other vertices. 
HE-GNNs transfer this idea to GNNs: when
computing the embedding of a vertex~$v$, one may first individualize $v$ and
run another GNN on the resulting labeled graph; that GNN may in turn
individualize another vertex and run yet another GNN, and so on. The maximum
number of such successive individualizations is the \textbf{nesting depth} of the
HE-GNN.
The results of \cite{DBLP:conf/nips/SoetemanC25} are formulated for finite
undirected $\Pi$-labeled graphs without self-loops, so we tacitly assume this setting throughout
this subsection. 

An HE-GNN of
nesting depth $0$ is simply an ordinary AC-GNN. For $d>0$, an HE-GNN
$\mathcal A =(\Bmc,\Cmc)$ of nesting depth $d$ consists of an HE-GNN $\mathcal B$ of nesting depth $d-1$
and an ordinary AC-GNN $\mathcal C$. When \Amc receives as input an embedded graph  
$(G,\lambda)$, it individualizes each vertex $v$,
separately, by extending $\lambda$ with one additional coordinate, set to
$1$ at $v$ and to $0$ at all other vertices,
and runs 
 $\mathcal B$ on the extended embedding $\lambda^v$. After this has been done for every vertex~$v$,
the original embedding $\lambda$ is extended with the results, that is, 
a new embedding $\lambda'$ is constructed by extending $\lambda(v)$
with $\mathcal B(G,\lambda^v)(v)$ as additional coordinates, at each vertex $v$. Then, \Cmc is run
to determine the output embedding of \Amc, thus $\Amc(G,\lambda)=\Cmc(G,\lambda')$. After this, vertex classification may take place. Increasing the nesting depth
yields an infinite hierarchy of increasingly expressive models, and  HE-GNNs of level $d$ are able to separate vertices in graphs of size $d$ up to
isomorphism.

HE-GNNs are related to
\textbf{graded hybrid logic}. More precisely, GML$(\downarrow)$ extends GML with state variables $x,y,\ldots$ and
the operator ${\downarrow} x.\varphi$. The \textbf{binder} $\downarrow$ binds $x$ to the current vertex, that is, $x$ is interpreted as a fresh propositional letter that is true precisely at the current vertex.
We consider only formulas without free state variables. For example,
$
   {\downarrow} x.\Diamond\Diamond\Diamond x
$
expresses that \emph{the  vertex lies
on a triangle}. 
We write
GML$(\downarrow_d)$ for the fragment in which binders are nested at most
$d$ levels deep. Analogously, HE-GNN$_d$ denotes HE-GNNs of nesting depth at most $d$.
The following is proved in \cite{DBLP:conf/nips/SoetemanC25}. 
\begin{theorem}
\label{thm:hegnn}
Let $d\geq 0$.
\begin{enumerate}

    \item GML$(\downarrow_d)$ $\subseteq$ sum-HE-GNN$_d$ with ReLU activation;

    \item GML$(\downarrow_d)$ $\supseteq$ HE-GNN$_d$ on graphs of bounded degree.

\end{enumerate}
%
\end{theorem}
%
%
The number of embedded graphs considered during a run of an HE-GNN of nesting depth $d$ on a graph $G$ with $|V^G|=n$ vertices is $O(n^d)$. Since these graphs can be constructed sequentially, the number of embedding vectors that need to be stored at any given time is only $(d+1)n$. 
The authors of \cite{DBLP:conf/nips/SoetemanC25}
also propose a variant in which individualized graphs
are restricted to subgraphs of a fixed radius around the individualized vertex, thus reducing their size and number, and also identify a corresponding version of GML$(\downarrow)$.

The hierarchy defined by HE-GNNs differs from that defined by higher-order
GNNs, although there are connections. If an HE-GNN of nesting depth $d$
classifies one of two pointed graphs positively and the other negatively,
then some $(d+2)$-GNN does so as well, although it need not define the same
vertex classifier. This bound is tight: for every $d$, there are two pointed graphs
that are classified differently by some HE-GNN of nesting depth $d$, but
identically by every $(d+1)$-GNN.


\subsection{Deep Homomorphism Networks and Homomorphism Modal Logic}

Another approach to surpassing the expressive power of ordinary GNNs is to
replace edge-based message passing with message passing along more complex
graph patterns. This idea underlies \textbf{deep homomorphism networks
(DHNs)}, introduced by Maehara and NT~\cite{DBLP:conf/nips/MaeharaN24}. Rather than aggregating only over the
neighbors of a vertex, a DHN 
fixes a finite collection of 
rooted pattern graphs and
aggregates over all homomorphisms from these graphs into the input graph. In this way, patterns such as
triangles and cycles can be detected directly. In contrast to approaches that
use homomorphism counts only as additional initial vertex features \cite{DBLP:conf/nips/BarceloGRR21}, DHNs apply
 pattern-based aggregation in every layer, allowing the information obtained
from different patterns to interact across layers.

We briefly describe the model. A homomorphism from a pointed
$\Pi$-labeled graph $(P,u)$ to a pointed $\Pi$-labeled graph $(G,v)$ is a homomorphism
$h$ from $P$ to $G$ that maps $u$ to $v$. 
A \textbf{homomorphism query} consists of a pointed graph
$(P,u)$ called a \textbf{pattern} and, for every $u\in V^P$, a \textbf{transformation function}
$\mu_u:\mathbb R^d\to\mathbb R^{d'}$. Applied to an embedded graph $(G,\lambda)$, at every vertex $v$ the homomorphism query computes
$$
 \mn{agg}\big(
 \big\{\! \big\{
   \prod_{w\in V^P}\mu_w(\lambda(h(w)))
   \mid h \text{ a  homomorphism from $(P,u)$ to } (G,v)
 \big \}\! \big \}\big),
$$
where the product is component-wise and
$\mn{agg}$ plays the role of the aggregation function of a GNN, being for example max, sum, or mean. A \textbf{DHN layer} evaluates finitely
many such queries at every vertex and feeds the result into a combination function. Like GNNs, a DHN consists of a finite number of layers and finally applies a classification function. Ordinary GNN behaviour can be recovered by using two patterns: an isolated vertex with identity transformation and a single edge with constant 1 transformation at the source and identity transformation at the target vertex. Like combination functions, transformation functions are represented by FNNs whose weights are subject to learning. 

In \cite{DHNs-NeurIPS26}, Sch\"onherr et al.\ link DHNs to the unary negation fragment of first-order logic with counting quantifiers (UNFOC) and related modal logics. Here, we
 concentrate on the latter. The formulas of \textbf{graded homomorphism modal logic (GHML)} are generated by 
$$
 \varphi(x) ::= \neg\varphi(x)\mid
 \varphi(x)\vee\psi(x)\mid
 \exists^{\geq k_1}y_1\cdots
 \exists^{\geq k_m}y_m
 \bigvee_{1\leq i\leq \ell}\vartheta_i(x,y_1,\ldots,y_m),
$$
where each $\vartheta_i$ is a conjunction of edge atoms $E(z_1,z_2)$, vertex label atoms $P(z)$, and
unary GHML formulas $\psi(z)$ where $z,z_1,z_2$ are among the variables in
$x,\bar y$. Note that, up to the  formulas $\psi(z)$,
we may  view every conjunction $\vartheta_i$ as a conjunctive query with answer variable $x$ and existentially quantified variables $y_1,\dots,y_m$, or equivalently as a graph pattern annotated with unary GHML formulas. For
instance,
$$
\bigl(\exists^{\geq 1} y\,\exists^{\geq 2} z\,
   (E(x,y)\wedge E(y,z)\wedge E(z,x))\bigr)
\;\vee\;
\bigl(\exists^{\geq 2} y\,\exists^{\geq 1} z\,
   (E(x,y)\wedge E(y,z)\wedge E(z,x))\bigr)
$$
expresses that \emph{the  vertex lies on at least two triangles}. \textbf{Homomorphism modal logic (HML)} is GHML with the additional restriction that all counts $k_i$ must be 1, and  $\ell=1$. GHML has the same expressive power as UNFOC \cite{DHNs-NeurIPS26} while HML is a known normal form for UNFO without counting quantifiers~\cite{DBLP:journals/corr/SegoufinC13}. 

A pattern is \textbf{connected} if its underlying graph is connected and
a homomorphism query or DHN is connected if all patterns that it uses are
connected. A GHML formula is \textbf{connected} if in every subformula involving
counting quantifiers, each conjunction $\vartheta_i$ contains an edge atom
involving the free variable $x$ and the graph described by its edge atoms is
connected. The following is proved in \cite{DHNs-NeurIPS26}.
\begin{theorem}
\label{thm:dhnlogic}
~\\[-4mm]
\begin{enumerate}

    \item GHML $\subseteq$ sum-DHN with (t)ReLU activation;

    \item connected GHML $\supseteq$ connected sum-DHN on graphs of bounded degree;

    \item HML = max-DHN.
    
\end{enumerate}
\end{theorem}
The use of connectedness in Point~2 is necessary since disconnected sum-DHNs can express properties not expressible in GHML such as \emph{at least half of the vertices in the graph satisfy~$P_1$}.
In addition, mean-DHNs can be linked to an extension of HML with ratio quantifiers, cf.\ ratio modal logic in Section~\ref{sec:meanagg}. We refrain from giving details.

Remember from Section~\ref{sec:globalagg} that a counterpart of Theorem~\ref{SumGNNcapFO} had failed for GNNs with global aggregation, that is, even when restricted to FO the expressive power of GNNs with global aggregation goes beyond that of its natural modal logic companion GML$^\gsf$. 
A similar effect can be observed for connected (!) DHNs  \cite{DHNs-NeurIPS26}.
Consider the vertex property  \textbf{local transitivity},
expressed by the FO formula $\forall u_1\forall u_2\,E(v,u_1)\wedge E(u_1,u_2)\ \Rightarrow\ E(v,u_2)$. This property is not expressible in GHML or UNFOC, yet it is easily expressible
as a connected sum-DHN: at each vertex, count the number of outgoing length 2 paths as well as the number of such paths whose endpoint is reachable in one step from the current vertex and check that the counts are identical.

This raises the question whether there is a more expressive logic that falls within sum-DHN $\cap$ FO. Indeed, there is:
\textbf{embedding modal logic
(EML)} is obtained from HML by additionally admitting negated edge atoms and
inequalities inside pattern formulas. EML has the same expressive power as
the \textbf{unary quantifier alternation fragment} UQAFO of first-order logic introduced in  \cite{DHNs-NeurIPS26},
in which quantifier alternation is permitted only through subformulas with at
most one free variable. Since UQAFO includes inequality, it can express counting quantifiers. The results of
\cite{DHNs-NeurIPS26} yield the strict hierarchy
$$
 \mathrm{GHML}=\mathrm{UNFOC}
 \ \subsetneq\
 \mathrm{UQAFO}=\mathrm{EML}=\text{max-DEN}
 \ \subsetneq\
 \text{sum-DEN}=\text{sum-DHN}
$$
where DENs are defined like DHNs except that homomorphisms are replaced with embeddings, that is, homomorphisms that are induced subgraph isomorphisms into their image. Thus EML and UQAFO, both fragments of FO, provide a strictly stronger lower bound on the expressive
power of sum-DHNs than GHML and UNFOC. 

\smallskip

Another pattern-based extension of GNNs closely related to DHNs is proposed in~\cite{LuoVirtema25}. The authors introduce
\emph{template GNNs} (\Tmc-GNNs), which aggregate over
injective homomorphisms from a set of rooted graph templates \Tmc that may specify
both edges and non-edges. 
Every finite collection $\mathcal T$ of templates gives rise to a \emph{graded template modal logic}
$\mathrm{GML}(\mathcal T)$, which may be viewed as a variant of GHML in which all existentially quantified subformulas must realize patterns from~$\mathcal T$. It is proved that for all finite template sets \Tmc, $\mathrm{GML}(\mathcal T)$
has exactly the same expressive power as \Tmc-GNNs with
\emph{bounded aggregation}, cf.~Section~\ref{sect:basicresults}. Corresponding characterizations in terms of
suitably adapted notions of bisimulation and Weisfeiler--Leman tests
 are also established.

\section{Further Connections}
\label{sect:further}

There are a few relevant results that have not found a natural place in the preceding sections, so we would like to mention them here. One is due to Grohe and Rosenbluth \cite{DBLP:conf/lics/GroheR24}, who study a GNN model with targeted messages. This means that the contribution of a successor to the aggregation may depend on the embeddings of both the successor and the current vertex, combined via an additional learnable function. On the logical side, this corresponds to passing from the modal to the guarded fragment of first-order logic with counting. A related result of Grohe \cite{DBLP:journals/theoretics/Grohe24} characterizes the non-uniform expressive power of bounded-depth GNN families with polynomially bounded weights in terms of MFO+C for the GNN model in this survey, and in terms of its guarded extension GFO+C for GNNs with targeted messages. In both cases, the logics are extended with built-in numerical relations to account for non-uniformity.

Another variation is studied by Barceló et al.\ \cite{pmlr-v306-barcelo26a}, who study edge-based GNNs (EB-GNNs) that maintain embeddings of  edges rather than vertices and aggregate information from incident edges and triangles. They show that, on undirected graphs, these GNNs have the same graph-distinguishing power as a three-variable fragment of clique-based first-order logic with counting (CFOC$^3$), strictly between $C^2$ and $C^3$ in distinguishing power.

Soeteman et al.\ \cite{DBLP:journals/corr/abs-2601-21882} study GNNs whose input includes unique identifiers for the vertices, but whose predictions are required to be independent of the particular identifiers used. They investigate the expressive power of such key-invariant GNNs with max and sum aggregation, establishing connections to modal logic and order-invariant first-order logic with counting. 

\bibliography{modal-logic-ml.bib}


\newpage

\appendix

\section{Proof of Theorem~\ref{thm:maxactivation}}
\label{app:maxactivation}

A function \(f:\mathbb{R}\to\mathbb{R}\) is \emph{continuous} if, for every
\(x\in\mathbb{R}\) and every \(\varepsilon>0\), there is a
\(\delta>0\) such that
$
  |x-y|<\delta
  $ implies $|f(x)-f(y)|<\varepsilon
$
for all \(y\in\mathbb{R}\).
It is \emph{non-polynomial} if there is no
polynomial \(p\in\mathbb{R}[X]\) such that
$
  f(x)=p(x)
$
for all \(x\in\mathbb{R}\).

We recall a standard universal approximation result for feedforward
neural networks. It states that, on a compact domain, every continuous
function $g$ can be approximated uniformly to arbitrary precision by a
neural network with one hidden layer and linear output layer, provided that the activation function
is continuous and non-polynomial. More precisely, the approximating
functions are finite linear combinations of functions of the form
$\bar x \mapsto f(\bar w\cdot\bar x+b)$.

\begin{theorem}[Universal approximation theorem {\cite{LeshnoLinPinkusSchocken1993}}]
Let \(f:\mathbb{R}\to\mathbb{R}\) be continuous and non-polynomial,
let \(K\subseteq\mathbb{R}^d\) be compact, and let
\(g:K\to\mathbb{R}\) be continuous. Then, for every
\(\varepsilon>0\), there are \(m\geq 1\),
\(\alpha_1,\ldots,\alpha_m\in\mathbb{R}\),
\(\bar w_1,\ldots,\bar w_m\in\mathbb{R}^d\), and
\(b_1,\ldots,b_m\in\mathbb{R}\) such that
$$
  \sup_{\bar x\in K}
  \left|
    g(\bar x)
    -
    \sum_{i=1}^m
      \alpha_i f(\bar w_i\cdot\bar x+b_i)
  \right|
  <\varepsilon.
$$
\end{theorem}

By applying the theorem coordinate-wise, for every continuous
\(g:K\to\mathbb{R}^r\) and every \(\varepsilon>0\), there are
matrices \(W,V\) and a vector \(\bar b\) of suitable dimensions such
that
$$
  \sup_{\bar x\in K}
  \bigl\|
    g(\bar x)-f(\bar xW+\bar b)V
  \bigr\|_\infty
  <\varepsilon,
$$
where \(f\) is applied component-wise.

\thmmaxactivation*
\begin{proof}
The `$\supseteq$' direction is proved exactly as for 
Theorem~\ref{thm:maxGNN}, so we concentrate on `$\subseteq$'. Let $f$ be an activation function 
that is continuous and non-polynomial.
We choose disjoint subintervals of $\mathbb{R}$ to represent 
truth values, that is, in contrast to many other encodings known from the literature, truth values are not represented by specific values, but by any value from the chosen intervals.

Since \(f\) is non-polynomial, it is not constant and thus its range contains at least two values. Since $f$ is also continuous, its image must contain infinitely many values.  We may thus choose
\(a_F,a_T\in\mathbb{R}\) such that
$
  f(a_F)<f(a_T) \neq 0.
$
Further choose \(\varepsilon>0\) sufficiently small so that
for
$
  F=[f(a_F)-\varepsilon,f(a_F)+\varepsilon]
$
and
$
  T=[f(a_T)-\varepsilon,f(a_T)+\varepsilon],
$
we have 
$
  \max F<\min T
$
and
$
  0\notin T.
$
We use \(F\) to represent false and \(T\) to represent true.
By continuity of \(f\), there is a \(\rho>0\) such that
for all $z \in \mathbb{R}$,
$
  |z-a_F|<\rho$
  implies 
 $f(z)\in F$
and
$
  |z-a_T|<\rho
  $
  implies
  $f(z)\in T$.

We shall repeatedly use the following consequence of the universal
approximation theorem. Let \(K\subseteq\mathbb{R}^d\) be a compact set and
let \(H:K\to\mathbb{R}^r\) be a continuous target function. We approximate~\(H\), uniformly on \(K\), by a feedforward neural network with one hidden layer and linear output layer using the activation function~\(f\). More precisely, since \(f\) is continuous
and non-polynomial the universal approximation theorem yields
a matrix \(W\in\mathbb{R}^{d\times m}\), a matrix
\(V\in\mathbb{R}^{m\times r}\), and vectors
\(\bar c\in\mathbb{R}^m\) and \(\bar d\in\mathbb{R}^r\),
for some \(m\geq 1\), such that using the
function \(Q:\mathbb{R}^d\to\mathbb{R}^r\) defined by
$$
  Q(\bar z)
  =
  f(\bar zW+\bar c)V+\bar d \qquad \text{for all }
  \bar z \in \mathbb{R}^d
$$
we can approximate $H$ on $K$ with the guarantee
\begin{equation*} 
 \qquad
 \qquad
 \qquad
 \qquad
 \qquad
 \|Q(\bar z)-H(\bar z)\|_\infty<\rho
  \qquad\text{for all }\bar z\in K.
  \tag{$*$}
\end{equation*}
Clearly, the function \(\widehat Q:\mathbb{R}^d\to\mathbb{R}^r\) defined by
$$
  \widehat Q(\bar z):=f(Q(\bar z))
  =
  f\bigl(f(\bar zW+\bar c)V+\bar d\bigr)
\qquad \text{for all }
  \bar z \in \mathbb{R}^d
$$
can be represented as an FNN. Moreover, whenever the $i$-th
component of 
\(H(\bar z)\) is $a_F$, with $1 \leq i \leq r$, then the choice of $\rho$
and ($*$) imply that the $i$-th
component of 
\(
  \widehat Q(\bar z)
\) is in $F$.
Likewise, whenever the $i$-th component of \(H(\bar z)\) is $a_T$, then the $i$-th component of
\(
  \widehat Q(\bar z)
\) is in~$T$.

We next choose a continuous function $\theta: \mathbb{R} \rightarrow [0,1]$ that `decodes' the
values in $T$ and $F$ into the truth values 1 and 0 that they represent. We do not care about the concrete values that $\theta$ delivers outside of $T \cup F$, as long as it is continuous. For properly dealing with diamond formulas later, we additionally want that $\theta(0)=0$. This is because we defined $\max \emptyset = 0$ and,
moreover, having no successors should give truth value 0 to diamond formulas. There are many ways to find such a function $\theta$. For completeness, we work out the details.

Since $0 \notin T$, we must have $0 < \min T$ or $0 > \max T$. In the former case, let
$
  c = \max\{0,\max F\}
$
and choose
$$
  \theta(x)=
  \begin{cases}
    0
    & \text{if } x\leq c,\\[1mm]
    \dfrac{x-c}{\min T-c}
    & \text{if } c\leq x\leq \min T,\\[2mm]
    1
    & \text{if } x\geq \min T.
  \end{cases}
$$
In the latter case, we may choose
$$
\theta(x)=
\begin{cases}
0 & \text{if } x\leq \max F\\
\dfrac{x-\max F}{\min T-\max F}
& \text{if } \max F\leq x\leq \min T\\[2mm]
1 & \text{if } \min T\leq x\leq \max T\\
\dfrac{x}{\max T}
& \text{if } \max T\leq x\leq 0\\[2mm]
0 & \text{if } x\geq 0.
\end{cases}
$$

Now let $\varphi$ be an ML formula that we want to translate into a GNN. Further let
$
  \varphi_1,\ldots,\varphi_m
$
be an enumeration of its  subformulas such that every 
subformula occurs before all formulas that contain it. We use embeddings
of dimension \(m\), with coordinate \(i\) representing the truth value
of \(\varphi_i\).

The purpose of the first GNN layer is to transform the initial
embedding, which records the vertex labels from
\(\Pi=\{P_1,\dots,P_n\}\), into an \(m\)-dimensional embedding whose
components that correspond to propositional subformulas already encode
their truth values by membership in \(F\) and \(T\). All remaining
components are initialized to represent false.

To obtain the first layer, we define a continuous function
\(H_0:\mathbb{R}^{2n}\to\mathbb{R}^m\) whose values specify the
preactivation values that we want the FNN that represents the combination function to approximate. For
\(\bar x,\bar y\in\mathbb{R}^n\) with $\bar x=(x_1,\dots,x_n)$, we
define the  \(i\)-th component
of \(H_0(\bar x,\bar y)\) to be
$$
  a_F+(a_T-a_F)x_j \text{ if }
  \varphi_i=P_j
  \quad\text{ and }\quad a_F \text{ otherwise.}
$$
On actual initial embeddings, every component is either \(0\) or \(1\).
Consequently, if \(\varphi_i=P_j\), then the \(i\)-th component of
\(H_0(\bar x,\bar y)\) is \(a_T\)  if \(P_j\) holds at the
current vertex, and it is \(a_F\) otherwise. Moreover, both the initial
embedding and its component-wise max aggregate belong to
\([0,1]^n\). Applying the approximation construction above to \(H_0\) on the compact
set \([0,1]^{2n}\), we thus obtain an FNN with activation function $f$ such
that, when used as the combination function in the first GNN layer, at every vertex $v$ the component of $\lambda_1(v)$ that corresponds to a
propositional letter belongs to \(T\) if that letter holds
at $v$, and  to \(F\) otherwise. All other
components belong to \(F\).

We now process the remaining subformulas one after another according
to the chosen enumeration $\varphi_1,\dots,\varphi_m$.
Assume that the prefix $\varphi_1,\dots,\varphi_\ell$ 
contains exactly the propositional letters in $\varphi$. We thus have to define GNN layers $2,\dots,(m-\ell)+1$ where subformula $\varphi_i$, with $\ell < i \leq m$, is processed by layer $(i-\ell)+1$.
As an induction invariant, we maintain the
following: for every layer $(i-\ell)+1$, processing formula $\varphi_i$, 
and for $1 \leq j \leq i$, 
the $j$-th component of the embedding vector produced
by the layer at a vertex $v$
belongs to \(T\) if $G,v \models \varphi_j$, and to 
$F$ otherwise. Moreover,
for all $j >i$ the $j$-th
component belongs to \(F\).

Suppose that \(\varphi_i\) is the next subformula to be processed, in layer $(i-\ell)+1$.
Let \(\bar x\) denote the  embedding of a vertex produced by the previous layer and let
\(\bar y\) denote the component-wise max of the embeddings of its
out-neighbors. We again define a continuous preactivation function, 
$
H_i:\mathbb{R}^{2m}\to\mathbb{R}^m,
$
that the FNN representing the combination function of layer $(i-\ell)+1$ will approximate.
The definition of $H_i$ is component-wise.

First let $j < i$ and
let \(x_j\) be the \(j\)-th component of \(\bar x\). We copy its truth
value by defining the $j$-th component of $H_i(\bar x,\bar y)$
to be
$$
  a_F+(a_T-a_F)\theta(x_j).
$$
This value is \(a_T\) if \(x_j\in T\), and \(a_F\) if \(x_j\in F\).

For the $i$-th component corresponding to \(\varphi_i\), we distinguish
the form of \(\varphi_i\). If
\(\varphi_i=\neg\varphi_j\) and for \(x_j\) the \(j\)-th component of
\(\bar x\), define the $i$-th component of $H_i(\bar x,\bar y)$
to be
$$
  a_F+(a_T-a_F)(1-\theta(x_j)).
$$
If \(\varphi_i=\varphi_j\wedge\varphi_k\) and for $x_j,x_k$
the \(j\)-th and \(k\)-th components of \(\bar x\)
define the $i$-th component of $H_i(\bar x,\bar y)$
to be
$$
  a_F+(a_T-a_F)\theta(x_j)\theta(x_k).
$$
Finally, if \(\varphi_i=\Diamond\varphi_j\)
and for \(y_j\) the
\(j\)-th component of \(\bar y\) define the $i$-th component of $H_i(\bar x,\bar y)$
to be
$$
  a_F+(a_T-a_F)\theta(y_j).
$$
For every $k>i$, define the $k$-th component of
$H_i(\bar x,\bar y)$ to be $a_F$. 

We argue for correctness only in the diamond case. If some out-neighbor satisfies
\(\varphi_j\), then the \(j\)-th component of its embedding belongs to
\(T\). Since \(\max F<\min T\), the \(j\)-th component \(y_j\) of
\(\bar y\) then also belongs to \(T\), and hence
\(\theta(y_j)=1\). If no out-neighbor satisfies \(\varphi_j\), then
\(y_j\in F\) when there is at least one out-neighbor, and \(y_j=0\)
otherwise. In either case, \(\theta(y_j)=0\). Consequently,
$
  \theta(y_j)=1$
  if and only if
  $G,v\models\Diamond\varphi_j,
$
as desired.

Let \(J\) be a compact interval containing \(F\cup T\cup\{0\}\).
By the induction invariant, every component of \(\bar x\) belongs to
\(F\cup T\), every component of \(\bar y\) belongs to
\(F\cup T\cup\{0\}\),
and, as a consequence and
by the properties of
\(\theta\), 
 every component of
 \(H_i(\bar x,\bar y)\) is either \(a_F\) or \(a_T\).
Applying our approximation construction  to \(H_i\) on \(J^{2m}\), we obtain
an FNN with activation function $f$ that we can
use as the combination function of layer $(i-\ell)+1$,
and the induction invariant will be satisfied.

Note that $\varphi=\varphi_m$ and let the constructed GNN $\Gmc$ have $L$ layers. Then, for every pointed \(\Pi\)-labeled graph
\((G,v)\), the \(m\)-th component of \(\lambda_L(v)\) belongs to
\(T\) if and only if
$
  G,v\models\varphi.
$
Since \(\max F<\min T\), we may choose
\(c\in(\max F,\min T)\) and let the classification function return
\(1\) precisely when the \(m\)-th component of its input is larger
than \(c\). The resulting max-AC-GNN therefore accepts exactly the
pointed graphs that satisfy \(\varphi\), as required.
\end{proof}
The proof crucially exploits that max aggregation is robust under the
interval-based encoding of truth values: independently of the number of
successors, values from \(F\) remain in \(F\), while the presence of a
single value from \(T\) forces the maximum into \(T\). This robustness is
lost for sum aggregation, where small approximation errors contributed by
many successors can accumulate without bound, and for mean aggregation,
where the contribution of a single true successor can become arbitrarily
small as the number of false successors grows. Thus, in neither case is
there a fixed separation between the aggregate values representing
``some successor satisfies \(\varphi\)'' and ``no successor satisfies
\(\varphi\)'' that can be maintained uniformly over graphs of arbitrary
degree.

\section{Presburger-ML, MSL, and MPLang}
\label{app:path-msl-mplang}

We first introduce the language  \textbf{$\mathsf{bool}$-MPLang} of~\cite{DBLP:journals/pacmmod/BarceloGLPB26,barcelo2026booleanpowerrelu}. In contrast to Presburger-ML and MSL, the purpose of the MPLang languages is to transform graph embeddings rather than to classify vertices.  Over $\Pi$-labeled graphs, the  expressions of $\mathsf{bool}$-MPLang 
are built according to the syntax rule 
\newcommand{\Diamondplus}{%
  \mathbin{\ooalign{%
    \hfil$\Diamond$\hfil\cr
    \hfil$+$\hfil\cr
  }}%
}
$$
e ::= 1 \mid P \mid c \cdot e \mid e+e \mid \mn{bool}(e) \mid \Diamondplus e,
$$
where 
$P$ ranges over $\Pi$ and
$c$ over $\mathbb{R}$. 
For every $\Pi$-labeled graph $G$, such an expression $e$ defines a mapping $e^G: V^G \rightarrow \mathbb{R}$, setting
%
$$
\mn{bool}(e)^G(v)=\begin{cases}
1 & \text{if } e^G(v)>0\\
0 & \text{if } e^G(v)\leq 0
\end{cases}
\qquad
\text{ and }
\qquad
(\Diamondplus e)^G(v)
=
\sum_{u\in N_G^{\mathrm{out}}(v)} e^G(u).
$$
Note that the $\mn{bool}$ function is identical to Heaviside activation.
 We may use a $\mathsf{bool}$-MPLang expression $e$ to define a vertex classifier by
applying $\mn{bool}$ to its output. \textbf{ReLU-MPLang} is defined like \mn{bool}-MPLang, but with the \mn{bool} function in the defining grammar replaced by the ReLU function. To obtain a vertex classifier, one still uses the $\mn{bool}$ function.
Like Presburger-ML and MSL,
also \mn{bool}-MPLang and ReLU-MPLang may be restricted to rational constants, indicated by $[\mathbb{Q}]$. 
\begin{proposition}
\label{thm:threeequalapp}
    Presburger path-ML$[\mathbb{X}]$ = MSL$[\mathbb{X}]$ = $\mathsf{bool}$-MPLang$[\mathbb{X}]$ for  $\mathbb{X} \in \{ \mathbb{Q}, \mathbb{R} \}$. 
\end{proposition}
\begin{proof}
\textbf{From Presburger path-ML to MSL.}
We translate Presburger path-ML formulas $\varphi$ to MSL formulas $\varphi^*$ by structural induction, preserving proposition symbols and
Boolean connectives. 
Let $\Sigma^0t=t$ and $\Sigma^{i+1}t=\Sigma(\Sigma^it)$. For every $i$,
the value of $\Sigma^i\chi(\varphi^*)$ at $(G,v)$ is the value of
$\#^i\varphi$ there. Hence, as the
translation of $\varphi=\sum_{j=1}^m a_j\#^{i_j}\varphi_j > b$, we may use
$$
  \varphi^* = \sum_{j=1}^m a_j\Sigma^{i_j}\chi(\varphi_j^*)-b > 0.
$$
An empty sum denotes zero, and subtraction abbreviates addition and
multiplication by $-1$.

\medskip
\noindent
\textbf{From MSL to $\mathsf{bool}$-MPLang.}
By simultaneous induction, translate each term $t$ into an expression
$E_t$ of the same value, and each formula $\varphi$ into an expression
$B_\varphi$ such that for every $\Pi$-labeled pointed graph $(G,v)$, $G,v \models \varphi$ implies $B_\varphi(v)=1$ and
$G,v \not\models \varphi$ implies $B_\varphi(v)=0$.
Translate a  constant
$c$ as $c\cdot 1$, and preserve scalar multiplication and addition.
Translate $\chi(\varphi)$ as $B_\varphi$ and $\Sigma t$ as
$\Diamondplus E_t$. The formula cases are as follows, see \cite{DBLP:journals/pacmmod/BarceloGLPB26}:
$$
  \begin{aligned}
    B_{P_i} &= P_i, &
    B_{\neg\varphi} &= 1-B_\varphi, \\
    B_{\varphi\land\psi} &= \mathrm{bool}(B_\varphi+B_\psi-1), &
    B_{t>0} &= \mathrm{bool}(E_t).
  \end{aligned}
$$

\noindent
\textbf{From $\mathsf{bool}$-MPLang to Presburger path-ML.}
We show by structural induction that each $\mathsf{bool}$-MPLang expression $e$ has the same
numerical value as a finite linear combination
$$
  L_e=\sum_{j=1}^m a_j\#^{i_j}\psi_j,
$$
where $a_j\in\mathbb{X}$, $i_j\geq 0$, and each $\psi_j$ is a Presburger
path-ML formula. For $1$ and $P$, use $\#^0\top$ and $\#^0P$,
respectively. Scalar multiplication and addition act on these linear
combinations in the usual way. For $\Diamondplus e$, increase each
 $i_j$ in $L_e$ by one.
For $\mathrm{bool}(e)$, the induction hypothesis gives $L_e$, and
$
L_{\mathrm{bool}(e)}=\#^0(L_e>0)
$
has the required value because $L_e>0$ holds exactly when
$e^G(v)>0$. 

Now let \(\mathsf{bool}(e)\) be a $\mathsf{bool}$-MPLang vertex classifier. Then this classifier can be expressed as
the Presburger path-ML formula
$L_e>0$, completing the cycle.
\end{proof}
We remark that the proof also works if the syntax of Presburger path-ML allows only
positive path lengths. In each comparison, split into cases according to
the truth values of the formulas occurring under $\#^0$ and replace those
counts by the corresponding $0$ or $1$ in each case. Eliminating these
occurrences from the innermost comparisons outward gives an equivalent
formula using only positive path lengths.

\begin{proposition}
\label{prop:secondconnect}
    MSML$^-[\mathbb{X}]$ = ReLU-MPLang$[\mathbb{X}]$ for  $\mathbb{X} \in \{ \mathbb{Q}, \mathbb{R} \}$. 
\end{proposition}
\begin{proof}
It suffices to observe that  MSML$^-[\mathbb{X}]$ and ReLU-MPLang$[\mathbb{X}]$ are syntactic variations of one another, up to the use of max in the former and of ReLU in the latter. As noted in the main part of the survey, these are interdefinable via 
ReLU$(x) = \max(0,x)$ and $\max(x,y)=y+\text{ReLU}(x-y)$.
%
%
\end{proof}

\begin{proposition}
\label{prop:thirdconnect}
    Presburger PT-ML$[\mathbb{X}]$ = GMSL$[\mathbb{X}]$ for  $\mathbb{X} \in \{ \mathbb{Q}, \mathbb{R} \}$. 
\end{proposition}
\begin{proof}
``$\subseteq$''.
We adapt the \emph{from Presburger path-ML to MSL} part of
the proof of Proposition~\ref{thm:threeequalapp}.
The only novel case are counting expressions
$\#\langle\varphi_0,\ldots,\varphi_i\rangle$. For these, we may put
$s_i=\chi(\varphi_i^*)\cdot 1$ and
$s_j=\chi(\varphi_j^*)\cdot\Sigma s_{j+1}$ for $0\leq j<i$.

\medskip
\noindent
``$\supseteq$''.
By simultaneous structural induction, translate each formula
$\varphi$ into an equivalent Presburger PT-ML formula
$\varphi^\dagger$ and represent each term $t$ by a finite
linear combination
$$
  L_t=
  \sum_{j=1}^m a_j
  \#\langle\psi_{j,0},\ldots,\psi_{j,k_j}\rangle
$$
of the same value at every vertex.

Translate a constant $c$ as $c\,\#\langle\top\rangle$,
and preserve scalar multiplication and addition.
For $\Sigma t$, prepend $\top$ to every test sequence in $L_t$.
For $\chi(\varphi)\cdot t$, replace every counting expression
$\#\langle\psi_0,\ldots,\psi_k\rangle$ in $L_t$ by
$
  \#\langle
    \varphi^\dagger\land\psi_0,\psi_1,\ldots,\psi_k
  \rangle.
$
Preserve proposition symbols and Boolean operators, and translate
$t>0$ as $L_t>0$. 
\end{proof}

\section{Proof of Point~2 of Theorem~\ref{thm:MSLR}}
\label{sect:pointtwo}

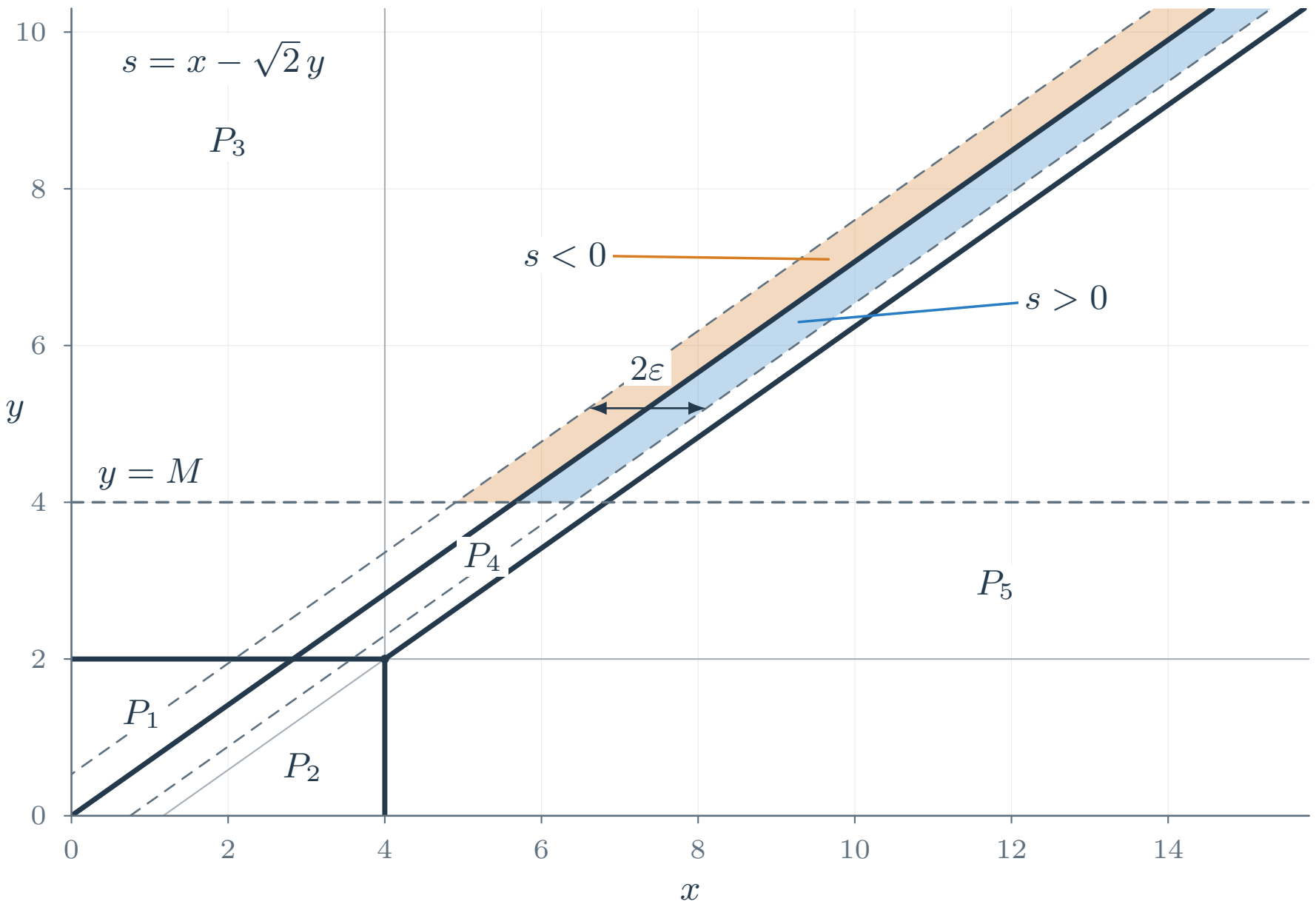
\begin{figure}
  \centering
\begingroup%
\definecolor{stripDark}{HTML}{243A4C}%
\definecolor{stripGray}{HTML}{A7B0B8}%
\definecolor{stripBorder}{HTML}{607180}%
\definecolor{stripOrange}{HTML}{D77C20}%
\definecolor{stripBlue}{HTML}{277CC3}%
\pgfmathsetmacro{\stripRoot}{sqrt(2)}%
\pgfmathsetmacro{\stripOffset}{4-2*sqrt(2)}%
\def\stripEps{0.75}%
\def\stripHeight{4}%
\def\stripTop{10.3}%
\def\stripRight{15.8}%
\begin{tikzpicture}[
  x=0.70cm,y=0.70cm,font=\small,
  line cap=round,line join=round,
  strip boundary/.style={draw=stripDark,line width=1.3pt},
  strip extension/.style={draw=stripGray,line width=0.4pt},
  strip edge/.style={draw=stripBorder,line width=0.5pt,
    dash pattern=on 3pt off 2.4pt},
  strip label/.style={text=stripDark,fill=white,inner sep=1.5pt}
]
\begin{scope}
  \clip (0,0) rectangle (\stripRight,\stripTop);

  \draw[draw=black!8,step=2,line width=0.2pt]
    (0,0) grid (\stripRight,\stripTop);

  \draw[strip extension] (0,2) -- (\stripRight,2);
  \draw[strip extension] (4,0) -- (4,\stripTop);
  \draw[strip extension]
    (\stripOffset,0) --
    ({\stripRoot*\stripTop+\stripOffset},\stripTop);

  \path[fill=stripOrange,fill opacity=0.29]
    ({\stripRoot*\stripHeight-\stripEps},\stripHeight) --
    ({\stripRoot*\stripHeight},\stripHeight) --
    ({\stripRoot*\stripTop},\stripTop) --
    ({\stripRoot*\stripTop-\stripEps},\stripTop) -- cycle;
  \path[fill=stripBlue,fill opacity=0.29]
    ({\stripRoot*\stripHeight},\stripHeight) --
    ({\stripRoot*\stripHeight+\stripEps},\stripHeight) --
    ({\stripRoot*\stripTop+\stripEps},\stripTop) --
    ({\stripRoot*\stripTop},\stripTop) -- cycle;

  \draw[strip boundary] (0,2) -- (4,2) -- (4,0);
  \draw[strip boundary] (4,2) --
    ({\stripRoot*\stripTop+\stripOffset},\stripTop);
  \draw[strip boundary] (0,0) --
    ({\stripRoot*\stripTop},\stripTop);
  \fill[stripDark] (4,2) circle[radius=1.1pt];

  \draw[strip edge] (-\stripEps,0) --
    ({\stripRoot*\stripTop-\stripEps},\stripTop);
  \draw[strip edge] (\stripEps,0) --
    ({\stripRoot*\stripTop+\stripEps},\stripTop);
  \draw[strip edge,line width=0.65pt]
    (0,\stripHeight) -- (\stripRight,\stripHeight);
\end{scope}

\draw[draw=stripBorder,line width=0.5pt]
  (0,\stripTop) -- (0,0) -- (\stripRight,0);
\foreach \stripTick in {0,2,...,14} {
  \draw[draw=stripBorder,line width=0.4pt]
    (\stripTick,0) -- ++(0,-0.09);
  \node[below=1mm,font=\scriptsize,text=stripBorder]
    at (\stripTick,0) {\stripTick};
}
\foreach \stripTick in {0,2,...,10} {
  \draw[draw=stripBorder,line width=0.4pt]
    (0,\stripTick) -- ++(-0.09,0);
  \node[left=1mm,font=\scriptsize,text=stripBorder]
    at (0,\stripTick) {\stripTick};
}
\node[text=stripDark,anchor=north] at (7.9,-0.70) {$x$};
\node[text=stripDark] at (-0.72,5.15) {$y$};

\node[strip label,anchor=west] at (0.55,9.65)
  {$s=x-\sqrt{2}\,y$};
\node[strip label,anchor=south west] at (0.25,4.08) {$y=M$};

\node[strip label] at (0.90,1.30) {$P_1$};
\node[strip label] at (2.95,0.62) {$P_2$};
\node[strip label] at (2.00,8.60) {$P_3$};
\node[strip label] at (5.25,3.30) {$P_4$};
\node[strip label] at (11.80,2.95) {$P_5$};

\draw[draw=stripOrange,line width=0.65pt]
  (6.3,7.15) -- ({\stripRoot*7.1-\stripEps/2},7.1);
\node[strip label] at (6.3,7.15) {$s<0$};
\draw[draw=stripBlue,line width=0.65pt]
  (12.7,6.6) -- ({\stripRoot*6.3+\stripEps/2},6.3);
\node[strip label] at (12.7,6.6) {$s>0$};

\draw[<->,>={Latex[length=1.6mm,width=1.2mm]},
  draw=stripDark,line width=0.5pt]
  ({\stripRoot*5.2-\stripEps},5.2) --
  ({\stripRoot*5.2+\stripEps},5.2);
\node[strip label,anchor=south] at ({\stripRoot*5.2},5.48)
  {$2\varepsilon$};

\end{tikzpicture}%
\endgroup%
   \caption{Choosing the strip. Thick black strokes: piece boundaries. Thin gray strokes: supporting lines. $P_1,\dots,P_5$: affine pieces.}
   \label{pic:strip}
\end{figure}

This proof was  suggested by a language model.
\begin{lemma}
   MSL$[\mathbb{R}]$ $\not\subseteq$  sum-AC-GNN with ReLU activation.
\end{lemma}
\begin{proof}
Take the MSL$[\R]$ formula
$
\varphi=\bigl(\Sigma\chi(\psi)-2\geq 0\bigr)$
with
$
\psi=\bigl(\Sigma\chi(P)-\sqrt{2}\,\Sigma\chi(\neg P)\geq 0\bigr).
$
It  holds at a vertex if for at least two of its successors,
the number of successors  satisfying $P$ is no smaller than $\sqrt{2}$ times the number of successors that do not satisfy $P$. We prove that no sum-AC-GNN with (t)ReLU activation can express this property.

Assume to the contrary that there is a sum-AC-GNN $\Gmc=(L,(\delta_\ell)_{0\leq  \ell \leq L}, (\mn{com}_\ell)_{1\leq \ell \leq L},\mn{cls})$ that expresses the property in question (we leave sum aggregation implicit here).
Our aim is to identify pointed graphs $(G_1,v_1)$ and $(G_2,v_2)$
such that $G_1,v_1 \models \varphi$, $G_2,v_2 \not \models
\varphi$, but \Gmc computes the
same embedding vectors at $v_1$ and $v_2$ in all rounds, thus classifying the two graphs in the same way. Each $G_i$ will be
constructed by choosing three disjoint graphs that take the form of a directed star, and then adding an edge from an unlabeled root to each of their centers. 
For $m,n\in\mathbb{N}$, let $S_{m,n}$ be the directed star with
an unlabeled center $c_{m,n}$ and edges from $c_{m,n}$ to $m$ leaves labeled
$P$ and $n$ unlabeled leaves.
The main challenge is to parameterize the stars, which means to choose appropriate values of $m,n$, so that we achieve our aim.

For $0\leq\ell\leq L$, let $\bar t_\ell$ and $\bar f_\ell$ be the
layer-$\ell$ embeddings of a leaf labeled $P$ and an unlabeled leaf,
respectively. These embeddings depend only on the vertex label because the
leaves have no successors. The embedding of the center $c_{m,n}$
of a star  $S_{m,n}$ at layer~$\ell$ is $\lambda_\ell(m,n)$, where $\lambda_0(m,n)=\bar 0$
and
$
 \lambda_\ell(m,n)=
 \mn{com}_\ell(\lambda_{\ell-1}(m,n),m\bar t_{\ell-1}+n\bar f_{\ell-1})
 $ for $1\leq\ell\leq L$.
 The same embeddings are obtained when the center is attached to the root, since all aggregation is over out-neighbors.

Extend the maps $\lambda_\ell$ to the domain $\mathbb{R}^2$ using the same
recursion, and let
$h:\R^2\to\R^{\delta_0+\cdots+\delta_L}$
be their concatenation, that is,
$h(x,y)=(\lambda_0(x,y),\ldots,\lambda_L(x,y))$.
Then $h$ is
 continuous and piecewise linear  with finitely many 
pieces. In fact, if \Gmc uses ReLU then $h$ can easily be expressed as a ReLU-activated FNN 
and any such function is continuous and piecewise linear with finitely many pieces \cite{DBLP:conf/iclr/AroraBMM18}.
For tReLU, the same is true because tReLU can be expressed
in terms of ReLU in an FNN. The boundaries of the pieces lie on finitely many lines.

Let \(\mathcal L\) be a finite set of lines such that every boundary point of every piece lies on a line in \(\mathcal L\).
Then choose $\varepsilon>0$ and $M>0$ such that
the strip
$$
 \{(x,y)\in\R^2\mid y>M,\ |x-\sqrt{2} y|<\varepsilon\}
$$
meets none of those lines except possibly the line $x=\sqrt{2} y$, which may or may not be in~\Lmc. 
This is illustrated in Figure~\ref{pic:strip}.
To see that such a choice is indeed possible, consider any line in $\mathcal L$
with equation $ax+by=c$. We have
$
ax+by
= ax-a\sqrt2\,y+a\sqrt2\,y+by$ and may thus rewrite the equation as
$(a\sqrt{2}+b)y+a(x-\sqrt{2}y)=c$. 
We distinguish cases:
\begin{enumerate}
    \item  $a\sqrt{2}+b=0$ and the line is distinct from the center line $x=\sqrt{2} y$.
    
    The former implies that
    we can remove the first summand and thus the line has equation $x-\sqrt{2}y=c/a$. Thus the line is parallel to the center line, but not identical to it. Thus choosing $0<\varepsilon<|c/a|$
makes the line disjoint from the strip.

  \item $a\sqrt{2}+b\ne 0$.

  Take any $\varepsilon>0$.
  For every point of the line with $|x-\sqrt{2}y|<\varepsilon$,
  the second summand has absolute value at most $|a|\varepsilon$.
  The rewritten equation therefore implies
  $
    |y|\leq \frac{|c|+|a|\varepsilon}{|a\sqrt{2}+b|},
  $
  and thus every intersection with the infinite strip chosen in Step~1 occurs within this height.
  Thus choosing $M$ larger than this bound makes the line
  disjoint from the strip.

\end{enumerate}
Since $\mathcal L$ is finite, we can first choose a common
$\varepsilon>0$ satisfying all restrictions from Point~1, taking $\varepsilon =1$ if there are no such restrictions, and then a common $M>0$ exceeding all bounds from Point~2.

Now consider the two open halves of the strip 
$$
\begin{array}{rcl}
H_+&=&\{(x,y)\in\R^2\mid y>M,\ 0<x-\sqrt2y<\varepsilon\}, \\
H_-&=&\{(x,y)\in\R^2\mid y>M,\ -\varepsilon<x-\sqrt2y<0\}
\end{array}
$$
that emerge from excluding the last (possibly) remaining line $x=\sqrt 2 y$.
Since no line in \Lmc intersects  $H_+ \cup H_-$, on each half $h$ is  given by an affine map. Let these maps
be  $A_+(x,y)+\bar c_+$ and $A_-(x,y)+\bar c_-$, respectively.
We next observe that
$\bar c_+=\bar c_-$.
In fact, continuity forces the two affine maps to agree on the center
line: they have the same value at $(\sqrt{2} y,y)$ for every $y>M$.
Along this line, each map is an affine function of $y$,
with constant terms $\bar c_+$ and $\bar c_-$.
Since the  maps agree for every $y>M$, their slopes must agree. 
If their constant terms differed, their values would then differ
at every $y>M$. But this is not the case, so their constant terms
must agree as well, that is, $\bar c_+=\bar c_-$ as desired.

We  now come back to the parameterization of the stars.
We first argue that we can choose $\bar p=(p_1,p_2),\bar q=(q_1,q_2)\in\mathbb{N}^2$ such that
\begin{enumerate}

    \item the second coordinates are larger
than $M$, and 

\item  $0<p_1-\sqrt{2}p_2<\varepsilon/2$ and
$-\varepsilon/2<q_1-\sqrt{2}q_2<0$.

\end{enumerate}
For every integer $k\geq 1$, by expanding and regrouping we may write 
$(1+\sqrt{2})^k$ in the form $m_k+\sqrt{2} n_k$ where 
 $m_k,n_k$ are
 positive integers.
 Note that even powers of \(\sqrt2\) contribute to \(m_k\),
 since they are integers, 
while odd powers contribute to \(\sqrt2\,n_k\). Now consider
the same expansion and regrouping
of $(1-\sqrt{2})^k$. We obtain $m_k-\sqrt{2} n_k$ for the same
values of $m_k$ and $n_k$. Since $1-\sqrt2$ is negative, the values
of $(1-\sqrt{2})^k=m_k-\sqrt{2} n_k$ alternate in sign as $k$ increases, and they clearly tend to zero.
Since $n_k$ clearly tends to infinity, this implies that
we find an even integer $k_+$ and an odd integer $k_-$
 sufficiently large so that
$n_k>M$ and $|m_k-\sqrt2\,n_k|<\varepsilon/2$
for $k\in\{k_+,k_-\}$.
Put
$\bar p=(p_1,p_2)=(m_{k_+},n_{k_+})$ and
$\bar q=(q_1,q_2)=(m_{k_-},n_{k_-})$.
Both pairs satisfy Condition~1 above.
Moreover, since $1-\sqrt2$ is negative, its even powers are
positive and its odd powers are negative, implying
$p_1-\sqrt2 p_2=(1-\sqrt2)^{k_+}>0$ and
$q_1-\sqrt2 q_2=(1-\sqrt2)^{k_-}<0$.
Together with the bounds on the absolute values, this yields Condition~2.

To construct $(G_1,v_1)$ and $(G_2,v_2)$, we seek two collections of stars such that
at every layer of \Gmc, the embeddings of the centers sum
to the same embedding, since then  $v_1$ and $v_2$ receive that same embedding in every layer. Since $h$ records the star center embeddings at all
layers, we therefore seek an appropriate equality between sums
of $h$-values. We have chosen $\bar p$ and $\bar q$ so that  $\bar p,2\bar p$ belong to $H_+$ and
$\bar q,2\bar q$ belong to $H_-$.
To obtain the desired equality, we
consider $ 2h(\bar p)-h(2\bar p)$,
and likewise for $\bar q$. This cancels the linear
part of the affine map, leaving only its constant term:
$$
\begin{array}{r@{\,}c@{\,}c@{\,}c@{\,}l}
 2h(\bar p)-h(2\bar p)
 &=&2\bigl(A_+(\bar p)+\bar c_+\bigr)
   -\bigl(2A_+(\bar p)+\bar c_+\bigr) &=&\bar c_+\\
   2h(\bar q)-h(2\bar q)
 &=&2\bigl(A_-(\bar q)+\bar c_-\bigr)
   -\bigl(2A_-(\bar q)+\bar c_-\bigr) &=&\bar c_-.
\end{array}
$$
But we already know that 
$\bar c_+=\bar c_-$. Thus
$$
 h(\bar p) + h(\bar p)+h(2\bar q)=h(2\bar p)+h(\bar q)+h(\bar q)
$$
and we have found our two collections of stars:
 the stars in $(G_1,v_1)$ 
are $S_{\bar p}$, $S_{\bar p}$,
and $S_{2\bar q}$, and  those 
in $(G_2,v_2)$ 
are $S_{\bar q}$, $S_{\bar q}$,
and $S_{2\bar p}$. Since $\bar p,2\bar p$ belong to $H_+$ and
$\bar q,2\bar q$ belong to $H_-$, exactly two successors
of $v_1$ satisfy $\psi$, whereas exactly one successor of $v_2$ does.
Thus $G_1,v_1\models\varphi$ and $G_2,v_2\not\models\varphi$, as desired. 
\end{proof}

\section{Definition of MFO+C}
\label{app:defmlplusc}

We present MFO+C in FO syntax, denoting number variables with $n,m$ and individual variables with $x,y$. 
The \emph{(numerical) terms}
and \emph{(individual) formulas} of MFO+C are defined by the following mutually recursive syntax rules:
%
$$
\begin{array}{rcl}
  t(x,\bar n) & ::= & c \mid n 
  \mid \mn{ord} 
  \mid t + t \mid t \cdot t \mid \#(m_1<t_1,\ldots,m_k<t_k).
       \varphi(x,\bar n,m_1,\ldots,m_k) \mid \\[1mm]
  && \#(y, m_1 < t'_1,\dots,m_{k'} < t'_{k'}) 
. (E(x,y)\wedge\varphi(y,\bar n,m_1,\ldots,m_{k'})) \\[2mm]
  \varphi(x,\bar n) & ::= & P(x) \mid  \neg \varphi(x,\bar n) \mid
  \varphi(x,\bar n) \vee \varphi(x,\bar n) 
  \mid t(x,\bar n) \leq t'(x,\bar n)
\end{array}
$$
where $P$ ranges over $\Pi$, $c$ ranges over $\mathbb{N}$, $k \geq 1$, $k' \geq 0$, 
$E$ denotes the edge relation of the input graph, 
each bounding term $t_i$  may use $x$, the variables $m_1,\dots,m_{i-1}$ and all variables in $\bar n$,
and each bounding term $t'_i$  may use $y$, the variables $m_1,\dots,m_{i-1}$ and all variables in $\bar n$. Note that MFO+C is a modal logic in  that all formulas and terms have at most one free individual variable. 
We call the counting terms that do not involve an edge atom $E(x,y)$ \emph{local counting terms}, and the version with an edge atom \emph{successor counting terms}.

The semantics of MFO+C is just the standard semantics of multi-sorted FO, with the non-obvious parts defined as follows. 
Let \(t(x,\bar n)\) be an  MFO+C term, $G$ a $\Pi$-labeled graph, $v \in V^G$, and \(\bar c\in\mathbb N^{|\bar n|}\). We
write
\(
\llbracket t\rrbracket^G(v,\bar c)
\)
to denote the value of the term \(t\) in \(G\) under the assignment that sends \(x\) to
\(v\) and \(\bar n\) to~\(\bar c\). The semantics of $\mn{ord}$
is $\mn{ord}^G = |V^G|$ and the counting terms are interpreted as 
 follows, for \(\bar m=(m_1,\ldots,m_k)\):
\begin{itemize}
    \item
\(
\llbracket
  \#(m_1<t_1,\ldots,m_k<t_k).
    \varphi(x,\bar n,\bar m)
\rrbracket^G(v,\bar c)
\)
is the number of tuples
$\bar b=(b_1,\ldots,b_k)\in\mathbb N^k$ such that
\(
  b_i<
  \llbracket t_i\rrbracket^G
    (v,\bar c,b_1,\ldots,b_{i-1})
  \text{ for }1\leq i\leq k
\)
and $G\models\varphi(v,\bar c,\bar b)$;
    
\item
\(
\llbracket
  \#(y,m_1<t'_1,\ldots,m_{k'}<t'_{k'}).
    (E(x,y)\land\varphi(y,\bar n,m_1,\ldots,m_{k'}))
\rrbracket^G(v,\bar c)
\)
is the number of tuples
$(u,b_1,\ldots,b_{k'})\in V^G\times\mathbb N^{k'}$
such that $(v,u)\in E^G$,
\(
  b_i<
  \llbracket t'_i\rrbracket^G
    (u,\bar c,b_1,\ldots,b_{i-1})
\)
for $1\leq i\leq k'$, and
$G\models\varphi(u,\bar c,b_1,\ldots,b_{k'})$.
\end{itemize}
The following example MFO+C formula 
expresses \emph{the number of length~2 paths to a vertex that satisfies $P_1$ equals the number of such paths to a vertex that satisfies $P_2$}:
$$
  t_1 = t_2
  \quad\text{where}\quad
t_i = \#\big(y,m<
   \#z.(E(y,z)\land P_i(z))
 \big).
 \bigl(E(x,y)\land\top\bigr).
$$
%

%
By Theorem~\ref{thm:PTML}, the following implies that every sum-AC-GNN$[\mathbb{Q}]$ with continuous piecewise-linear activation is equivalent to a restricted form of MSO+C formula.
\begin{proposition}
\label{prop:sumtomfominus}
Every Presburger PT-ML$[\mathbb Q]$ formula is equivalent to an MSO+C formula. This even holds without \mn{ord}, multiplication, and local counting terms.
\end{proposition}

\begin{proof}
%
We proceed by structural induction, preserving propositional
letters and Boolean operators. Consider a counting expression
$\#\langle\psi_0,\ldots,\psi_k\rangle$ of Presburger PT-ML, whose tests have already
been translated into formulas $\psi_0^*,\ldots,\psi_k^*$.
Put $s_k(x)=1$ and define, working backwards,
$$
  s_j(x)=
  \#(y,m<s_{j+1}(y)).
    \bigl(E(x,y)\land\psi_{j+1}^*(y)\bigr) \quad\text{ for }
  \quad 0\leq j<k,
$$
where $m$ is fresh.
An induction shows that $s_0(x)$ counts the outgoing paths
of length $k$ whose  vertices satisfy
$\psi_1,\ldots,\psi_k$.
Thus $\#\langle\psi_0,\ldots,\psi_k\rangle$ has value $s_0(x)$
when $\psi_0^*(x)$ holds, and $0$ otherwise.
Now consider a Presburger PT-ML formula of the form
$$
  \gamma=
  \sum_{j=1}^{r}a_j
    \#\langle\psi_{j,0},\ldots,\psi_{j,k_j}\rangle>b.
$$
For $1 \leq j \leq r$, let $t_j(x)$ denote the term $s_0(x)$ constructed
above for the $j$-th counting expression.
Choose a positive integer $d$ such that
$a'_j=da_j$ and $b'=db$ are integers.
For every $I\subseteq\{1,\ldots,r\}$, define
$$
  \eta_I(x)=
  \bigwedge_{j\in I}\psi_{j,0}^*(x)
  \;\land\;
  \bigwedge_{j\notin I}\neg\psi_{j,0}^*(x).
$$
This formula specifies the case in which precisely the
initial tests indexed by $I$ hold. Under this condition,
the $j$-th counting expression has value $t_j(x)$ if
$j\in I$, and $0$ otherwise. Thus $\gamma$ is equivalent
in this case to
$\sum_{j\in I}a'_jt_j(x)>b'$.
To express this comparison in MFO+C syntax, which allows neither subtraction nor negative integers, we may write
$\neg(\ell_I(x)\leq r_I(x))$
where, for $w_1=\max(-b',0)$
and $w_2=\max(b',0)$,
$$
  \ell_I(x)=w_1
       +\sum_{\substack{j\in I\\a'_j>0}}a'_jt_j(x)
    \quad \text{ and } \quad
  r_I(x)=w_2
       +\sum_{\substack{j\in I\\a'_j<0}}(-a'_j)t_j(x).
$$
The required translation of $\gamma$ is therefore
$$
  \gamma^*(x)=
  \bigvee_{I\subseteq\{1,\ldots,r\}}
    \bigl(\eta_I(x)\land
          \neg(\ell_I(x)\leq r_I(x))\bigr).
$$
This MFO+C formula is equivalent to $\gamma$.
\end{proof}
The proposition extends 
Theorem~\ref{thm:DHNstoHMLplucS} to arbitrary rational
coefficients. Grohe uses the dyadic rationals to avoid 
too fast denominator growth which may arise, e.g., from mean aggregation. This problem, however, is absent in the setting considered above.

\section{Proof of Theorem~\ref{thm:meanglobal}}
\label{app:meanglobal}

We start by repeating some definitions from \cite{DBLP:journals/corr/abs-2508-01067} and stating a lemma.
A \textbf{graded bisimulation type over $\Pi$} is a maximal set $t$ of $\Pi$-labeled pointed graphs such
that $(G_1,v_1) \approx_\sharp (G_2,v_2)$ for all $(G_1,v_1),(G_2,v_2) \in t$.
For a pointed $\Pi$-labeled
graph $(G,v)$, we use $\mn{tp}_G(v)$ to denote the unique graded
bisimulation type $t$ over $\Pi$ such that $(G,v) \in t$.

    Pointed $\Pi$-labeled graphs $(G_1,v_1)$, $(G_2,v_2)$ are \textbf{global-ratio graded bisimilar}
    if $(G_1, v_1)
    \approx_\sharp
    (G_2, v_2)$ and there exists
    a rational number $q > 0$ such that for every graded bisimulation type $t$,
    $$
       |\{ v \in V^{G_1} \mid \mn{tp}_{G_1}(v)=t\}|
       = q \cdot  |\{ v \in V^{G_2} \mid \mn{tp}_{G_2}(v)=t\}|.
    $$

\begin{lemma}
\label{lem:ratiobisim}
  Let \Gmc be a mean-AC-GNN$^\gsf$. Then \Gmc is invariant under global-ratio graded bisimulation, that is, if
  \Gmc accepts a pointed graph $(G_1,v_1)$ that is  global-ratio graded bisimilar to a pointed graph $(G_2,v_2)$, then \Gmc also accepts $(G_2,v_2)$.
\end{lemma}
\begin{proof}
Let \Gmc have $L$ layers and suppose that $(G_1,v_1)$ and $(G_2,v_2)$ are global-ratio graded
bisimilar. We run \Gmc separately on $G_1$ and $G_2$, in both cases denoting the resulting embedding sequence with $\lambda_0,\dots,\lambda_L$. It clearly suffices to show that 
$\mn{tp}_{G_1}(v_1)=\mn{tp}_{G_2}(v_2)$
implies $\lambda_\ell(v_1)=\lambda_\ell(v_2)$, for all $v_1 \in V^{G_1}$, $v_2 \in V^{G_2}$, and $0 \leq \ell \leq L$.
The proof is by induction on $\ell$.
For $\ell=0$, this follows from the fact that $v_1$ and $v_2$ agree on vertex labels. For the
induction step, we first observe that, since $\mn{tp}_{G_1}(v_1)=\mn{tp}_{G_2}(v_2)$, $v_1$ and $v_2$ have the same number of
successors of each type and thus the same mean over successor embeddings. The global
mean is the sum, over the types realized in the graph, of the common
embedding of that type weighted by its fraction of vertices. These
fractions agree in $G_1$ and $G_2$, so the global means at $v_1$ and $v_2$ agree as well.
Applying the combination function therefore gives the same embedding to $v_1$ and $v_2$
at layer $\ell+1$.    
\end{proof}
\thmmeanglobal*
\begin{proof}
The ``$\subseteq$'' direction can be proved exactly as Theorem~10 in \cite{DBLP:conf/aaai/SchonherrL26}, which is essentially the same proof as the one we gave for Theorem~\ref{thm:maxGNN} in Section~\ref{sect:drosophila}.
We thus concentrate on  ``$\supseteq$''.

\smallskip

Let $\varphi(x)$ be an FO-formula that can be expressed
as a mean-AC-GNN$^\gsf$ \Gmc. We have to show that $\varphi$
is equivalent to an ML$^\gsf$ formula. Let GML$^{\mathsf{ncg}}$
be graded modal logic extended with the  non-counting global modality $\Diamond^\gsf$. By Theorem~9 of \cite{DBLP:journals/corr/abs-2508-01067},
it follows from Lemma~\ref{lem:ratiobisim} that
$\varphi$ is equivalent to a GML$^{\mathsf{ncg}}$ formula $\psi$.
We next apply the argument underlying the proof of Corollary~3
in \cite{DBLP:conf/aaai/SchonherrL26}.

For a subformula $\chi$ of $\psi$, let $\widehat\chi$ be obtained
by replacing all local diamonds $\Diamond_{\geq n}$ with the ungraded $\Diamond$. We prove that $\varphi$ is equivalent also to $\widehat \psi$, finishing the proof.

Choose $m\geq 1$ at least as large as every threshold $n$ of a local
diamond $\Diamond_{\geq n}$ in $\psi$. For a $\Pi$-labeled graph $G$, let $G^{(m)}$ be the $\Pi$-labeled graph with 
vertex set $V^G\times\{1,\ldots,m\}$, 
$\pi^{G^{(m)}}(u,i)=\pi^G(u)$, and
$
  ((u,i),(w,j))\in E^{G^{(m)}}$
  if and only if $(u,w)\in E^G$.

Let $(G,v)$ be a $\Pi$-labeled pointed graph. We run \Gmc separately on $G$ and $G^{(m)}$, in both cases denoting the resulting embedding sequence with $\lambda_0,\dots,\lambda_L$.
Then the following hold for $1 \leq i \leq m$:
\begin{enumerate}

    \item[(i)] $\lambda_\ell(v)=\lambda_\ell((v,i))$ for $1 \leq \ell \leq L$;

     \item[(ii)] $ G,v\models\widehat \chi$
  if and only if $G^{(m)},(v,i)\models\chi$
  for all subformulas $\chi$ of $\psi$
    
\end{enumerate}
Point~(i) can be shown by a straightforward induction on $\ell$. The crucial observation is that  each element of the multiset of successor embeddings and
each element of the multiset of all embeddings is repeated $m$ times,
which leaves both means unchanged. Point~(ii) is proved by induction on the structure of $\chi$.
In the case $\chi=\Diamond_{\geq n}\eta$, the number
of successors of $(v,i)$ satisfying $\eta$ in $G^{(m)}$ is $m$ times
the number of successors of $v$ satisfying $\widehat\eta$ in $G$.
Since $1\leq n\leq m$, the former number is at least $n$ precisely
when the latter is positive. The global non-counting diamond is clearly also preserved.

In summary, we have shown that for all $\Pi$-labeled pointed graphs $(G,v)$,
$$
  G,v\models\varphi(x)
  \quad\text{ iff }\quad
  G^{(m)},(v,1)\models\psi
  \quad\text{ iff }\quad
  G,v\models\widehat\psi.
$$
Consequently, $\varphi$ is equivalent to $\widehat \psi$.
\end{proof}

\section{Proof of Theorem~\ref{thm:meanheaviabs}}
\label{app:meanheaviabs}

\thmmeanheaviabs*
\begin{proof}
For the ``$\supseteq$'' direction, let \Gmc be a mean-AC-GNN with Heaviside
activation $H$. As explained in Section~\ref{preliminaries}, we may
w.l.o.g.\ assume that all combination functions are FNNs without hidden layers, that is, an affine
map followed by $H$. Due to the use of Heaviside, it is straightforward to show inductively that all embedding components ever computed by \Gmc take values from~$\{0,1\}$.

We show by induction on $\ell$ that, for
$0\leq\ell\leq L$ and $1\leq i\leq\delta_\ell$, there is a
homogeneous Presburger-ML formula $\varphi_{\ell,i}$ such that
for every $\Pi$-labeled graph $G$ and $v\in V^G$,
$$
  G,v\models\varphi_{\ell,i}
  \quad\text{iff}\quad
  \lambda_\ell(v)_i=1.
$$
For $\ell=0$, take
$\varphi_{0,i}=P_i$ for $1 \leq i \leq \delta_0$.

For the induction step, take $\ell ,i$ with $1\leq\ell\leq L$ and $1\leq i\leq\delta_\ell$. There are coefficients
$b,c_j,a_j\in\R$ such that
$$
  \lambda_\ell(v)_i
  =
  H\Big(
    b+\sum_{j=1}^{\delta_{\ell-1}}
       \bigl(c_j\lambda_{\ell-1}(v)_j+a_j \mn{mean}\{\!\{ \lambda_{\ell-1}(u)_j \mid u \in \Nmc^{\mn{out}}_G(v) \}\!\} \bigr)
  \Big).
$$
%
For each $\bar s\in\{0,1\}^{\delta_{\ell-1}}$, set
$$
  \beta_{\bar s}
  =b+\sum_{j=1}^{\delta_{\ell-1}} c_js_j \quad\text{ and } \quad \
  \gamma_{\bar s}
  =
  \Big(\sum_{j=1}^{\delta_{\ell-1}} a_j\#\varphi_{\ell-1,j}+
                   \beta_{\bar s}\#\top>0\Big)
$$
where $t>0$ is an abbreviation for
$\neg(-t\geq0)$.
Then define
$$
  \varphi_{\ell,i}
  =
  \bigvee_{\bar s}
       (\eta_{\bar s}\land\gamma_{\bar s})\lor
  \big(
    \neg(\#\top>0)\land
    \bigvee_{\bar s:\beta_{\bar s}>0}\eta_{\bar s}
  \big)
$$
where
$$
  \eta_{\bar s}
  =
  \bigwedge_{j:s_j=1}\varphi_{\ell-1,j}
  \land
\bigwedge_{j:s_j=0}\neg{\varphi_{\ell-1,j}}.
$$
To verify the construction, let $(G,v)$ be a pointed $\Pi$-labeled graph and let, for brevity, $\bar s=\lambda_{\ell-1}(v)$.
By the induction hypothesis, $\eta_{\bar s}$ holds at $v$,
while every $\eta_{\bar r}$ with $\bar r\neq\bar s$ is false.
Suppose first that $\Nmc^{\mn{out}}_G(v)\neq\emptyset$.
Then the second disjunct of $\varphi_{\ell,i}$ is false,
so $\varphi_{\ell,i}$ holds exactly when
$\gamma_{\bar s}$ holds.
From the definition of $\beta_{\bar s}$, by the induction hypothesis, and since all embedding components ever computed are from $\{0,1\}$, we get 
$$
  \lambda_\ell(v)_i
  =
  H\Big(
    \beta_{\bar s}
    +\sum_{j=1}^{\delta_{\ell-1}}a_j
      \frac{
        |\{u\in\Nmc^{\mn{out}}_G(v)
             \mid G,u\models\varphi_{\ell-1,j}\}|
      }{|\Nmc^{\mn{out}}_G(v)|}
  \Big).
$$
Since $|\Nmc^{\mn{out}}_G(v)| > 0$,
the input to $H$ is positive exactly when
$$
  \beta_{\bar s}|\Nmc^{\mn{out}}_G(v)|
  +
  \sum_{j=1}^{\delta_{\ell-1}}a_j
    |\{u\in\Nmc^{\mn{out}}_G(v)
         \mid G,u\models\varphi_{\ell-1,j}\}|
$$
is. 
This is precisely the condition expressed by
$\gamma_{\bar s}$.
%
Suppose now that $\Nmc^{\mn{out}}_G(v)=\emptyset$.
First observe that the first disjunct of
$\varphi_{\ell,i}$ is false 
because $\Nmc^{\mn{out}}_G(v)=\emptyset$ means that
$\gamma_{\bar r}$ is false for every $\bar r$. Thus $\varphi_{\ell,i}$ holds exactly when its second disjunct is true.
Next observe that $\Nmc^{\mn{out}}_G(v)=\emptyset$ implies that $\lambda_\ell(v)_i=H(\beta_{\bar s})$ as all successor means are zero. This  is $1$
exactly when $\beta_{\bar s}>0$.
The second disjunct  of
$\varphi_{\ell,i}$ holds
exactly when $\beta_{\bar s}>0$, since $\eta_{\bar r}$ being true
implies $\bar r = \bar s$.
This finishes the induction.

Since the final classifier tests $x_i\sim c$ on an embedding component that may only take values from $\{0,1\}$, with ${\sim} \in \{ <, \leq, \geq, > \}$,
the accepted vertices are defined by one of
$\top,\bot,\varphi_{L,i},\neg\varphi_{L,i}$.

\medskip
For the ``$\subseteq$'' direction, let $\varphi$ be a homogeneous
Presburger-ML formula. We construct a mean-AC-GNN \Gmc
with Heaviside activation $H$ that computes its truth value.
Reserve one embedding coordinate $x_\psi$ for each distinct
subformula $\psi$ of $\varphi$. The first layer of \Gmc sets
$x_{P_i}(v)=\lambda_0(v)_i$ for each atomic subformula $P_i$ and sets
all remaining coordinates to $0$.

\Gmc then processes the non-atomic subformulas in an order in which
no subformula is processed before its subformulas. After processing a subformula $\psi$, its
coordinate will satisfy
$x_\psi(v)=1$
if $ G,v\models\psi$
and $x_\psi(v)=0$ otherwise,
for every graph $G$ and $v \in V^G$, and this value will
be retained in all subsequent layers. In each layer below,
all coordinates other than the one being updated are copied
using $H(x_\psi)=x_\psi$. 
We distinguish the shape
of subformulas:
\begin{itemize}
    \item

If $\theta=\neg\psi$, use one  layer that sets
$
  x_\theta(v)\leftarrow H(1-x_\psi(v)).
$

\item
If $\theta=\psi\land\xi$, use one  layer that sets
$
  x_\theta(v)\leftarrow
  H(x_\psi(v)+x_\xi(v)-1).
$

\item 

If
$
  \theta=
  \big(\sum_{j=1}^{k}a_j\#\psi_j\geq0\big)$, we use  two GNN layers.
  The first layer updates the coordinate for $\theta$ of 
  every embedding vector at a vertex $v$ to the
temporary value
$$
  x'_\theta(v)=
  H\Big(-\sum_{j=1}^{k}a_jy_{\psi_j}(v)\Big)
 \quad 
\text{ where }
\quad 
  y_{\psi_j}(v)=
  \mn{mean}\{\!\{
    x_{\psi_j}(u)
    \mid u\in\Nmc^{\mn{out}}_G(v)
  \}\!\}
$$
The second layer replaces this temporary value by
$
  x''_\theta(v)=H(1-x'_\theta(v))
$.

\end{itemize}
Let us verify the construction used in the final case above.
First suppose that
$\Nmc^{\mn{out}}_G(v)\neq\emptyset$. Since the coordinate
for each subformula $\psi_j$ is its truth value,
$$
  \sum_{j=1}^{k}a_jy_{\psi_j}(v)
  =
  \frac{
    \sum_{j=1}^{k}a_j
      |\{u\in\Nmc^{\mn{out}}_G(v)
           \mid G,u\models\psi_j\}|
  }{|\Nmc^{\mn{out}}_G(v)|}.
$$
This expression is negative
exactly when the inequality  $\theta$ fails.
Consequently, $x'_\theta(v)=1$ exactly when $\theta$ is false,
and the second layer complements this value to obtain its
truth value.
If $\Nmc^{\mn{out}}_G(v)=\emptyset$, $\theta$ is true
and the two layers give $x'_\theta(v)=H(0)=0$ and
$x''_\theta(v)=H(1)=1$, as required.

The final
coordinate $x_\varphi$ contains the truth value of $\varphi$.
The classifier $x_\varphi\geq1$ therefore defines exactly the
vertex property expressed by~$\varphi$.
\end{proof} 

\end{document}